\documentclass{article}

\PassOptionsToPackage{numbers}{natbib}
\usepackage[main, final]{neurips_2026}

\usepackage[utf8]{inputenc} %
\usepackage[T1]{fontenc}    %
\usepackage{hyperref}       %
\usepackage{url}            %
\usepackage{booktabs}       %
\usepackage{amsfonts}       %
\usepackage{nicefrac}       %
\usepackage{microtype}      %
\usepackage{xcolor}         %
\usepackage{amsmath}
\usepackage{amssymb}
\usepackage{amsthm}
\usepackage{graphicx}
\usepackage{subcaption}
\usepackage{wrapfig}
\usepackage{enumitem}
\usepackage{multirow}

\theoremstyle{plain}
\newtheorem{theorem}{Theorem}
\newtheorem{proposition}{Proposition}
\newtheorem{lemma}{Lemma}
\newtheorem{corollary}{Corollary}[theorem]

\theoremstyle{definition}

\theoremstyle{remark}
\newtheorem{remark}{Remark}

\title{Instability of Meta-Learning Intrinsic Rewards for Policy Gradient Reinforcement Learning}

\author{%
  Dilith Jayakody \\
  Faculty of Computer Science\\
  Dalhousie University\\
  Halifax, NS \\
  \texttt{dilith@dal.ca} \\
  \And
  Domenic Rosati \\
  Faculty of Computer Science\\
  Dalhousie University\\
  Halifax, NS \\
  \texttt{domenic.rosati@dal.ca} \\
  \And
  Janarthanan Rajendran \\
  Faculty of Computer Science\\
  Dalhousie University\\
  Halifax, NS \\
  \texttt{janarthanan.rajendran@dal.ca} 
}

\begin{document}

\maketitle

\begin{abstract}
Meta-learned intrinsic rewards are a powerful tool for shaping policy learning in reinforcement learning, particularly when extrinsic rewards are sparse, delayed, or unavailable. Learning Intrinsic Rewards for Policy Gradient (LIRPG) RL methods introduced this paradigm and serves as the foundation on which subsequent meta-learned intrinsic reward methods are built. While LIRPG and LIRPG-based methods have shown strong results in low-dimensional domains, their behavior in high-dimensional domains, where the policy and value networks use a shared encoder, remains poorly understood. In this work, we analyze meta-learned intrinsic rewards in high-dimensional domains and uncover a consistent failure mode, particularly when training with intrinsic rewards alone, where performance collapses to near-random behavior. We identify the root cause as dense, non-stationary intrinsic rewards inducing large and high-variance value losses that dominate shared encoder updates, suppressing policy learning. We further demonstrate that decoupling policy and value optimization, using existing phasic policy gradient methods, is one simple and effective approach to addressing this issue.\footnote{Code is available at \url{https://github.com/JanaResearchLab/lirpg-instability}.}
\end{abstract}

\section{Introduction}
\label{sec:intro}

Designing agents that can learn effectively without dense task-specifying rewards remains a central challenge in reinforcement learning (RL). Intrinsic motivation methods address this by providing auxiliary (\textit{intrinsic}) reward signals even when \textit{extrinsic} rewards are sparse, delayed, or unavailable. Such intrinsic rewards can be \textit{task-independent} (driving generic exploration or skill discovery without reference to the downstream task~\citep{pathak2017curiosity, burda2018exploration}) or \textit{task-dependent}, shaped to improve performance on the specific downstream task at hand. Task-dependent intrinsic rewards are particularly important when extrinsic signals alone are insufficient to guide efficient learning, yet they are comparatively under-studied and have traditionally been hand-designed using domain knowledge. Learning Intrinsic Rewards for Policy Gradient (LIRPG)~\citep{zheng2018learning} RL methods is the foundational method for automatically \textit{meta-learning} task-dependent intrinsic rewards directly from agent experience without requiring hand-designed heuristics, and is the basis for a growing body of follow-up work, both applied~\citep{lim2024autoregressive,wang2025coopride,zhu2024learning} and methodological~\citep{zheng2020can,du2019liir,rajendran2020should}. LIRPG treats the intrinsic reward as a trainable parametric function. It is updated using gradients that measure how changes to the intrinsic reward affect the agent's future task performance, i.e., performance at maximizing extrinsic rewards after the policy has been updated. The policy update is made either using a weighted sum of extrinsic and intrinsic rewards (hereafter: \textit{mixed-reward setting}) or solely using intrinsic rewards (hereafter: \textit{intrinsic-only setting}). The intrinsic-only setting eliminates the need to tune a per-environment reward mixing coefficient, which is otherwise required in the mixed-reward setting as the best-performing weighting may be task-dependent. In addition, intrinsic-only learning is conceptually interesting and important, particularly in settings such as monitored Markov decision processes \citep{parisi2024monitored} or "practice-match" settings \citep{rajendran2020should} where extrinsic rewards are absent for extended periods of time during learning.

Prior work \citep{zheng2018learning,du2019liir,zheng2020can} has demonstrated that meta-learned intrinsic rewards can improve performance over learning from extrinsic rewards alone in low-dimensional control tasks. However, its behavior under high-dimensional observations such as Atari \citep{mnih2013playing} has remained poorly understood. While LIRPG in the intrinsic-only setting works as well as the mixed-reward setting in low-dimensional environments, such as MuJoCo \citep{todorov2012mujoco}, we find that the intrinsic-only setting fails dramatically in high-dimensional environments where learning good representations is critical. In such domains (e.g., vision-based control from raw pixels), policies typically rely on a shared encoder between the policy and value networks to extract useful features from high-dimensional observations. Our empirical study shows that intrinsic-only LIRPG collapses to near-random performance across a wide range of Atari games, even though the same architecture and optimization succeed at learning with extrinsic rewards without the use of any intrinsic rewards. This failure is further highlighted in the mixed-reward setting, where we observe performance degradation across most environments as the weight for intrinsic reward in the mixing increases.

We identify the root cause of this failure as value-gradient dominance at the encoder shared between the policy and value networks. In LIRPG, the value function is trained on targets that include the intrinsic reward. Because the learned intrinsic reward is both dense and continually changing, the resulting value targets become large and highly non-stationary, leading to high variance, and thereby producing large value losses. In high-dimensional settings with a shared encoder, this value loss dominates updates to the shared representation, significantly suppressing updates from the policy loss. Guided by this analysis, we provide a simple but effective solution: decoupling policy and value optimization using phasic policy gradient methods \citep{cobbe2021phasic, moon2022rethinking}. By separating policy learning from value learning, we prevent large value gradients from overwhelming shared representations, while leaving the intrinsic reward objective and meta-learning formulation unchanged. We validate our solution through experiments on the high-dimensional Atari~\citep{mnih2013playing} and ProcGen~\citep{cobbe2020leveraging} environments. Our results show that decoupling significantly improves intrinsic-only performance.

Concretely, we provide the first systematic analysis of LIRPG in high-dimensional environments, showing that intrinsic-only learning fails consistently despite prior success in low-dimensional environments (Section~\ref{sec:hd-envs}). We identify the underlying failure mechanism as the value loss dominating updates to the encoder shared by the policy and value networks, thereby suppressing effective policy learning (Section~\ref{sec:failure}). We then demonstrate that decoupled optimization is one simple and effective remedy for this failure mode (Section~\ref{sec:solution}), and explore several alternate strategies for handling it. Through experiments on Atari and ProcGen, we show that the proposed solution yields substantial improvements over the intrinsic-only setting.

\section{Related Work}
\label{sec:related}

\paragraph{Learning Intrinsic Rewards.}
Intrinsic motivation has been widely studied as a means of improving exploration and learning efficiency in RL. Such intrinsic rewards are typically grouped into \textit{task-independent} and \textit{task-dependent} rewards. \textit{Task-independent} intrinsic rewards, such as Intrinsic Curiosity Module (ICM)~\citep{pathak2017curiosity} and Random Network Distillation (RND)~\citep{burda2018exploration}, can be effective in sparse-reward settings where structured exploration is essential, but are not optimized for downstream task performance. \textit{Task-dependent} intrinsic rewards target task performance directly, but have traditionally been hand-designed using domain knowledge. In contrast, a line of work proposes automatically learning parametric intrinsic reward functions via meta-gradients \citep{xu2018meta} to directly optimize task objectives. LIRPG~\citep{zheng2018learning} introduced this paradigm and has since served as the foundation for a line of methodological extensions to settings such as multi-lifetime~\citep{zheng2020can}, multi-agent~\citep{du2019liir}, and practice-match~\citep{rajendran2020should}. LIRPG-based learned intrinsic rewards have also been adopted in a range of low-dimensional applications including portfolio optimization~\citep{lim2024autoregressive}, ride-hailing dispatch~\citep{wang2025coopride}, and edge-cloud workflow scheduling~\citep{zhu2024learning}. However, the behavior of these methods in high-dimensional environments, particularly in the intrinsic-only setting, remains poorly understood. This work identifies and analyzes a previously undocumented failure mode of intrinsic-only meta-learned reward learning in such settings, caused by the dense, non-stationary nature of learned intrinsic rewards.

\paragraph{Learning Interference and Representation Sharing.}
Interference between competing learning objectives has been extensively studied in multi-task and multi-objective learning~\citep{yu2020gradient,chen2018gradnorm}. In RL, sharing representations between policy and value networks is critical for performance in high-dimensional domains, yet it can introduce optimization challenges~\citep{cobbe2021phasic}, particularly with regard to conflicting learning signals from the policy and value losses. Following~\citet{bengio2020interference}, two objectives are said to \emph{interfere} at a shared parameter $\theta$ when their gradients have negative inner product, $\langle \nabla_\theta \mathcal{L}_1, \nabla_\theta \mathcal{L}_2 \rangle < 0$. The failure mode we identify is distinct from this gradient conflict. We find that the value and policy gradients at the shared encoder are close to orthogonal rather than opposing, but the value gradient is far larger in magnitude, so it dominates the shared-encoder update and crowds out the policy gradient. We refer to this as \emph{value-gradient dominance}, and show that it is driven by the large, non-stationary value losses that intrinsic reward learning induces.

\paragraph{Decoupled Policy and Value Optimization.}
Phasic Policy Gradient (PPG)~\cite{cobbe2021phasic} and its variants, such as Delayed Critic Policy Gradient (DCPG)~\cite{moon2022rethinking}, decouple policy and value optimization to keep value updates from disrupting policy learning in the shared encoder and improve stability in actor-critic methods, which train a policy and a value function together. Subsequent work analyzes the sensitivity of these methods to design choices and hyperparameters~\cite{wang2023ppg}. However, these approaches were developed for conventional RL with stationary reward functions and have not been examined in the context of meta-learned intrinsic rewards, which are non-stationary. We show that phasic optimization enables intrinsic-only LIRPG in high-dimensional environments, as it effectively decouples policy learning and value learning without modifying the intrinsic reward learning formulation of LIRPG. We evaluate decoupling specifically through PPG/DCPG because of its simplicity and because it follows naturally from our observation of dominant value losses. Other approaches that explicitly manage gradient conflicts, such as PCGrad~\citep{yu2020gradient} or GradNorm~\citep{chen2018gradnorm}, may offer complementary or alternative solutions, but they are generally more involved and, unlike PPG/DCPG, are not designed specifically for the RL setting.

\section{Learning Intrinsic Rewards for Policy Gradient (LIRPG)}
\label{sec:lirpg}

As LIRPG~\citep{zheng2018learning} introduced meta-learning intrinsic rewards and forms the basis for all subsequent algorithms in this class, we use it for analysis throughout the paper. Below, we summarize the parts of LIRPG required to follow the failure-mode analysis (Section~\ref{sec:failure}) and the proposed solution (Section~\ref{sec:solution}). The complete formulation is provided in Appendix~\ref{app-sec:lirpg-full}.

\paragraph{Actor-critic with shared encoder.}
We use Proximal Policy Optimization (PPO)~\citep{schulman2017proximal}, an actor-critic policy gradient method that learns a policy $\pi_\theta$ together with a value function $V_\phi$ trained to approximate the expected discounted return. In high-dimensional visual domains, it is necessary for policy and value networks to share an encoder in order to effectively learn the necessary feature representations. This means the encoder parameters receive gradient contributions from both the policy and value losses.

\paragraph{Reward settings.}
LIRPG learns a parametric intrinsic reward $r^\mathrm{in}_\eta(s,a)$ that augments or replaces the task-specifying extrinsic reward $r^\mathrm{ex}(s,a)$. The reward used for policy learning at timestep $t$ is
\begin{equation}
    r^\mathrm{ex+in}(s_t,a_t) = (1 - \lambda_\mathrm{in})\, r^\mathrm{ex}(s_t, a_t) + \lambda_\mathrm{in}\, r^\mathrm{in}_\eta(s_t, a_t),
    \label{eq:reward-mixing}
\end{equation}
where $\lambda_\mathrm{in}\in[0,1]$ controls the contribution of the intrinsic reward. $\lambda_\mathrm{in}=0$ is the \emph{extrinsic-only} setting, $\lambda_\mathrm{in}=1$ is the \emph{intrinsic-only} setting, and $0<\lambda_\mathrm{in}<1$ is the \emph{mixed-reward} setting.

\paragraph{Bi-level optimization.}
LIRPG alternates between an inner loop that updates $(\theta,\phi)$ on the mixed reward $r^{\mathrm{ex+in}}$ and an outer loop that meta-learns the intrinsic-reward parameters $\eta$ to maximize the post-inner-loop update policy's performance on $r^{\mathrm{ex}}$. This bi-level structure couples intrinsic-reward learning to downstream extrinsic task performance and is the defining feature of meta-learning intrinsic-reward.

\paragraph{Inner loop.}
The inner loop minimizes the standard PPO joint loss
\begin{equation}
\mathcal{L}^{\mathrm{ex+in}}_{\mathrm{inner}}
= \mathcal{L}^{\mathrm{ex+in}}_{\pi} + \lambda_V\, \mathcal{L}^{\mathrm{ex+in}}_{V} + \lambda_H\, \mathcal{L}_{H},
\label{eq:inner-loss}
\end{equation}
where $\mathcal{L}^{\mathrm{ex+in}}_{\pi}$ is the clipped PPO policy loss using advantages computed from $r^{\mathrm{ex+in}}$, $\mathcal{L}^{\mathrm{ex+in}}_{V}$ is the squared-error value loss between $V^{\mathrm{ex+in}}_\phi(s_t)$ and a bootstrapped return target that itself contains the intrinsic reward, $\mathcal{L}_H$ is an entropy bonus, and $\lambda_V,\lambda_H$ are fixed coefficients. Both the policy and value losses, and hence both heads of the encoder gradient, depend on $\eta$ through the advantages and value targets. This dependence of the value target on $r^\mathrm{in}_\eta$ is the link through which intrinsic-reward non-stationarity is transmitted to value targets in our analysis (Section~\ref{sec:failure}). See Appendix~\ref{app-sec:lirpg-full} for the precise form of $\mathcal{L}^{\mathrm{ex+in}}_{\pi}$ (Eq.~\ref{eq:inner-policy-loss}) and $\mathcal{L}^{\mathrm{ex+in}}_{V}$ (Eq.~\ref{eq:inner-value-loss}).

\paragraph{Outer loop.}
After one or more inner-loop updates yielding policy parameters $\theta'$, the intrinsic-reward parameters are updated to minimize an extrinsic-only PPO policy loss $\mathcal{L}^{\mathrm{ex}}_{\pi}(\theta')$ via the meta-gradient $\nabla_\eta \mathcal{L}^{\mathrm{ex}}_\pi(\theta') = \nabla_{\theta'}\mathcal{L}^{\mathrm{ex}}_\pi(\theta')\, \nabla_\eta \theta'$. The extrinsic value function $V^{\mathrm{ex}}_\psi$ used to estimate its advantages and the corresponding losses (Eqs.~\ref{eq:outer-policy-loss}, \ref{eq:outer-value-loss}) are deferred to Appendix~\ref{app-sec:lirpg-full}.

\section{LIRPG in Low-Dimensional vs.\ High-Dimensional Observation Spaces}
\label{sec:hd-envs}

We compare the performance of LIRPG on seven low-dimensional control tasks from MuJoCo \citep{todorov2012mujoco} as used by~\citet{schulman2017proximal}: HalfCheetah (\texttt{Hal}), Hopper (\texttt{Hop}), Walker2d (\texttt{Wal}), InvertedPendulum (\texttt{InP}), InvertedDoublePendulum (\texttt{InD}), Reacher (\texttt{Rea}), and Swimmer (\texttt{Swi}), and the seven high-dimensional visual control tasks from Atari via the Arcade Learning Environment (ALE) \citep{bellemare2013arcade} used in~\citet{mnih2013playing}: BeamRider (\texttt{Bea}), Breakout (\texttt{Bre}), Enduro (\texttt{End}), Pong (\texttt{Pon}), Q*bert (\texttt{Qbe}), Seaquest (\texttt{Sea}), and SpaceInvaders (\texttt{Spa}).
MuJoCo tasks feature continuous state and action spaces with physics-based robotic simulations. We use MuJoCo tasks in a sparsified setup following \citet{zheng2018learning}, where extrinsic rewards are aggregated over 20 steps before being provided to the agent. Atari environments provide high-dimensional visual observations with discrete actions.

\begin{wrapfigure}[17]{r}{0.45\columnwidth}
    \centering
    \begin{subfigure}[b]{0.35\linewidth}
        \centering
        \includegraphics[width=\linewidth]{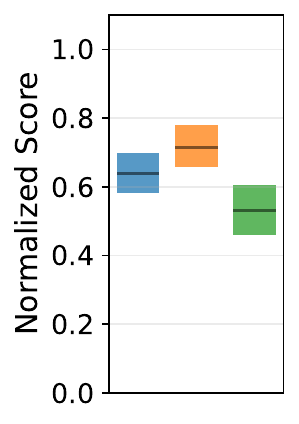}
        \caption{MuJoCo (low-dimensional)}
    \end{subfigure}\hspace{6pt}
    \begin{subfigure}[b]{0.307\linewidth}
        \centering
        \includegraphics[width=\linewidth]{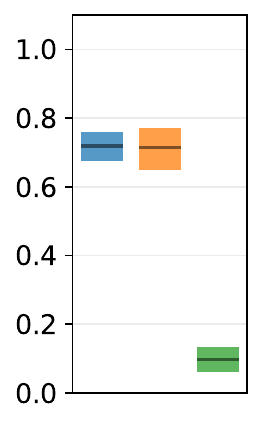}
        \caption{Atari (high-dimensional)}
    \end{subfigure}\\
    \includegraphics{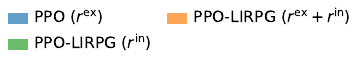}
    \vspace{-4pt}
    \caption{Normalized performance aggregated over all environments. (a) In MuJoCo, all three settings are comparable. (b) In Atari, intrinsic-only training performs poorly.}
    \label{fig:overall-combined}
\end{wrapfigure}

In the MuJoCo experiments, following~\citet{zheng2018learning}, the policy ($\pi_{\theta}$), mixed-value ($V^{\mathrm{ex+in}}_{\phi}$), intrinsic reward ($r^{\mathrm{in}}_{\eta}$), and extrinsic-value ($V^{\mathrm{ex}}_{\psi}$) networks are separate, fully-connected neural networks. In contrast, for Atari, the policy ($\pi_{\theta}$) and mixed-value ($V^{\mathrm{ex+in}}_{\phi}$) networks are convolutional neural networks that share a common encoder. Similarly, the intrinsic reward ($r^{\mathrm{in}}_{\eta}$) and extrinsic value ($V^{\mathrm{ex}}_{\psi}$) networks are convolutional neural networks with a shared encoder. In both MuJoCo and Atari, the final layer of the intrinsic reward network uses a $\tanh$ activation to constrain outputs to the range $(-1,1)$. For additional details, see Appendices~\ref{app-sec:exp-details} and ~\ref{app-sec:model-arch}.

\suppressfloats[t]%
\begin{figure}[t]
    \centering
    \begin{minipage}[t]{0.49\linewidth}
        \centering
        \includegraphics[width=\linewidth]{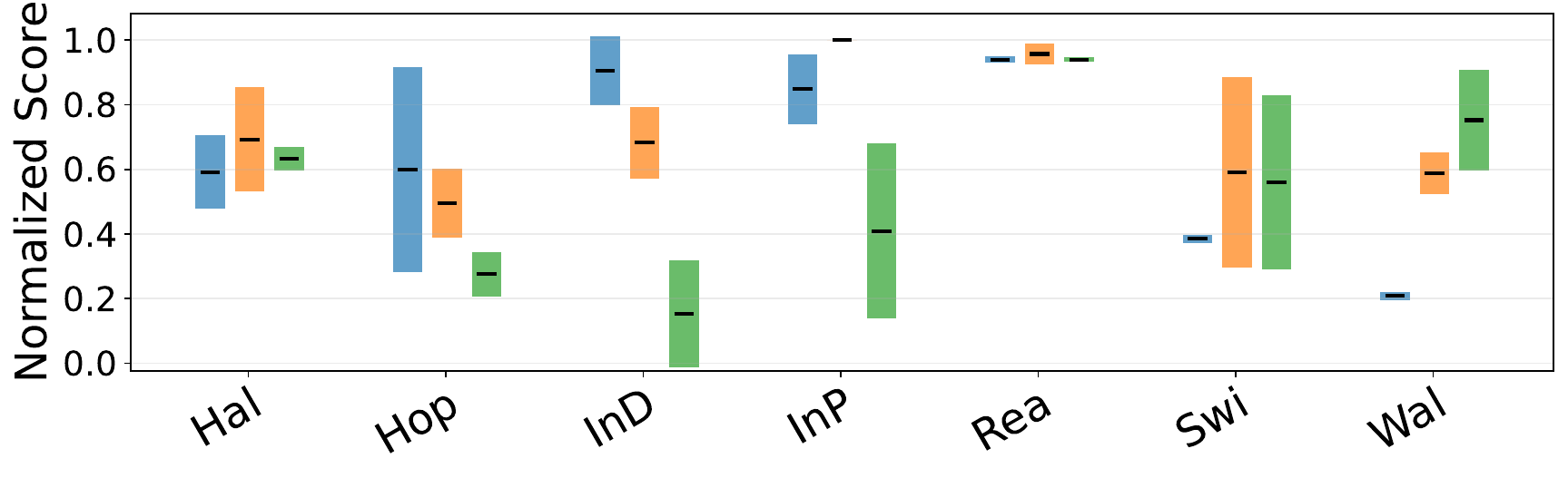}\\[-2pt]
        {\small (a) MuJoCo (low-dimensional)}
    \end{minipage}
    \hfill
    \begin{minipage}[t]{0.49\linewidth}
        \centering
        \includegraphics[width=\linewidth]{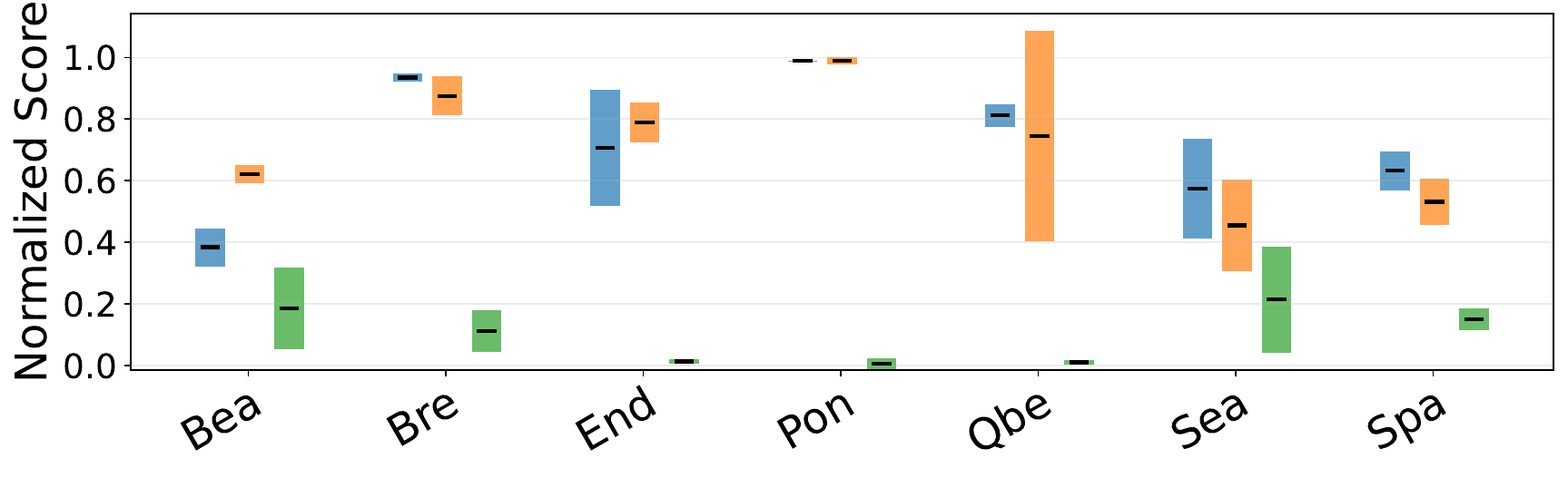}\\[-2pt]
        {\small (b) Atari (high-dimensional)}
    \end{minipage}\\[4pt]
    \includegraphics[width=0.7\columnwidth]{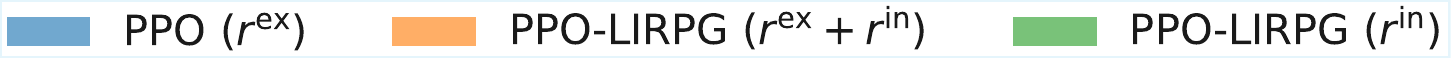}
    \caption{Per-environment normalized performance. (a) MuJoCo (low-dimensional): intrinsic-only is comparable to mixed-rewards in most tasks, except the inverted pendulum tasks. (b) Atari (high-dimensional): intrinsic-only performance is poor in all environments.}
    \label{fig:per-env-combined}
\end{figure}

All results are reported as normalized scores to allow comparison across environments, following \citet{schulman2017proximal}. For each run, we compute the mean episodic return over the final 100 training episodes, then normalize it relative to the performance of a random policy and the best performance achieved by any algorithm evaluated on that environment. In the per-environment plots, the horizontal line corresponds to the mean over 3 seeds, and the shaded region shows the standard deviation across seeds. For all aggregated \texttt{rliable} plots, we report 95\% stratified-bootstrap confidence intervals over the same 3 seeds following~\citet{agarwal2021deep}.
We compare performance across the three settings, extrinsic-only (denoted as \texttt{PPO($r^\mathrm{ex}$)}), mixed-reward (denoted as \texttt{PPO-LIRPG($r^\mathrm{ex} + r^\mathrm{in}$)}), and intrinsic-only (denoted as \texttt{PPO-LIRPG($r^\mathrm{in}$)}).

Figure~\ref{fig:overall-combined} shows the mean normalized performance aggregated over all environments in each domain. In MuJoCo, all three settings perform comparably, whereas in Atari, intrinsic-only training performs poorly. Figure~\ref{fig:per-env-combined} breaks this down by environment. In MuJoCo (Figure~\ref{fig:per-env-combined}a), intrinsic-only training achieves performance comparable to mixed-rewards in 5 out of 7 tasks, with average performance even slightly higher in some environments. The two environments where performance degrades substantially are the inverted pendulum tasks (InvertedPendulum and InvertedDoublePendulum). Our analysis attributes this to an interaction between the sign-symmetric \texttt{tanh} output of the intrinsic reward function and the early-termination structure of these tasks, which can drive the meta-learner to end episodes quickly to avoid accumulating negative intrinsic reward. We provide the full analysis in Appendix~\ref{app-subsec:pendulum} and leave a complete treatment to future work. In sharp contrast, in Atari (Figure~\ref{fig:per-env-combined}b), intrinsic-only training performs consistently poorly across all environments.

\begin{figure}[t]
    \centering
    \begin{minipage}[t]{0.49\linewidth}
        \centering
        \includegraphics[width=\linewidth]{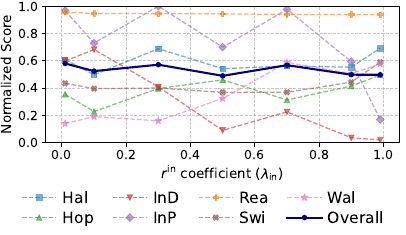}\\[-2pt]
        {\small (a) MuJoCo (low-dimensional)}
    \end{minipage}
    \hfill
    \begin{minipage}[t]{0.49\linewidth}
        \centering
        \includegraphics[width=\linewidth]{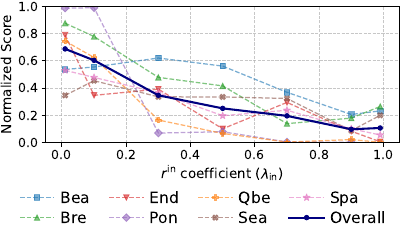}\\[-2pt]
        {\small (b) Atari (high-dimensional)}
    \end{minipage}
    \caption{Effect of intrinsic reward weighting $\lambda_\mathrm{in}$ in the mixed-reward setting. Several MuJoCo tasks exhibit good performance at high intrinsic reward weights, whereas Atari consistently performs only at near-zero weight for intrinsic reward ($\lambda_\mathrm{in}=0$) and degrades as intrinsic weight increases.}
    \label{fig:hp-combined}
\end{figure}

We investigate the performance in the mixed-reward setting \texttt{PPO-LIRPG($r^\mathrm{ex} + r^\mathrm{in}$)} further by evaluating the performance for different relative weights for intrinsic reward in the reward mixing (Eq.~\ref{eq:reward-mixing}), going from $\lambda_\mathrm{in}=0$ (extrinsic reward only) to $\lambda_\mathrm{in}=1$ (intrinsic reward only), with any value in between corresponding to the mixed-reward setting. Figure~\ref{fig:hp-combined} shows this sweep across environments, where each dashed line corresponds to one environment and the bold line denotes the mean across environments.
In MuJoCo, several tasks benefit from substantial intrinsic reward weighting. In contrast, on Atari, performance consistently peaks near zero weight for intrinsic reward ($\lambda_\mathrm{in}=0$), with clear degradation in performance as the intrinsic reward weight increases. Together with the per-environment results (Figure~\ref{fig:per-env-combined}), this indicates that in high-dimensional settings the agent is unable to effectively meta-learn and utilize intrinsic rewards, whereas in low-dimensional environments, meta-learning intrinsic rewards through LIRPG remains viable and often competitive.

\section{Failure Mode of Meta-Learning Intrinsic Rewards}
\label{sec:failure}

Meta-learned intrinsic rewards are dense, bounded in $(-1,1)$ at each timestep, and continually updated through meta-gradients. Early in training, these rewards are largely uninformative and particularly vary across updates. Because value targets contain an intrinsic reward component, this dense signal accumulates over timesteps within the episode, and as a result, fluctuations in intrinsic rewards directly translate into large, high-variance, and highly non-stationary value targets.
In this section, we present a diagnostic analysis that characterizes a failure mode of meta-learning intrinsic rewards in high-dimensional environments.

\begin{wrapfigure}[20]{r}{0.45\columnwidth}
    \centering
    \includegraphics[width=\linewidth]{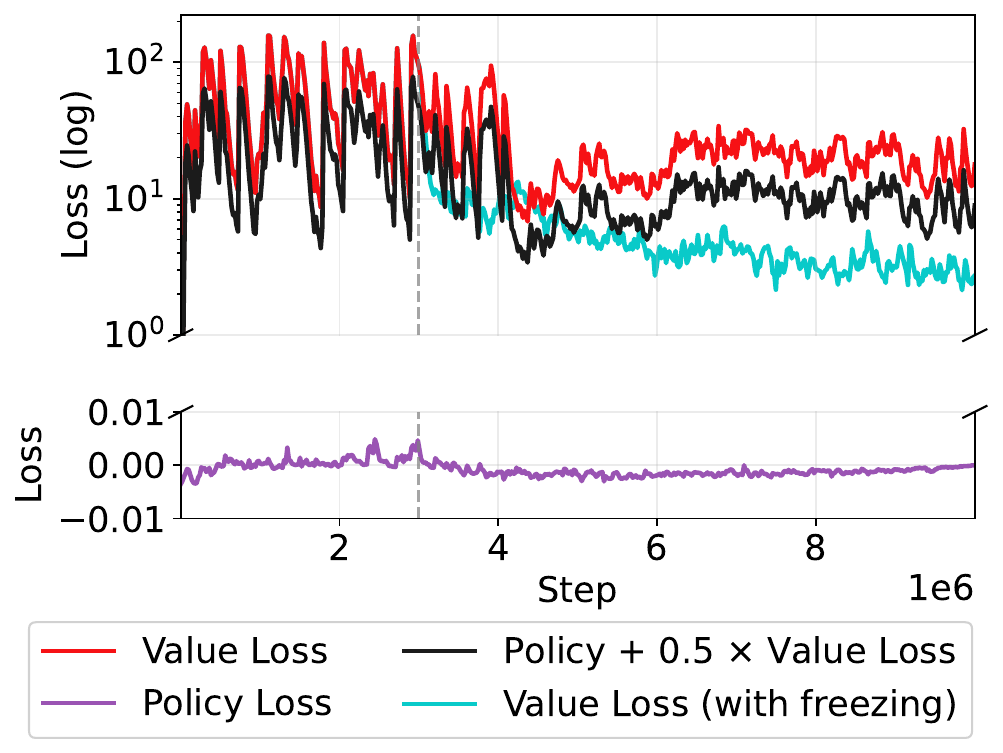}
    \caption{Policy loss, value loss, and joint loss ($\mathcal{L}_{\pi} + 0.5\,\mathcal{L}_{\text{V}}$) on \texttt{BeamRider} from Atari in the intrinsic-only setting (\texttt{PPO-LIRPG($r^\mathrm{in}$)}, one seed): the joint loss is dominated by the value loss (log scale above 1). Freezing intrinsic reward after $3 \times 10^{6}$ timesteps reduces the value loss.}
    \label{fig:losses-in}
\end{wrapfigure}

We examine the relative contributions of the policy and value losses in the inner loop joint loss during LIRPG training. Figure~\ref{fig:losses-in} reports the policy loss (Eq.~\ref{eq:inner-policy-loss}), value loss (Eq.~\ref{eq:inner-value-loss}), and their combination $\mathcal{L}_{\pi + \text{V}} = \mathcal{L}_{\pi} + \lambda_V \, \mathcal{L}_{\text{V}}$ for the intrinsic-only setting on \texttt{BeamRider}. We use $\lambda_V=0.5$ following standard PPO implementations. The joint loss excludes the entropy term for clarity.

In the intrinsic-only setting (Figure~\ref{fig:losses-in}), the value loss is orders of magnitude larger than the policy loss, causing the joint loss to be dominated almost entirely by the value loss term. As shown later in Section~\ref{sec:alternatives}, reducing the value loss coefficient is not sufficient to significantly raise the intrinsic-only performance. In the extrinsic-only (\texttt{PPO($r^\mathrm{ex}$)}) setting (results provided in Appendix~\ref{app-subsec:paired-loss-diagnostics}) the policy and value losses remain of comparable magnitudes throughout training; this contrast and the same pattern persists across all seven evaluated Atari environments as shown in Figure~\ref{fig:loss-paired-all} Appendix~\ref{app-subsec:paired-loss-diagnostics}.

To isolate the contribution of intrinsic reward's non-stationarity to this behavior, we additionally evaluate a variant where the intrinsic reward function is frozen after 30\% of training (\texttt{PPO-LIRPG($r^\mathrm{in}$) (with freezing)}). As shown in Figure~\ref{fig:losses-in}, freezing the intrinsic reward function leads to a substantial reduction in value loss (note the log scale), confirming that continual changes in the learned intrinsic reward are a primary reason for large value loss magnitudes.

This imbalance is particularly problematic in high-dimensional visual domains such as Atari, where the policy and value functions share a convolutional encoder. In this setting, the joint loss is optimized with respect to shared neural network parameters. When the value loss dominates the joint loss, the resulting updates to the shared encoder are driven primarily by the value loss, thereby suppressing effective policy learning. We note that we expect most task-independent intrinsic rewards (e.g., RND~\citep{burda2018exploration}, curiosity~\citep{pathak2017curiosity}) to not exhibit this failure mode, as discussed and empirically confirmed in Appendix~\ref{app-subsec:rnd-diagnostics}.

\paragraph{Separating encoders.}
\begin{wrapfigure}[16]{r}{0.45\columnwidth}
    \centering
    \includegraphics[width=\linewidth]{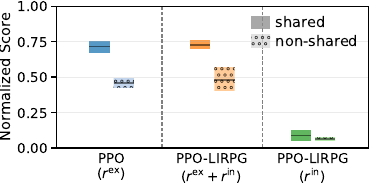}
    \caption{Normalized performances aggregated over all Atari environments, with and without shared encoders, across extrinsic-only, mixed-reward, and intrinsic-only settings, showing that removing sharing degrades performance in all cases.}
    \label{fig:sharing-hd}
\end{wrapfigure}
A natural solution to the above problem is to use separate encoders for the policy and value networks. This separation prevents large value gradients from affecting policy learning, while leaving the intrinsic reward learning objective itself unchanged.
However, Figure~\ref{fig:sharing-hd} shows that in Atari, removing parameter sharing consistently degrades performance across extrinsic-only, mixed-reward, and intrinsic-only settings. This suggests that shared representations are beneficial in high-dimensional environments. They can promote feature reuse and support representation learning, as also observed in prior work on auxiliary losses and shared encoders in deep RL \citep{laskin2020curl, yarats2021improving}. The failure of LIRPG in high-dimensional settings, therefore, cannot be resolved simply by eliminating shared representations. A control experiment that gives the policy a separate encoder pretrained on the extrinsic reward isolates representation sharing from observation dimensionality, and confirms that the failure follows from value-gradient dominance at the shared encoder rather than from high-dimensional observations (Appendix~\ref{app-subsec:separate-encoder}).

\paragraph{Theoretical view.}
Appendix~\ref{sec:theory} derives this failure mode theoretically. It assumes that the intrinsic reward at each step has variance at least $\sigma^2$, and that rewards at different steps do not cancel each other out. Under these assumptions, the value loss is at least $\sigma^2/(1-\gamma^2)$ on average. Two further assumptions concern the shared encoder: a fraction $\alpha>0$ of the value loss reaches the shared encoder, and the policy and value gradients there point in nearly unrelated directions. Then the value gradient at the encoder is on average at least $\lambda_V\alpha\sigma^2/(1-\gamma^2)$, and once it is much larger than the policy gradient, the encoder update points almost entirely along the value gradient. We validate these two encoder assumptions by directly measuring the encoder gradients. The same measurements show that the value gradient dominates the encoder updates in practice.

\paragraph{Direct encoder gradient measurements.}
We measure the two gradients the shared encoder receives during training. The policy loss gives $g_\pi = \nabla_{\theta_e}\mathcal{L}_\pi$ and the value loss gives $g_V = \lambda_V\nabla_{\theta_e}\mathcal{L}_V$, and the encoder is updated by their sum $g = g_\pi + g_V$. Aggregated over the seven Atari analysis environments, we measure the dominance ratio $\rho = \|g_V\|/\|g_\pi\|$ and the alignment of the realized encoder update $g$ with each contribution. In the intrinsic-only setting the value gradient is far larger than the policy gradient ($\rho \approx 84$) and the update is almost entirely the value gradient ($\cos(g,g_V) = 0.999$, $\cos(g,g_\pi) = 0.078$). The same quantities under extrinsic-only training are balanced ($\rho \approx 0.36$, $\cos(g,g_\pi) = 0.828$, $\cos(g,g_V) = 0.411$), so the policy retains its share of the update. Per-environment gradients and the measured value-loss-to-encoder ratios are given in Appendix~\ref{app-sec:grad-measurements}. In the next section, we provide decoupling of the policy and value updates as a solution for the problem of value loss dominance.

\section{A Solution via Decoupled Policy and Value Updates}
\label{sec:solution}

Our analysis implies that decoupling policy and value optimization should prevent the identified failure mode. To validate this hypothesis, we use Phasic Policy Gradients (PPG)~\citep{cobbe2021phasic}, specifically the Delayed Critic Policy Gradient (DCPG) variant~\citep{moon2022rethinking}, and demonstrate that it can effectively prevent large value gradients from dominating the shared encoder update.

\begin{figure*}[t]
    \centering
    \begin{minipage}[t]{0.7\textwidth}
        \centering
        \includegraphics[width=\textwidth]{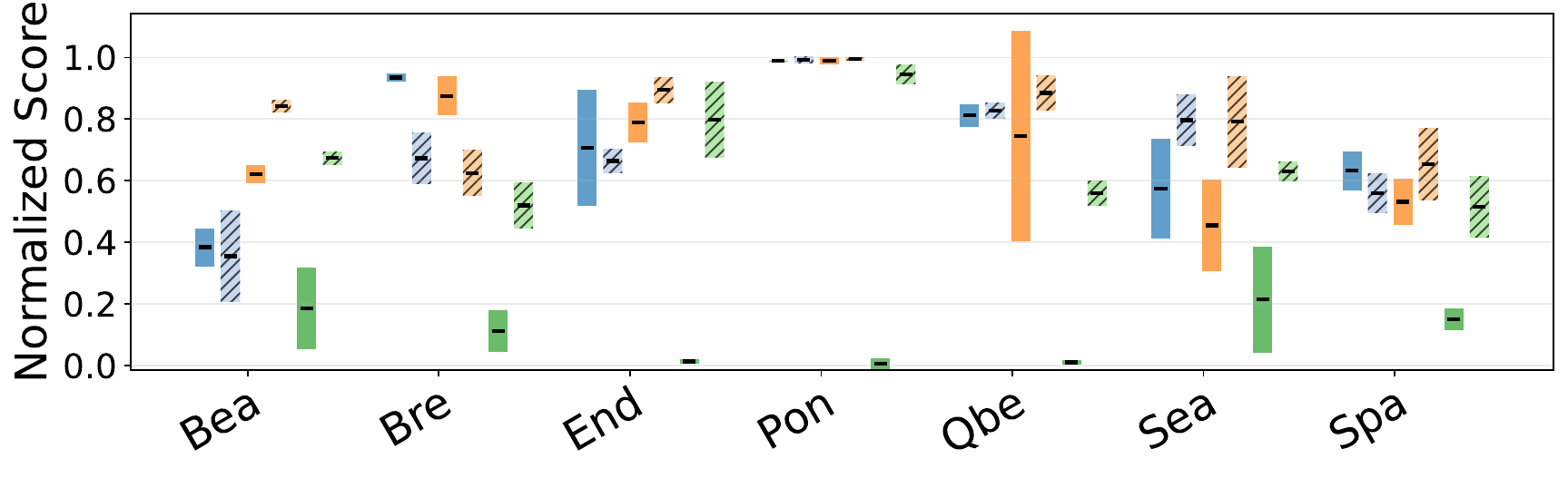}
        \vspace{0.5ex}
        {\small (a) Per-environment performance}
    \end{minipage}
    \hfill
    \begin{minipage}[t]{0.24\textwidth}
        \centering
    \raisebox{0.38cm}{\includegraphics[width=\textwidth]{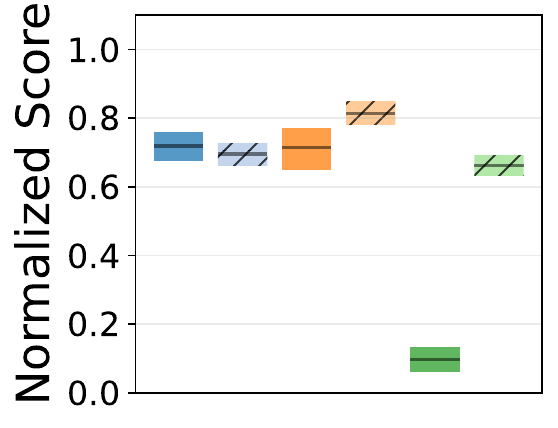}}
        {\small (b) Aggregate performance}
    \end{minipage}
    \includegraphics[width=0.62\textwidth]{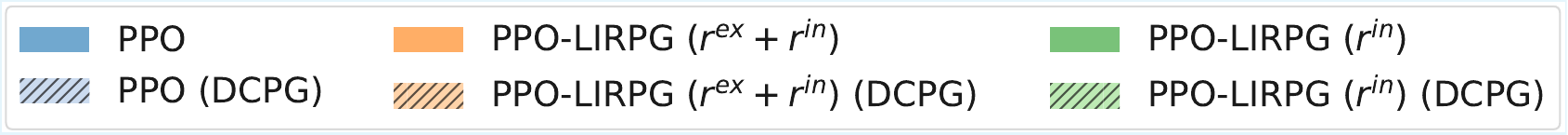}

    \caption{Performance comparison in Atari environments with and without decoupled policy and value learning.
    (a) Per-environment results show that improvements in the intrinsic-only setting are consistent across all environments.
    (b) Aggregate normalized performance confirms that decoupling substantially improves intrinsic-only performance.}
    \label{fig:atari-ppg-combined}
\end{figure*}

\subsection{Methods}

\paragraph{Decoupling.}
We apply DCPG to the inner loop PPO optimization of LIRPG. Recall that in standard PPO-LIRPG, both the policy and value parameters are updated jointly by minimizing the combined objective (Eq.~\ref{eq:inner-loss}), which leads to strong coupling between policy and value gradients in the shared encoder. \emph{Decoupling} is the separation of these updates into two phases such that the policy and value parameters are not updated simultaneously, but instead alternate, typically at different frequencies. DCPG~\citep{moon2022rethinking} also combines this decoupling with appropriate regularization terms during updates. We describe the two phases below.

\paragraph{Policy phase.}
In the policy phase, the policy parameters are updated by minimizing $\mathcal{L}_{\text{policy-phase}} = \mathcal{L}^{\mathrm{ex+in}}_{\pi} + \lambda_H \mathcal{L}_{\text{H}} + \beta_v \mathcal{L}^{\mathrm{ex+in}}_{\text{V-reg}}$, where $\mathcal{L}^{\mathrm{ex+in}}_{\pi}$ is the PPO policy loss (Eq.~\ref{eq:inner-policy-loss}), $\mathcal{L}_H$ is the entropy bonus, and $\mathcal{L}^{\mathrm{ex+in}}_{\text{V-reg}} = \tfrac{1}{2}\,\mathbb{E}_t[(V^{\mathrm{ex+in}}_\phi(s_t) - V^{\mathrm{ex+in}}_{\phi_{\text{old}}}(s_t))^2]$ softly constrains the value function relative to its predictions $V^{\mathrm{ex+in}}_{\phi_{\text{old}}}$ before the policy-phase update, with strength $\beta_v$.

\paragraph{Value phase.}
In the value phase, the value function is updated by minimizing $\mathcal{L}_{\text{value-phase}} = \mathcal{L}^{\mathrm{ex+in}}_{\text{V}} + \beta_\pi \mathcal{L}_{\pi\text{-reg}}$, where $\mathcal{L}^{\mathrm{ex+in}}_{\text{V}}$ is the standard value loss (Eq.~\ref{eq:inner-value-loss}) and $\mathcal{L}_{\pi\text{-reg}} = \mathbb{E}_t[D_{\mathrm{KL}}(\pi_{\theta_{\text{old}}}(\cdot \mid s_t)\,\|\,\pi_\theta(\cdot \mid s_t))]$ constrains the policy relative to its predictions $\pi_{\theta_{\text{old}}}$ before the value-phase update, with strength $\beta_\pi$. The value phase is executed less frequently than the policy phase, following DCPG~\citep{moon2022rethinking}: we perform one value-phase update every $t_{\text{freq}}$ policy phases. Our implementation differences from DCPG, which isolate the effect of decoupling itself, are summarized in Appendix~\ref{app-sec:dcpg-opt}.

\subsection{Experiments}

Following the findings of~\citet{wang2023ppg}, who analyzed the sensitivity of DCPG to design choices and hyperparameters, in our main experiments, we set the value regularization coefficient during the policy phase to zero ($\beta_v = 0$) and retain the policy regularization term in the value phase ($\beta_\pi = 1$). This makes the policy phase update solely aligned with improving the policy. \citet{wang2023ppg} show that the value regularization term can be safely removed without much loss of performance.

Figure~\ref{fig:atari-ppg-combined} summarizes the main results. Figure~\ref{fig:atari-ppg-combined}(a) compares the per-environment normalized performance on the seven Atari tasks for standard PPO/LIRPG and their DCPG variants. Figure~\ref{fig:atari-ppg-combined}(b) reports the aggregate normalized performance averaged across environments. The results show that incorporating DCPG consistently improves intrinsic-only LIRPG across all environments. Consistent with the per-environment analysis, decoupling policy and value optimization yields a substantial average improvement in intrinsic-only performance, with improvements in the mixed-reward setting, indicating that mitigating value-gradient dominance benefits LIRPG more broadly, not only in the intrinsic-only regime. The mixed-reward coefficients $\lambda_\mathrm{in}$ were tuned on the seeds used in Figure~\ref{fig:atari-ppg-combined}. Results on held-out seeds are in Appendix~\ref{app-sec:reward-coef}.

A qualitative visualization of the learned intrinsic rewards in Pong (Appendix~\ref{app-subsec:rin-viz}) further shows that intrinsic-only LIRPG (PPO-LIRPG ($r^\mathrm{in}$)) collapses to a near-constant no-op preference, while DCPG (PPO-LIRPG ($r^\mathrm{in}$) (DCPG)) produces state-action dependent rewards aligned with task-relevant behavior. To understand the contribution of each regularization term to these gains, we provide an ablation on Atari in Appendix~\ref{app-subsec:reg-ablation} that compares decoupling alone, decoupling with policy regularization only, decoupling with value regularization only, and decoupling with both regularization terms; decoupling alone recovers most of the gains over standard PPO-LIRPG. We further verify in Appendix~\ref{app-subsec:phase-preservation} that the two phases each preserve the other's progress, so the alignment DCPG produces is not merely an artifact of excluding the value gradient during the policy phase.

\begin{wrapfigure}{r}{0.55\columnwidth}
    \centering
    \begin{subfigure}[b]{0.29\linewidth}
        \centering
        \includegraphics[width=\linewidth]{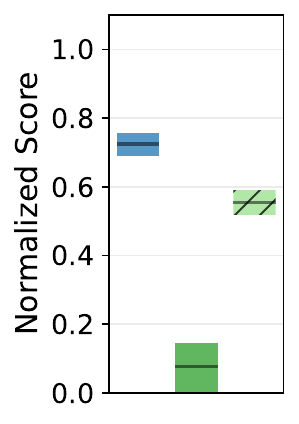}
        \caption{Atari}
    \end{subfigure}\hspace{2pt}%
    \begin{subfigure}[b]{0.32\linewidth}
        \centering
        \includegraphics[width=\linewidth]{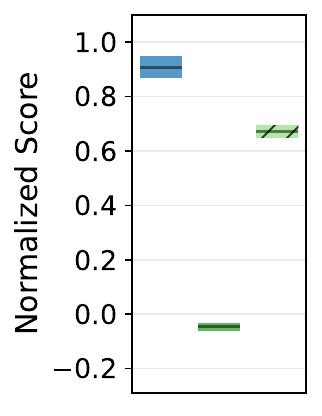}
        \caption{ProcGen}
    \end{subfigure}\hspace{2pt}%
    \begin{subfigure}[b]{0.29\linewidth}
        \centering
        \includegraphics[width=\linewidth]{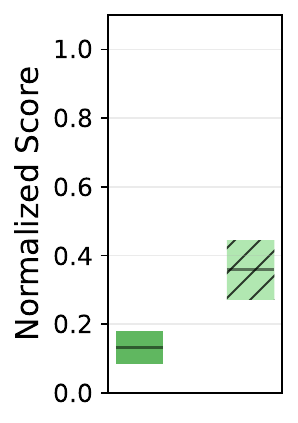}
        \caption{Practice}
        \label{fig:practice}
    \end{subfigure}
    \includegraphics[width=0.95\linewidth]{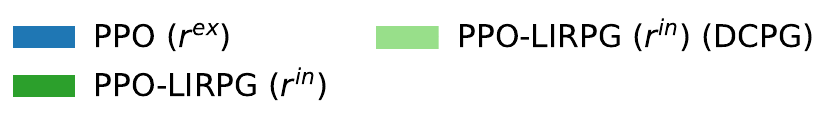}
    \caption{rliable aggregate scores of PPO-LIRPG/Practice w/ and w/o DCPG: across (a) 49 Atari games, (b) 5 ProcGen environments, and (c) match performance under the practice-match setting.}
    \label{fig:rliable-aggregate}
\end{wrapfigure}
\paragraph{Additional experiments on Atari and ProcGen environments with PPO-LIRPG ($r^\mathrm{in}$).}
To assess whether the improvements observed on the seven-game subset from \citet{mnih2013playing} generalize, we additionally evaluate PPO-LIRPG ($r^\mathrm{in}$) with DCPG across the 49 Atari games used in~\citet{mnih2015human} and the first 5 ProcGen environments~\citep{cobbe2020leveraging} as listed in~\citet{cobbe2021phasic} (CoinRun, StarPilot, CaveFlyer, Dodgeball, FruitBot). Following~\citet{agarwal2021deep}, we report the rliable mean for both suites in Figures~\ref{fig:rliable-aggregate} (a) and (b). Across both suites, DCPG produces substantial and statistically reliable gains over standard PPO-LIRPG in the intrinsic-only setting. Per-environment scores for all 49 Atari and 5 ProcGen environments are provided in Appendix~\ref{app-sec:per-env-all}.

\paragraph{Practice-match setting.}
We additionally evaluate the practice-match algorithm of \citet{rajendran2020should}, in which the agent alternates between \emph{match} periods, where the agent learns from just the extrinsic reward, and \emph{practice} periods, where extrinsic rewards are unavailable and the agent learns from the meta-learned intrinsic rewards alone. Therefore, the practice phases are in the exact regime (intrinsic-only setting) studied in this work. We instantiate the practice-match protocol on the first four Atari games (BeamRider, Breakout, Enduro, Pong), comparing the approach with and without DCPG (see implementation details in Appendix~\ref{app-sec:practice-match}). Figure~\ref{fig:practice} shows that the approach with DCPG performs significantly better than without DCPG. This indicates that the value-gradient dominance identified in this work is also an obstacle in the practice-match setting, and that decoupling is an effective remedy. Per-environment loss diagnostics (Appendix~\ref{app-subsec:practice-paired-loss}) show the same pattern as Figure~\ref{fig:losses-in}.

\begin{wrapfigure}{r}{0.45\columnwidth}
    \centering
    \includegraphics[width=\linewidth]{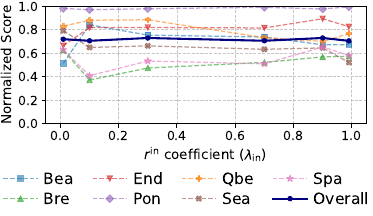}
    \caption{Effect of intrinsic reward weighting $\lambda_\mathrm{in}$ for PPO-LIRPG with DCPG in the mixed-reward setting on high-dimensional Atari environments. Intrinsic rewards are performant across the entire range of reward coefficients.}
    \label{fig:hp-sweep-dcpg}
\end{wrapfigure}
\paragraph{DCPG in the Mixed-Reward Setting.}
We next examine whether decoupling mitigates the intrinsic reward coefficient ($\lambda_\mathrm{in}$) collapse in the mixed-reward setting observed in PPO-LIRPG (Figure~\ref{fig:hp-combined}, Section~\ref{sec:hd-envs}). Figure~\ref{fig:hp-sweep-dcpg} shows how performance varies as the intrinsic reward coefficient $\lambda_\mathrm{in}$ changes from $0$ to $1$ for PPO-LIRPG with DCPG.
Dashed lines correspond to individual environments and bold line denotes the mean across environments.
Unlike standard PPO-LIRPG, intrinsic reward coefficients that result in good performance are no longer concentrated just around zero. All environments perform comparably across a range of intrinsic reward weightings, with the mean (bold line) no longer showing a trend of decreasing performance with increasing intrinsic reward weight.

\section{Alternate Strategies}
\label{sec:alternatives}

\begin{wrapfigure}{r}{0.6\columnwidth}
    \centering
    \includegraphics[width=\linewidth]{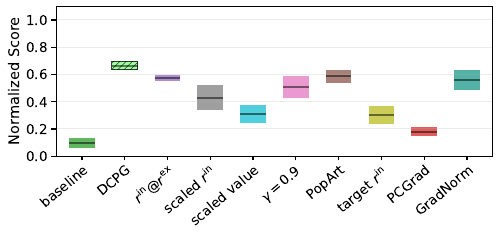}
    \caption{Normalized mean scores of the alternate strategies, spanning value-loss scaling (density restriction, density-based scaling, value-loss scaling, discount-factor reduction, and PopArt), reducing reward non-stationarity (target-network reward), and gradient balancing (PCGrad, GradNorm), compared to PPO-LIRPG ($r^\mathrm{in}$) with DCPG.}
    \label{fig:density-baselines}
\end{wrapfigure}

Beyond decoupling, we evaluate several alternate strategies that target the value-loss domination through other means. We group them into value-loss scaling, reducing reward non-stationarity, and gradient balancing. Figure~\ref{fig:density-baselines} reports the aggregate normalized performance of all of these against PPO-LIRPG ($r^\mathrm{in}$) with DCPG on the 7 Atari analysis environments.

\paragraph{Value-loss scaling.}
We first evaluate strategies that reduce the magnitude of intrinsic reward-induced value loss: (i) using intrinsic rewards only at time steps where extrinsic rewards are positive ($r^\mathrm{in}$@$r^\mathrm{ex}$); (ii) scaling intrinsic rewards by the density of extrinsic rewards within a batch (\texttt{scaled $r^\mathrm{in}$}); (iii) scaling the value loss in the joint loss by a tuned coefficient (\texttt{scaled value}); (iv) reducing the inner-loop discount factor from $\gamma = 0.99$ to $\gamma=0.9$ (\texttt{reduced $\gamma=0.9$}), which shortens the effective horizon over which dense intrinsic rewards accumulate into return targets and, by our theoretical analysis (Appendix~\ref{sec:theory}), lowers the variance bound on the value targets; and (v) normalizing value targets by their running mean and standard deviation~\citep{vanhasselt2016popart} (\texttt{PopArt}). All five strategies (Figure~\ref{fig:density-baselines} reduce the magnitude of intrinsic-reward-induced value loss and improve intrinsic-only performance over standard PPO-LIRPG. All, however, remain below decoupled policy-value optimization. The full value-loss-coefficient sweep (used for \texttt{scaled value} strategy), which shows performance improving up to a point and then falling as value learning becomes too weak, is reported in Appendix~\ref{app-subsec:sensitivity}.

\paragraph{Reducing reward non-stationarity.}
Our analysis attributes the large value loss to the non-stationarity of the intrinsic reward, not only to its density. To test this directly, we reduce the non-stationarity of the reward that supplies the value target by slowly updating it toward the online meta-learned reward, analogous to a target network in DQN~\citep{mnih2015human}. This improves intrinsic-only performance (Figure~\ref{fig:density-baselines}), confirming that non-stationarity is a contributing cause of the large value loss. It remains below decoupling, consistent with strategies that slow or constrain reward learning facing a more fundamental tension: the optimal intrinsic reward is itself non-stationary, since it depends on the agent's current capabilities~\citep{rajendran2020should}, so constraining it can conflict with what the reward needs to do.

\paragraph{Gradient balancing.}
Because our diagnosis concerns how the policy and value gradients combine at the shared encoder, we also compare against two multi-task gradient-conflict methods, PCGrad~\citep{yu2020gradient} and GradNorm~\citep{chen2018gradnorm}, applied to the intrinsic-only LIRPG inner loop (Figure~\ref{fig:density-baselines}). PCGrad projects each of the policy and value gradients onto the normal plane of the other when they conflict, but does not account for magnitude, so its improvement is small. GradNorm instead rebalances the gradient magnitudes at the shared encoder with an adaptive weighting, down-weighting the value gradient (from $1$ to $0.04$) and up-weighting the policy gradient (from $1$ to $1.96$), and recovers a large part of the gap. This suggests that magnitude accounts for much of the failure, though not all of it. Both still fall short of decoupling, but the two are potentially complementary (PCGrad for alignment, GradNorm for magnitude).

The performance gap with DCPG is consistent with our theoretical framing (Appendix~\ref{sec:theory}). The value-loss-scaling, non-stationarity strategies, and GradNorm reduce the \emph{magnitude} of the value gradient at the shared encoder but leave its \emph{direction} largely misaligned with the policy gradient. In contrast, PCGrad corrects direction but not magnitude. DCPG instead removes the value gradient from the encoder update during the policy phase entirely, eliminating both magnitude and misalignment at once. Therefore, while these strategies confirm the mechanism we identify, addressing magnitude or direction alone leaves a gap that decoupling resolves.

\section{Limitations and Future Work}

While our findings provide strong empirical evidence, several limitations remain. Our evaluation focuses on discrete action spaces, and it remains an open question how these results generalize to pixel-based continuous control settings such as DM Control Suite~\citep{tassa2018deepmind}.
While we demonstrate DCPG as one effective solution, it introduces additional computational overhead due to its two-phase update schedule, and adds new hyperparameters (the distillation frequency $t_{\text{freq}}$, the value- and policy-phase regularization coefficients $\beta_v$ and $\beta_\pi$) that must be set. The alternate strategies evaluated in Section~\ref{sec:alternatives} offer complementary directions but do not fully close the gap with decoupling. Combining alignment-based and magnitude-based corrections is a promising direction for future work. A further open direction is the non-stationarity of the learned intrinsic reward itself. \citet{rajendran2020should} note that optimal intrinsic rewards are inherently non-stationary because they depend on the agent's current capabilities, so methods that reduce this non-stationarity must do so without over-constraining the reward.
Another direction is combining task-dependent meta-learned intrinsic rewards (LIRPG) with task-independent ones such as RND~\citep{burda2018exploration} or curiosity~\citep{pathak2017curiosity}. \citet{devidze2022explors} study such a combination on low-dimensional tabular MDPs in the mixed-reward setting; our work opens the way to extending this to the intrinsic-only setting and vision-based domains.

\section{Conclusion}

In this work, we conducted a systematic study of meta-learning intrinsic rewards in high-dimensional environments using LIRPG. We showed that, despite its success in low-dimensional control, LIRPG exhibits a consistent failure mode in visual domains when trained in the intrinsic-only setting, and only attains good performance at low intrinsic-reward coefficients in the mixed-reward setting. Our empirical analysis reveals that dense and non-stationary intrinsic rewards induce large value losses that dominate shared representation learning, leading to ineffective policy optimization. We verify this mechanism directly by measuring the policy and value gradients at the shared encoder (Section~\ref{sec:failure}, Appendix~\ref{app-sec:grad-measurements}). As a remedy, we demonstrated that decoupling policy and value optimization provides one simple and effective solution using an existing phasic policy gradient method~\citep{moon2022rethinking}. Without modifying the intrinsic reward learning formulation, this change yields a substantial average improvement in intrinsic-only performance across 49 Atari and 5 ProcGen environments, with consistent improvements in the mixed-reward setting on Atari.

\begin{ack}
This research was enabled in part by support provided by Calcul Québec (\url{https://www.calculquebec.ca}), ACENET (\url{https://www.ace-net.ca}) and the Digital Research Alliance of Canada (\url{https://alliance.ca}), through the Narval and Siku clusters. This work was supported by the NSERC Discovery Grant held by Janarthanan Rajendran. The authors declare no competing interests.
\end{ack}

\bibliographystyle{unsrtnat}
\bibliography{references}

\medskip

\small

\appendix

\section{Complete LIRPG Formulation}
\label{app-sec:lirpg-full}

This appendix provides the complete LIRPG formulation summarized in Section~\ref{sec:lirpg}.

\paragraph{Policy Gradient-based RL.}
At time step $t$, the RL agent observes the current state $s_t$ and selects an action $a_t$ according to a policy $\pi_\theta(a_t \mid s_t)$, parameterized by $\theta$. Executing this action produces an environment-defined \textit{extrinsic} reward $r^\mathrm{ex}(s_t, a_t)$ and results in a transition to the next state $s_{t+1}$. 
Policy gradient methods optimize the policy parameters $\theta$ by maximizing the expected discounted return
$J(\theta) = \mathbb{E}_{\pi_\theta}\!\left[ \sum_{t=0}^{\infty} \gamma^t \, r^\mathrm{ex}(s_t, a_t) \right]$
where $\gamma$ is the discount factor.

Actor-critic methods, a class of policy gradient algorithms, introduce a value function $V_{\phi}(s_t)$, parameterized by $\phi$, to approximate the expected return from $s_t$ and act as a critic, guiding policy updates. Advantage actor-critic methods use this value estimate to construct the advantage function $A_t$, which measures the relative quality of action $a_t$ in state $s_t$ compared to $V_{\phi}(s_t)$, improving learning stability.
For high-dimensional observations, the policy and value networks often share parameters through a shared encoder.

In all our experiments, we use Proximal Policy Optimization (PPO) \citep{schulman2017proximal}, which builds on advantage actor-critic by constraining policy updates via a clipped surrogate objective.

\paragraph{Reward settings in LIRPG.} In many tasks of interest, extrinsic rewards are often sparse, delayed, or insufficient to guide efficient learning. LIRPG~\citep{zheng2018learning} addresses this challenge by learning an \textit{intrinsic} reward function $r^\mathrm{in}_\eta(s,a)$, parameterized by $\eta$, that can augment or replace the extrinsic rewards during policy learning.
The total reward used for learning at timestep $t$ is
\begin{equation}
    r^\mathrm{ex+in}(s_t,a_t) = (1 - \lambda_\mathrm{in}) r^\mathrm{ex}(s_t, a_t) + \lambda_\mathrm{in} r^\mathrm{in}_\eta(s_t, a_t),
    \label{app-eq:reward-mixing}
\end{equation}
where $0 \leq \lambda_\mathrm{in} \leq 1$  controls the contribution of the intrinsic reward signal.  
When $0 < \lambda_\mathrm{in} < 1$, we refer to this as the \emph{mixed-reward setting}. When $\lambda_\mathrm{in} = 1$, the policy is optimized using only intrinsic rewards, which we refer to as the \emph{intrinsic-only setting}. Finally, $\lambda_\mathrm{in}=0$ corresponds to standard \emph{extrinsic-only setting}.

\paragraph{LIRPG overview.}
LIRPG follows a bi-level optimization. In the inner loop, the policy is updated with respect to $r^{\mathrm{ex+in}}$, encouraging behavior that is shaped by extrinsic and intrinsic reward signals.
Following the policy update, in the outer loop, the intrinsic reward function $r_{\eta}^\mathrm{in}$ is updated based on the evaluation of the new policy's performance under just the extrinsic reward ($r^\mathrm{ex}$) based objective. This coupling ensures that while the intrinsic reward influences policy learning, its own optimization is driven solely by environment-defined extrinsic reward performance.

\paragraph{Inner-loop.}
The inner loop of LIRPG performs standard PPO updates using the mixed-reward $r^{\mathrm{ex+in}}$. Trajectories are collected using the current policy
$\pi_{\theta_{\mathrm{old}}}$, and advantages $A_t^{\mathrm{ex+in}}$ are computed using Generalized Advantage Estimation (GAE)~\citep{schulman2015high}:
\begin{equation}
\begin{aligned}
A_t^{\mathrm{ex+in}} &= \sum_{l=0}^{T-t} (\gamma \lambda_{\mathrm{GAE}})^l \, \delta^{\mathrm{ex+in}}_{t+l}, \\
\delta^{\mathrm{ex+in}}_t &= r^{\mathrm{ex+in}}(s_t, a_t) + \gamma V^{\mathrm{ex+in}}_\phi(s_{t+1}) - V^{\mathrm{ex+in}}_\phi(s_t),
\end{aligned}
\end{equation}
where $\lambda_{\mathrm{GAE}} \in [0,1]$ controls the bias-variance tradeoff and the value function $V^{\mathrm{ex+in}}_\phi(s_{t})$, parameterized by $\phi$, approximates the expected return from $s_t$ based on the mixed-rewards $r^{\mathrm{ex+in}}$.

Let us define a policy probability ratio $\rho_t(\theta) = \pi_\theta(a_t \mid s_t)/\pi_{\theta_{\mathrm{old}}}(a_t \mid s_t)$, where $\pi_\theta$ is the current policy being optimized. The clipped PPO policy loss to be minimized is
\begin{equation}
\mathcal{L}^{\mathrm{ex+in}}_{\pi}(\theta)
=
-\mathbb{E}_t \Big[
\min \big( \rho_t(\theta) A_t^{\mathrm{ex+in}},\,
[\rho_t(\theta)]_{1-\epsilon}^{1+\epsilon} A_t^{\mathrm{ex+in}} \big)
\Big],
\label{eq:inner-policy-loss}
\end{equation}
where $[\,\cdot\,]_{1-\epsilon}^{1+\epsilon}$ denotes clipping to $[1-\epsilon, 1+\epsilon]$ to prevent excessively large updates, with  $\epsilon > 0$ as the clipping threshold.
The value function is trained via a mean-squared loss
\begin{equation}
\mathcal{L}^{\mathrm{ex+in}}_{V}(\phi)
=
\begin{aligned}[t]
\frac{1}{2}\,\mathbb{E}_t \Big[ \max\Big(
&\big( V^{\mathrm{ex+in}}_\phi(s_t) - \hat{V}_t^{\mathrm{ex+in}} \big)^2,\\
&\big( V^{\mathrm{ex+in}}_{\phi_{\mathrm{old}}}(s_t) + \big[V^{\mathrm{ex+in}}_\phi(s_t) - V^{\mathrm{ex+in}}_{\phi_{\mathrm{old}}}(s_t)\big]_{-\epsilon}^{+\epsilon} - \hat{V}_t^{\mathrm{ex+in}} \big)^2
\Big) \Big],
\end{aligned}
\label{eq:inner-value-loss}
\end{equation}
where the target $\hat{V}_t^{\mathrm{ex+in}} = A_t^{\mathrm{ex+in}} + V^{\mathrm{ex+in}}_\phi(s_t)$
is the GAE-based bootstrapped return. Here $V^{\mathrm{ex+in}}_{\phi_{\mathrm{old}}}(s_t)$ is the value predicted when the rollout was collected and $[\,\cdot\,]^{+\epsilon}_{-\epsilon}$ clips to $[-\epsilon, \epsilon]$, with the same $\epsilon$ as the policy loss. The factor $\tfrac{1}{2}$ and the value clipping follow standard PPO implementations~\citep{huang2022cleanrl}.
Exploration is encouraged through an entropy regularization term
\begin{equation}
\mathcal{L}_{H}(\theta)
=
-\mathbb{E}_t \big[ \mathcal{H}(\pi_\theta(\cdot \mid s_t)) \big].
\end{equation}
The joint inner-loop loss is given by
\begin{equation}
\mathcal{L}^{\mathrm{ex+in}}_{\mathrm{inner}}
=
\mathcal{L}^{\mathrm{ex+in}}_{\pi} + \lambda_V \mathcal{L}^{\mathrm{ex+in}}_{V} + \lambda_H \mathcal{L}_{H},
\label{app-eq:inner-loss}
\end{equation}
where $\lambda_V, \lambda_H > 0$ weight the value and entropy loss terms.
The policy and value parameters can be updated by gradient descent on the joint inner-loop loss:
\begin{align}
\theta' &= \theta - \alpha_\theta \nabla_\theta \mathcal{L}_{\mathrm{inner}}^\mathrm{ex+in},
\label{eq:inner-policy-update} \\
\phi' &= \phi - \alpha_\phi \nabla_\phi \mathcal{L}_{\mathrm{inner}}^\mathrm{ex+in},
\label{eq:inner-value-update}
\end{align}
where $\alpha_\theta$ and $\alpha_\phi$ denote the policy and value parameter learning rates, respectively. 
For notational simplicity, we present the updates in gradient descent form; in practice, all parameters both in the inner and outer loop are optimized using the Adam optimizer \citep{kingma2014adam}.
Note that the intrinsic reward parameters $\eta$ influence the inner-loop optimization of both the policy and value functions through the advantages $A_t^\mathrm{ex+in}$, which in its calculation utilizes $r^\mathrm{in}_\eta$.

\paragraph{Outer loop.}
The outer loop of LIRPG updates intrinsic reward parameters $\eta$ based on evaluation of the agent's updated policy's performance on extrinsic rewards. This requires a value function $V_{\psi}^\mathrm{ex}(s_t)$, parameterized by $\psi$, to approximate the expected return from $s_t$ based on extrinsic rewards $r^{\mathrm{ex}}$.
Concretely, after one or more inner-loop updates yielding policy parameters $\theta'$, we define the outer loop PPO policy loss computed with advantages calculated using extrinsic rewards $r^{\mathrm{ex}}$ as
\begin{equation}
\mathcal{L}^{\mathrm{ex}}_{\pi}(\theta')
=
-\mathbb{E}_t \Big[
\min \big( \rho_t(\theta') A_t^{\mathrm{ex}},\,
[\rho_t(\theta')]_{1-\epsilon}^{1+\epsilon} A_t^{\mathrm{ex}} \big)
\Big],
\label{eq:outer-policy-loss}
\end{equation}
where
\begin{equation}
\begin{aligned}
A_t^{\mathrm{ex}} &= \sum_{l=0}^{T-t} (\gamma \lambda_{\mathrm{GAE}})^l \, \delta^{\mathrm{ex}}_{t+l}, \\
\delta^{\mathrm{ex}}_t &= r^{\mathrm{ex}}(s_t, a_t) + \gamma V^{\mathrm{ex}}_\psi(s_{t+1}) - V^{\mathrm{ex}}_\psi(s_t).
\end{aligned}
\end{equation}
The intrinsic reward parameters are updated to minimize the above policy loss
\begin{equation}
\eta = \eta - \alpha_{\eta} \nabla_\eta \mathcal{L}_{\pi}^\mathrm{ex}(\theta'),
\end{equation}
where $\alpha_\eta$ is the learning rate for the intrinsic reward optimization. Since the outer loop policy loss $\mathcal{L}_{\pi}^\mathrm{ex}$ depends on $\eta$ through the updated parameters $\theta'$, $\nabla_\eta \mathcal{L}_{\pi}^\mathrm{ex}(\theta')$ expands via the chain rule as
\begin{equation}
\nabla_\eta \mathcal{L}_{\pi}^\mathrm{ex}(\theta')
= \nabla_{\theta'} \mathcal{L}_{\pi}^\mathrm{ex}(\theta') \nabla_\eta \theta'.
\end{equation}
In practice, we perform one meta-update of $\eta$ after every inner-loop minibatch update, computing the outer loss on the same minibatch. Inner-loop gradients are clipped to a global norm of 0.5; the clipping factor is treated as a constant when differentiating through the inner update. On Atari, the intrinsic reward learning rate is annealed together with the agent's learning rate.
The value function $V_\psi^\mathrm{ex}$ is also trained in the outer loop via minimizing a mean-squared loss
\begin{equation}
\mathcal{L}^{\mathrm{ex}}_{V}(\psi)
=
\begin{aligned}[t]
\frac{1}{2}\,\mathbb{E}_t \Big[ \max\Big(
&\big( V^{\mathrm{ex}}_\psi(s_t) - \hat{V}_t^{\mathrm{ex}} \big)^2,\\
&\big( V^{\mathrm{ex}}_{\psi_{\mathrm{old}}}(s_t) + \big[V^{\mathrm{ex}}_\psi(s_t) - V^{\mathrm{ex}}_{\psi_{\mathrm{old}}}(s_t)\big]_{-\epsilon}^{+\epsilon} - \hat{V}_t^{\mathrm{ex}} \big)^2
\Big) \Big],
\end{aligned}
\label{eq:outer-value-loss}
\end{equation}
where the target $\hat{V}_t^{\mathrm{ex}} = A_t^{\mathrm{ex}} + V^{\mathrm{ex}}_\psi(s_t)$
is the GAE-based bootstrapped return.

\section{Experimental Details}
\label{app-sec:exp-details}
This section provides the full experimental configuration required to reproduce our results, including optimization hyperparameters, evaluation protocol, and training budgets. Unless otherwise stated, all reported results use the default hyperparameters summarized in Table~\ref{tab:ppo-hparams}. Additionally, both the inner loop and outer loop optimizations are performed with the Adam optimizer \citep{kingma2014adam}. The Atari and MuJoCo PPO hyperparameters follow ~\citet{schulman2017proximal}; the ProcGen PPO hyperparameters match the "easy" settings from~\citet{cobbe2020leveraging, cobbe2021phasic}.

\begin{table}[h]
\centering
\small
\caption{Default PPO and LIRPG hyperparameters for Atari, MuJoCo, and ProcGen.}
\label{tab:ppo-hparams}
\begin{tabular}{l c c c}
\hline
\textbf{Hyperparameter} & \textbf{Atari} & \textbf{MuJoCo} & \textbf{ProcGen} \\
\hline
Learning rate (policy/value) & $2.5\times10^{-4}$ & $3\times10^{-4}$ & $5\times10^{-4}$ \\
Intrinsic reward learning rate & $2.5\times10^{-4}$ & $1\times10^{-4}$ & $5\times10^{-4}$ \\
Total timesteps & 10M & 1M & 25M \\
No. of parallel envs (\texttt{num\_envs}) & 8 & 1 & 64 \\
Steps per policy rollout (\texttt{num\_steps}) & 128 & 2048 & 256 \\
Discount factor $\gamma$ & 0.99 & 0.99 & 0.999 \\
GAE $\lambda_{GAE}$ & 0.95 & 0.95 & 0.95 \\
Clip coefficient & 0.1 & 0.2 & 0.2 \\
Entropy coefficient & 0.01 & 0.0 & 0.01 \\
Value loss coefficient & 0.5 & 0.5 & 0.5 \\
Update epochs & 4 & 10 & 3 \\
Number of minibatches & 4 & 32 & 8 \\
Gradient clipping & 0.5 & 0.5 & 0.5 \\
Anneal learning rate & True & False & False \\
Training levels (\texttt{num\_levels}) & -- & -- & 200 \\
Distribution mode & -- & -- & easy \\
\hline
\end{tabular}
\end{table}

For all evaluations, we report normalized scores to enable comparison and aggregation across environments with heterogeneous reward scales. For each run, we compute a raw performance score as the mean episodic return over the final 100 training episodes. We then apply min-max normalization defined as
\begin{equation}
\label{eq:score-norm}
\mathrm{Score}_{\mathrm{norm}} = 
\frac{\mathrm{Score} - \mathrm{Score}_{\mathrm{random}}}
{\mathrm{Score}_{\mathrm{max}} - \mathrm{Score}_{\mathrm{random}}},
\end{equation}
where $\mathrm{Score}_{\mathrm{random}}$ denotes the performance of a randomly initialized policy in the given environment, and $\mathrm{Score}_{\mathrm{max}}$ denotes the best performance achieved by any algorithm evaluated on that environment. $\mathrm{Score}_{\mathrm{random}}$ is the median over 3 seeds of a randomly initialized, untrained policy, and $\mathrm{Score}_{\mathrm{max}}$ is the best single seed of any run reported on that environment. On Venture no run scored above the random-policy return of 0, so its normalized score is 0 for every method.

\subsection{Compute Resources}
\label{app-sec:compute}

All experiments were run with 3 seeds per configuration. We report compute details for each environment suite below.

\paragraph{Atari.}
Atari experiments were run on a shared node with an NVIDIA Quadro RTX 6000 GPU (24\,GB VRAM), a 36-core Intel Xeon Gold 6248 CPU (2.5\,GHz), and 48\,GB RAM, with 9 runs executing concurrently on the same node. Approximate wall-clock times per run were: \texttt{PPO} $\approx$ 6 hours, \texttt{PPO-LIRPG} $\approx$ 12 hours, and \texttt{PPO-LIRPG (DCPG)} $\approx$ 16 hours. The times reported in Table~\ref{tab:compute} reflect how long the above compute was used, and is not accumulated for each run sharing the nodes.

\paragraph{MuJoCo.}
MuJoCo experiments were run on CPU only, using 2 cores of an Intel Xeon Gold 6248 CPU (2.5\,GHz) and 2\,GB RAM per run. Approximate wall-clock times per run were: \texttt{PPO} $\approx$ 4 hours and \texttt{PPO-LIRPG} $\approx$ 8 hours.

\paragraph{ProcGen.}
ProcGen experiments were run on an NVIDIA A100 SXM4 GPU (40\,GB VRAM), a 16-core AMD EPYC 7413 CPU (2.65\,GHz), and 64\,GB RAM per run. Approximate wall-clock times per run were: \texttt{PPO} $\approx$ 3 hours, \texttt{PPO-LIRPG} $\approx$ 7 hours, and \texttt{PPO-LIRPG (DCPG)} $\approx$ 9 hours.

\paragraph{Total compute estimate.}
Table~\ref{tab:compute} summarizes the estimated total compute across all experiments reported in the main paper, excluding preliminary and ablation runs.

\begin{table}[h]
\centering
\caption{Estimated total compute for main experiments. Atari runs were executed 9 per node concurrently. The times reflect node usage rather than accumulated usage of each run.}
\label{tab:compute}
\begin{tabular}{llccc}
\toprule
Suite & Algorithm & Runs & Time/Run & Total \\
\midrule
\multirow{3}{*}{Atari}   & PPO                  & 147/9 & 6\,hrs  & 98\,hrs \\
                          & PPO-LIRPG            & 147/9 & 12\,hrs & 196\,hrs \\
                          & PPO-LIRPG (DCPG)     & 147/9 & 16\,hrs & 261\,hrs \\
\midrule
\multirow{2}{*}{MuJoCo}  & PPO                  & 21  & 4\,hrs  & 84\,hrs \\
                          & PPO-LIRPG            & 21  & 8\,hrs  & 168\,hrs \\
\midrule
\multirow{3}{*}{ProcGen} & PPO                  & 15  & 3\,hrs  & 45\,hrs \\
                          & PPO-LIRPG            & 15  & 7\,hrs  & 105\,hrs \\
                          & PPO-LIRPG (DCPG)     & 15  & 9\,hrs  & 135\,hrs \\
\midrule
\multicolumn{4}{r}{\textbf{Total}} & \textbf{1{,}092\,hrs} \\
\bottomrule
\end{tabular}
\end{table}

\noindent The above estimates cover only the main experiments reported in the paper. Additional compute was consumed by: (i) hyperparameter tuning of the intrinsic reward coefficient $\lambda_\mathrm{in}$ in the Atari mixed-reward setting, which required 7 configurations for each of the 7 environments used for analysis; (ii) the regularization ablation on the 7-game Atari analysis subset (Appendix~\ref{app-subsec:reg-ablation}), which adds four DCPG variants on top of the main runs; (iii) the value-scaling and parameter-sharing baselines on the analysis subset; and (iv) preliminary runs during development. We estimate the total compute across the full project, including the above, to be approximately $2.5\times$ the main experiment cost, giving a total estimate of roughly 2{,}730 GPU/CPU hours.

\subsection{Model Architectures}
\label{app-sec:model-arch}

This section details the neural architectures used for all components of the agent, including encoders, policy and value heads, and intrinsic reward models. Architectural choices are kept consistent with standard baselines.

\subsubsection{Base Encoders}
\label{app-subsec:base-encoders}

We employ standard encoder architectures for each domain. For Atari, we use the canonical convolutional network introduced by \citet{mnih2013playing}, which has been widely adopted in deep RL including LIRPG~\citep{zheng2018learning}.

\begin{itemize}[leftmargin=*,nolistsep]
    \item Conv(32, $8\times8$, stride 4) + ReLU
    \item Conv(64, $4\times4$, stride 2) + ReLU
    \item Conv(64, $3\times3$, stride 1) + ReLU
    \item Flatten
    \item Linear($64\times7\times7 \rightarrow 512$) + ReLU
\end{itemize}

For MuJoCo, we use a lightweight two-layer MLP encoder consistent with that used in~\citet{zheng2018learning} for A2C.
\begin{itemize}[leftmargin=*,nolistsep]
    \item Linear(input, 64) + Tanh
    \item Linear(64, 64) + Tanh
\end{itemize}

For ProcGen, we use the IMPALA-style residual encoder~\citep{espeholt2018impala} used in~\citet{cobbe2021phasic}. The encoder consists of three convolutional sequences with output channels 16, 32, and 32, followed by a flatten and linear projection to a 256-dimensional feature vector. ProcGen observations are resized from $64 \times 64$ to $84 \times 84$ (area interpolation), so that the intrinsic reward network can use the Atari encoder.
\begin{itemize}[leftmargin=*,nolistsep]
    \item For each $c \in \{16, 32, 32\}$: Conv($c$, $3\times3$, padding 1) $\rightarrow$ MaxPool($3\times3$, stride 2, padding 1) $\rightarrow$ ResBlock($c$) $\rightarrow$ ResBlock($c$), where each ResBlock is ReLU $\rightarrow$ Conv($c$, $3\times3$, padding 1) $\rightarrow$ ReLU $\rightarrow$ Conv($c$, $3\times3$, padding 1) with an identity skip connection.
    \item Flatten $\rightarrow$ ReLU $\rightarrow$ Linear($3872 \rightarrow 256$) $\rightarrow$ ReLU
\end{itemize}

\subsubsection{Prediction Heads}

Table~\ref{tab:heads} summarizes the architecture of all prediction heads used for policy learning, mixed-value prediction, intrinsic reward prediction, and extrinsic value prediction. The intrinsic reward head outputs a scalar reward signal using a Tanh activation to bound the magnitude of intrinsic rewards, while value heads remain unbounded.

\begin{table}[h]
\centering
\small
\caption{Output heads for policy, value, and intrinsic reward.}
\label{tab:heads}
\begin{tabular}{l l}
\hline
\textbf{Module} & \textbf{Architecture} \\
\hline
Atari Policy & Linear(512, $|\mathcal{A}|$) \\
Atari Value & Linear(512, 1) \\
ProcGen Policy & Linear(256, $|\mathcal{A}|$) \\
ProcGen Value & Linear(256, 1) \\
MuJoCo Actor Mean & Linear(64, action dim) \\
MuJoCo Actor LogStd & Learned parameter \\
MuJoCo Value & Linear(64, 1) \\
Atari Intrinsic Reward $r^{\mathrm{in}}$ & Linear(output dim, $|\mathcal{A}|$) + Tanh \\
MuJoCo, ProcGen Intrinsic Reward $r^{\mathrm{in}}$ & Linear(output dim, 1) + Tanh \\
Extrinsic Value $V_{ex}$ & Linear(output dim, 1) \\
\hline
\end{tabular}
\end{table}

On Atari the intrinsic reward head outputs one value per action and $r^{\mathrm{in}}(s,a)$ is the entry of the taken action; on MuJoCo the state and action are concatenated as input.

\subsubsection{Parameter Sharing}

Consistent with prior LIRPG implementations, we use different sharing schemes across domains:
\begin{itemize}[leftmargin=*,nolistsep]
    \item \textbf{Atari}: Policy and value share the base encoder; intrinsic reward function and extrinsic value also share a base encoder.
    \item \textbf{ProcGen}: Policy and value share the IMPALA base encoder; the intrinsic reward function and extrinsic value share a separate Atari-style convolutional encoder (Appendix~\ref{app-subsec:base-encoders}) applied to the resized RGB frames.
    \item \textbf{MuJoCo}: All networks use separate encoders.
\end{itemize}

\subsection{Intrinsic Reward Coefficient Selection}
\label{app-sec:reward-coef}

This section documents the selection of intrinsic reward coefficients used in experiments where a fixed mixture of intrinsic and extrinsic rewards is applied. Since the scale of intrinsic rewards can vary significantly across environments and methods, careful tuning of this coefficient is necessary for fair comparisons.

For each environment, we perform validation sweeps over candidate intrinsic reward coefficients and select the best-performing value. Specifically, we search over \{0.01, 0.1, 0.3, 0.7, 0.9, 0.99\}. Table~\ref{tab:lambda-atari} reports the selected coefficients for both standard LIRPG and LIRPG combined with DCPG for Atari, and Table~\ref{tab:lambda-mujoco} reports the coefficients for standard LIRPG for MuJoCo. The coefficients are selected on the same 3 seeds that Figure~\ref{fig:atari-ppg-combined} reports, so the mixed-reward results in that figure are optimistic. To measure how optimistic, we rerun the mixed-reward comparison on 3 held-out seeds that were not used for selection, using the coefficients in Table~\ref{tab:lambda-atari} for LIRPG and $\lambda_\mathrm{in} = 0.5$ for LIRPG + DCPG. On the held-out seeds, the aggregate normalized score is $0.709$ $[0.694, 0.723]$ with DCPG and $0.677$ $[0.588, 0.735]$ without it (mean and 95\% stratified-bootstrap confidence interval), compared with $0.812$ $[0.780, 0.848]$ and $0.715$ $[0.650, 0.772]$ on the selection seeds. Our central claims concern the intrinsic-only setting, which involves no $\lambda_\mathrm{in}$ tuning.

\begin{table}[h]
\centering
\small
\caption{Chosen intrinsic reward coefficients $\lambda_\mathrm{in}$ in Atari.}
\label{tab:lambda-atari}
\begin{tabular}{l c c}
\hline
\textbf{Environment} & \textbf{LIRPG} & \textbf{LIRPG + DCPG} \\
\hline
BeamRider & 0.3 & 0.1 \\
Breakout & 0.01 & 0.01 \\
Enduro & 0.01 & 0.9 \\
Pong & 0.1 & 0.99 \\
Q*bert & 0.01 & 0.3 \\
Seaquest & 0.1 & 0.01 \\
SpaceInvaders & 0.01 & 0.9 \\
\hline
\end{tabular}
\end{table}

\begin{table}[h]
\centering
\small
\caption{Chosen intrinsic reward coefficients $\lambda_\mathrm{in}$ in MuJoCo.}
\label{tab:lambda-mujoco}
\begin{tabular}{l c}
\hline
\textbf{Environment} & \textbf{LIRPG} \\
\hline
HalfCheetah-v4 & 0.99 \\
Hopper-v4 & 0.99 \\
Walker2d-v4 & 0.7 \\
InvertedPendulum-v4 & 0.3 \\
InvertedDoublePendulum-v4 & 0.1 \\
Swimmer-v4 & 0.99 \\
Reacher-v4 & 0.01 \\
\hline
\end{tabular}
\end{table}

\subsection{DCPG Optimization Details}
\label{app-sec:dcpg-opt}

This section provides the optimization details specific to Delayed Critic Policy Gradient (DCPG). DCPG is applied only to Atari and ProcGen, as MuJoCo networks use separate encoders and decoupling is therefore unnecessary. The DCPG-specific hyperparameters are reported in Table~\ref{tab:dcpg-hparams} and are fixed across all reward settings. DCPG modifies only the inner-loop optimization of LIRPG; the outer loop remains unchanged.

Our implementation follows \citet{moon2022rethinking} with the following differences:
\begin{itemize}[leftmargin=*,nolistsep]
    \item \textbf{Policy-phase value regularization.} We set $\beta_v = 0$, following \citet{wang2023ppg}, in all main experiments, whereas DCPG uses $\beta_v = 1$.
    \item \textbf{Policy phase update epochs.} We retain PPO's default number of policy phase update epochs (4 for Atari, 3 for ProcGen) rather than reducing to 1 as in the original DCPG. This choice is deliberate: it isolates the effect of decoupling from changes to the policy update schedule.
    \item \textbf{Value phase update structure.} Whereas DCPG makes six passes over the buffer in each value phase, in minibatches of 4 whole environment trajectories (1024 states), we instead perform $k_v$ minibatch updates of $m_v$ individual states sampled with replacement.
    \item \textbf{Buffer size.} DCPG keeps every rollout collected since the previous value phase (32). We keep the most recent $t_{\text{off}} = 16$, so each value phase trains on the newest half of those rollouts.
    \item \textbf{Optimizer.} DCPG maintains separate optimizers for the policy and value phases. We use a single shared optimizer across both phases, to keep the modification to standard PPO-LIRPG as small as possible.
\end{itemize}

\begin{table}[h]
\centering
\small
\caption{Fixed DCPG hyperparameters. See text for differences relative to \citet{moon2022rethinking}.}
\label{tab:dcpg-hparams}
\begin{tabular}{l c c}
\hline
\textbf{Hyperparameter} & \textbf{Atari} & \textbf{ProcGen} \\
\hline
$t_{\text{freq}}$ (value phase frequency) & 32 & 32 \\
$t_{\text{off}}$ (buffer size, in rollouts) & 16 & 16 \\
$k_v$ (number of value minibatch updates) & 256 & 64 \\
$m_v$ (value minibatch size) & 256 & 256 \\
$\beta_{\pi}$ (policy regularization) & 1 & 1 \\
$\beta_v$ (value regularization, main experiments) & 0 & 0 \\
\hline
\end{tabular}
\end{table}

\subsection{Practice-Match Implementation Details}
\label{app-sec:practice-match}

We follow the practice-match algorithm of \citet{rajendran2020should}, whose original experiments use A2C as the base RL algorithm; we instantiate the protocol on top of PPO-LIRPG with DCPG. We retain all LIRPG implementation details from the main experiments (Tables~\ref{tab:ppo-hparams}, \ref{tab:dcpg-hparams}; Appendices~\ref{app-sec:exp-details}, \ref{app-sec:model-arch}, \ref{app-sec:dcpg-opt}) except for the value-network and intrinsic-reward architecture changes described below. All DCPG-specific hyperparameters used for the practice-match runs match those reported for Atari in Table~\ref{tab:dcpg-hparams}, and the total training budget (10M environment steps in total, practice and match phases combined), 3 seeds per configuration, and remaining PPO settings match the Atari defaults in Table~\ref{tab:ppo-hparams}.

\paragraph{Practice and match environments.}
We use the same Atari environment for both practice and match phases (i.e., the practice and match environments are identical), with the only distinction being which reward signal drives policy learning: during match phases the agent learns from the extrinsic reward $r^{\mathrm{ex}}$, while during practice phases the extrinsic reward is unavailable and the agent learns from the meta-learned intrinsic reward $r^{\mathrm{in}}_\eta$ alone. The agent receives a binary match-tag input at every timestep that distinguishes the two phases. All parallel environment workers begin with a match phase, and each worker alternates between match and practice phases. A match phase lasts one episode. A practice phase lasts a fixed number of environment steps (Table~\ref{tab:practice-hparams}), after which the environment is reset and a match phase begins.

\paragraph{Value-network and intrinsic-reward architecture.}
In the standard LIRPG setup (Appendix~\ref{app-sec:model-arch}), the intrinsic-reward function $r^{\mathrm{in}}_\eta$ and the extrinsic value function $V^{\mathrm{ex}}_\psi$ share a base encoder. Following~\citet{rajendran2020should}, in the practice-match setting we instead make $r^{\mathrm{in}}_\eta$ a standalone network and replace the separate $V^{\mathrm{ex}}_\psi$ network with a single match-tag-conditioned value function. Additionally, following~\citet{rajendran2020should}, we embed the match tag into a 512-dimensional vector and add it to the penultimate-layer activations of both the value and policy networks. The value function is then interpreted as $V^{\mathrm{ex}}$ when the match tag is 1 and as the intrinsic-only value function $V^{\mathrm{in}}$ when the match tag is 0, eliminating the need for a separate extrinsic value network.

\paragraph{Per-environment hyperparameters.}
The number of environment steps per practice phase and the match replay buffer size used for the meta-gradient update of $\eta$ are environment-specific. Table~\ref{tab:practice-hparams} reports the values used in our experiments. We use the off-policy variant of the practice-match meta-gradient from \citet{rajendran2020should}: as in their Atari experiments, the meta-gradient update for $\eta$ is computed on a batch of recent match transitions sampled from a replay buffer, with an importance-sampling correction for the change in policy. The meta-objective, in place of their A2C loss, is the PPO clipped surrogate used in our other LIRPG experiments plus $\lambda_V$ times the value loss $\tfrac{1}{2}\big(V^{\mathrm{ex}}_{\phi'}(s_t) - \hat{V}^{\mathrm{ex}}_t\big)^2$, where $V^{\mathrm{ex}}$ is the match-tag-conditioned value function with the match tag set to 1. Both terms are evaluated at the inner-loop-updated parameters $\theta'$ and $\phi'$, so both reach $\eta$ through the inner-loop update. Here $\hat{V}^{\mathrm{ex}}_t = r^{\mathrm{ex}}(s_t, a_t) + \gamma V^{\mathrm{ex}}_\phi(s_{t+1})$ is a one-step target, and the advantage is $A^{\mathrm{ex}}_t = \hat{V}^{\mathrm{ex}}_t - V^{\mathrm{ex}}_\phi(s_t)$. Each meta-update samples 1{,}000 match transitions from the replay buffer.

\begin{table}[h]
\centering
\small
\caption{Per-environment practice-match hyperparameters.}
\label{tab:practice-hparams}
\begin{tabular}{l c c}
\hline
\textbf{Environment} & \textbf{Practice steps per phase} & \textbf{Match replay buffer size} \\
\hline
BeamRider & 960  & 19{,}200 \\
Breakout  & 180  & 1{,}800  \\
Enduro    & 2{,}600 & 26{,}000 \\
Pong      & 600  & 9{,}000 \\
\hline
\end{tabular}
\end{table}

\subsection{Reward and Observation Preprocessing}
\label{app-sec:preprocessing}
Rewards are clipped to their sign on Atari. On MuJoCo and ProcGen, rewards are divided by a running estimate of the standard deviation of the discounted return and clipped to $[-10, 10]$, as in CleanRL~\citep{huang2022cleanrl}; MuJoCo observations are also normalized and clipped to $[-10, 10]$. Episodic returns are always reported on the raw, unnormalized rewards. ProcGen level sampling is not seeded.

\section{Theoretical Analysis: Intrinsic-Only Inner Loop}
\label{sec:theory}

We analyze the failure mode of LIRPG in the setting where the inner loop is trained using \emph{only intrinsic rewards}. We show that (i) when intrinsic rewards have a per-step variance floor and non-negative temporal covariance, as is plausible while the reward is still changing, the value targets have high variance, (ii) this lower-bounds the magnitude of value gradients at the shared encoder, and (iii) when these value gradients are large relative to policy gradients, the encoder update is dominated by the value loss and is at most weakly aligned with the policy gradient. The analysis is conducted at a single outer-loop iteration $k$; multi-iteration implications are discussed in Section~\ref{sec:theory-discussion}.

\paragraph{Notation.}
Throughout this appendix we follow the notation of the main text (Section~\ref{sec:lirpg}): $\eta$ denotes the intrinsic-reward parameters, $\phi$ the (mixed-)value parameters, $\theta$ the policy parameters, and $\theta_e$ the parameters of the encoder shared between the policy and value networks (so $\theta_e \subset \theta$ and $\theta_e \subset \phi$ in the shared-encoder regime of Section~\ref{sec:hd-envs}). We write $\eta_k$ for the value of the intrinsic-reward parameters at outer-loop iteration $k$.

\subsection{Setup and Standing Assumptions}
\label{app-subsec:theory-setup}

Let $r_t^\mathrm{in}(s_t,a_t;\eta_k)$ denote the intrinsic reward at time $t$ produced by intrinsic-reward parameters $\eta_k$. In the intrinsic-only inner loop, the value function $V_\phi^{\mathrm{ex+in}}$ regresses the discounted return
\begin{equation}
G_t^{(k)} = \sum_{i=0}^{\infty} \gamma^i \, r_{t+i}^\mathrm{in}(s_{t+i},a_{t+i};\eta_k).
\end{equation}
For brevity we write $r_{t+i}^\mathrm{in}$ for $r_{t+i}^\mathrm{in}(s_{t+i},a_{t+i};\eta_k)$ when no ambiguity arises.

We collect the standing assumptions used throughout the analysis. Each result will state explicitly which subset it relies on.

\begin{enumerate}[label=(A\arabic*),leftmargin=*]
    \item \label{ass:bounded} \emph{Bounded intrinsic rewards.} The intrinsic reward function uses a $\tanh$ output activation (Section~\ref{sec:hd-envs}), so $r_t^\mathrm{in} \in (-1,1)$ almost surely for all $t$ and $k$. In particular, $\mathrm{Var}[r_t^\mathrm{in}] \le 1$.
    \item \label{ass:discount} \emph{Discount factor.} $\gamma \in (0,1)$.
    \item \label{ass:lower-var} \emph{Per-step variance lower bound.} There exists $\sigma^2 > 0$ such that $\mathrm{Var}[r_{t+i}^\mathrm{in}(\eta_k) \mid s_t] \ge \sigma^2$ for all $i \ge 0$ and almost every $s_t$. This is a worst-case condition that may fail once the intrinsic reward function stabilizes; the bound is therefore most informative early in training or shortly after a large meta-gradient update, consistent with our empirical observation that value loss is largest in early training and decreases when $\eta$ is frozen (Figure~\ref{fig:losses-in}).
    \item \label{ass:nonneg-cov} \emph{Non-negative temporal covariance.} $\mathrm{Cov}(r_{t+i}^\mathrm{in}, r_{t+j}^\mathrm{in} \mid s_t) \ge 0$ for all $i \ne j$ and almost every $s_t$. This is conservative; rewards produced by a smooth neural network are typically positively autocorrelated across nearby timesteps, which would only strengthen the variance bound below.
    \item \label{ass:value-lower} \emph{Encoder gradient lower bound for the value loss.} There exists $\alpha > 0$ such that $\mathbb{E}\big[\|\nabla_{\theta_e}\mathcal{L}_V\|\big] \ge \alpha \cdot \mathbb{E}[\mathcal{L}_V]$. We do not assume a matching upper bound. The condition asserts that a non-vanishing fraction of the value-loss signal reaches the shared encoder rather than being absorbed entirely by the value head; this is reasonable in our architecture, where the shared encoder is a deep convolutional network and the value head is a single linear layer (Appendix~\ref{app-sec:model-arch}). We discuss the limits of this assumption in Section~\ref{sec:theory-discussion}.
    \item \label{ass:misalign} \emph{Misalignment of policy and value gradients at the encoder.} Let $g_\pi := \nabla_{\theta_e}\mathcal{L}_\pi$ and $g_V := \lambda_V\,\nabla_{\theta_e}\mathcal{L}_V$ denote the policy and value contributions to the encoder gradient under the joint inner-loop loss (Eq.~\ref{app-eq:inner-loss}); we use this $\lambda_V$-absorbed convention throughout the analysis. There exists $c_0 \in [0,1]$ with $c_0 \ll 1$ such that the cosine similarity satisfies $|\cos(g_V,g_\pi)| \le c_0$ (since cosine is scale-invariant under positive rescaling, this is equivalent to a bound on $|\cos(\nabla_{\theta_e}\mathcal{L}_V,\nabla_{\theta_e}\mathcal{L}_\pi)|$). This formalizes the intuition that the directions improving value prediction and improving policy quality at a shared encoder are largely unrelated (close to orthogonal); it is consistent with observations that policy and value objectives are poorly aligned at a shared encoder~\citep{cobbe2021phasic,bengio2020interference}.
\end{enumerate}

\ref{ass:bounded} and \ref{ass:discount} hold by construction in our setting. \ref{ass:lower-var} through \ref{ass:misalign} are the substantive assumptions and are referenced explicitly in the statements below.

\subsection{Variance of Value Targets}

We first lower-bound the variance of the value targets. Non-stationarity of the intrinsic reward motivates the variance condition~\ref{ass:lower-var} but does not imply it on its own. The result is purely a statement about the variance of a discounted sum and does not yet involve the value network.

\begin{proposition}[Variance of Intrinsic Returns]
\label{prop:variance}
Under~\ref{ass:bounded} and~\ref{ass:discount}, $G_t^{(k)}$ has finite variance and
\begin{equation}
\label{eq:var-decomp}
\mathrm{Var}[G_t^{(k)}]
= \sum_{i=0}^{\infty} \gamma^{2i}\, \mathrm{Var}\big[r_{t+i}^\mathrm{in}\big]
+ 2 \sum_{0 \le i < j} \gamma^{i+j}\, \mathrm{Cov}\big(r_{t+i}^\mathrm{in}, r_{t+j}^\mathrm{in}\big).
\end{equation}
\end{proposition}

\begin{proof}
By~\ref{ass:bounded}, $|\gamma^i r_{t+i}^\mathrm{in}| \le \gamma^i$ almost surely. Hence for the partial sums $S_N := \sum_{i=0}^{N} \gamma^i r_{t+i}^\mathrm{in}$ and any $N > M \ge 0$,
\[
|S_N - S_M| \;\le\; \sum_{i=M+1}^{N} \gamma^i \;\le\; \frac{\gamma^{M+1}}{1-\gamma} \quad \text{a.s.,}
\]
which tends to $0$ as $M \to \infty$ by~\ref{ass:discount}. Therefore $\{S_N\}$ is Cauchy in $L^\infty$ and a fortiori in $L^2$, so $S_N \to G_t^{(k)}$ in $L^2$ and $\mathrm{Var}[G_t^{(k)}] = \lim_{N\to\infty} \mathrm{Var}[S_N]$ is finite. For the decomposition, set $X_i := \gamma^i r_{t+i}^\mathrm{in}$ and apply the standard variance-of-a-sum identity to $S_N$,
\begin{align*}
\mathrm{Var}\Big[\textstyle\sum_{i=0}^{N} X_i\Big]
 &= \sum_{i=0}^{N} \mathrm{Var}[X_i] + 2 \sum_{0 \le i < j \le N} \mathrm{Cov}(X_i, X_j) \\
 &= \sum_{i=0}^{N} \gamma^{2i}\,\mathrm{Var}[r_{t+i}^\mathrm{in}] + 2 \sum_{0 \le i < j \le N} \gamma^{i+j}\, \mathrm{Cov}(r_{t+i}^\mathrm{in}, r_{t+j}^\mathrm{in}).
\end{align*}
The double sum is absolutely convergent: $\sum_{i,j} \gamma^{i+j} |\mathrm{Cov}(r_{t+i}^\mathrm{in}, r_{t+j}^\mathrm{in})| \le (\sum_i \gamma^i)^2 = 1/(1-\gamma)^2 < \infty$ using Cauchy-Schwarz with~\ref{ass:bounded}. Taking $N \to \infty$ and interchanging the limit and the double sum yields the stated identity.
\end{proof}

\paragraph{Implication.}
Both terms in Eq.~\eqref{eq:var-decomp} are sensitive to changes in $\eta_k$: each meta-gradient update can shift the conditional distribution of $r_t^\mathrm{in}$, increasing $\mathrm{Var}[r_t^\mathrm{in}]$ and the temporal covariances.

\begin{corollary}[Variance Lower Bound under Non-Stationarity]
\label{cor:nonstationarity}
Under~\ref{ass:bounded},~\ref{ass:discount},~\ref{ass:lower-var}, and~\ref{ass:nonneg-cov}, for almost every $s_t$,
\begin{equation}
\mathrm{Var}[G_t^{(k)} \mid s_t] \;\ge\; \frac{\sigma^2}{1-\gamma^2}.
\end{equation}
Taking expectation over $s_t$ yields the same lower bound on $\mathrm{Var}[G_t^{(k)}]$.
\end{corollary}

\begin{proof}
The variance decomposition of Proposition~\ref{prop:variance} applies conditionally on $s_t$. By~\ref{ass:nonneg-cov} the conditional covariance terms are non-negative, so dropping them and applying~\ref{ass:lower-var} gives
\[
\mathrm{Var}[G_t^{(k)} \mid s_t] \;\ge\; \sum_{i=0}^{\infty} \gamma^{2i}\, \mathrm{Var}[r_{t+i}^\mathrm{in} \mid s_t] \;\ge\; \sigma^2 \sum_{i=0}^{\infty} \gamma^{2i} \;=\; \frac{\sigma^2}{1-\gamma^2},
\]
where the geometric series converges by~\ref{ass:discount}. The unconditional bound follows by the tower property: $\mathrm{Var}[G_t^{(k)}] \ge \mathbb{E}_{s_t}[\mathrm{Var}[G_t^{(k)} \mid s_t]] \ge \sigma^2/(1-\gamma^2)$.
\end{proof}

\paragraph{Interpretation.}
When~\ref{ass:lower-var} and~\ref{ass:nonneg-cov} hold, the value targets have high variance, especially for large discount factors. The bound is sharpest under the worst-case lower bound \ref{ass:lower-var}; in practice, the variance can be substantially larger because of the (typically positive) covariance terms that we discarded.

\subsection{From Value Targets to Value Loss}

The value network minimizes
\begin{equation}
\mathcal{L}_V(\phi) = \mathbb{E}\big[(V_\phi^{\mathrm{ex+in}}(s_t) - G_t^{(k)})^2\big],
\end{equation}
where the expectation is over states $s_t$ visited by the current policy and over the random return $G_t^{(k)}$ given $s_t$.

\begin{proposition}[Value-Loss Lower Bound]
\label{prop:value_loss}
Under~\ref{ass:bounded} and~\ref{ass:discount},
\begin{equation}
\mathbb{E}[\mathcal{L}_V] \;\ge\; \mathbb{E}_{s_t}\!\big[\mathrm{Var}(G_t^{(k)} \mid s_t)\big].
\end{equation}
If, in addition,~\ref{ass:lower-var} and~\ref{ass:nonneg-cov} hold, then
\begin{equation}
\mathbb{E}[\mathcal{L}_V] \;\ge\; \frac{\sigma^2}{1-\gamma^2}.
\end{equation}
\end{proposition}

\begin{proof}
By the bias-variance decomposition applied conditional on $s_t$,
\[
\mathbb{E}\big[(V_\phi^{\mathrm{ex+in}}(s_t) - G_t^{(k)})^2 \mid s_t\big]
\;=\; \mathrm{Var}(G_t^{(k)} \mid s_t) + \big(\mathbb{E}[G_t^{(k)} \mid s_t] - V_\phi^{\mathrm{ex+in}}(s_t)\big)^2,
\]
and the squared-bias term is non-negative. Taking expectation over $s_t$ yields the first inequality. The second follows by applying the conditional bound of Corollary~\ref{cor:nonstationarity} pointwise in $s_t$ and then taking expectation.
\end{proof}

\paragraph{Implication.}
High return variance directly lower-bounds the value loss, independent of function-approximation error. The bound holds even for an optimally trained value network (zero bias), and is tightest in that regime.

\subsection{From Value Loss to Encoder Gradients}

A large value loss does not automatically imply a large gradient at the shared encoder; the gradient could in principle be absorbed entirely by the value head's parameters. \ref{ass:value-lower} rules this out by asserting that a non-vanishing fraction of the value-loss signal reaches the encoder. Combining \ref{ass:value-lower} with Proposition~\ref{prop:value_loss} immediately gives the lemma below.

\begin{lemma}[Encoder Gradient Lower Bound for the Value Loss]
\label{lemma:gradient}
Under~\ref{ass:bounded},~\ref{ass:discount},~\ref{ass:lower-var},~\ref{ass:nonneg-cov}, and~\ref{ass:value-lower}, the value contribution to the encoder gradient $g_V := \lambda_V\,\nabla_{\theta_e}\mathcal{L}_V$ (cf.~\ref{ass:misalign}) satisfies
\begin{equation}
\mathbb{E}\big[\|g_V\|\big] \;=\; \lambda_V\,\mathbb{E}\big[\|\nabla_{\theta_e} \mathcal{L}_V\|\big] \;\ge\; \lambda_V\,\alpha \cdot \mathbb{E}[\mathcal{L}_V] \;\ge\; \frac{\lambda_V\,\alpha\,\sigma^2}{1-\gamma^2}.
\end{equation}
\end{lemma}

\begin{proof}
By \ref{ass:value-lower}, $\mathbb{E}[\|\nabla_{\theta_e}\mathcal{L}_V\|] \ge \alpha\,\mathbb{E}[\mathcal{L}_V]$. Multiplying both sides by $\lambda_V > 0$ and using $\mathbb{E}[\|g_V\|] = \lambda_V\,\mathbb{E}[\|\nabla_{\theta_e}\mathcal{L}_V\|]$ gives the first two inequalities. By Proposition~\ref{prop:value_loss}, $\mathbb{E}[\mathcal{L}_V] \ge \sigma^2/(1-\gamma^2)$, which yields the final bound.
\end{proof}

\begin{remark}
We deliberately state \ref{ass:value-lower} as a lower bound on the expected encoder gradient norm rather than as a two-sided bound. A matching upper bound would require additional smoothness assumptions on $V_\phi$ that we do not need for the dominance argument below. The lemma should therefore be read as: \emph{at least} $\lambda_V\,\alpha\,\sigma^2/(1-\gamma^2)$ of the value-loss magnitude reaches the encoder; whether it propagates further is left implicit.
\end{remark}

\subsection{Gradient Dominance in Shared Encoders}

While the policy and value networks have separate head parameters, the shared encoder $\theta_e$ receives gradient contributions from both heads via the joint inner-loop loss (Eq.~\ref{app-eq:inner-loss}). With $g_\pi := \nabla_{\theta_e}\mathcal{L}_\pi$ and $g_V := \lambda_V\,\nabla_{\theta_e}\mathcal{L}_V$ as defined in~\ref{ass:misalign}, the total encoder gradient is $g = g_\pi + g_V$.

We now show that whenever $\|g_V\|$ exceeds $\|g_\pi\|$ by a factor $\rho > 1$, the encoder update is essentially aligned with $g_V$ and at most weakly aligned with $g_\pi$. Lemma~\ref{lemma:gradient} provides a quantitative lower bound on $\|g_V\|$, and Remark~\ref{rem:rho-condition} below makes the resulting sufficient condition for dominance explicit.

\begin{proposition}[Gradient Dominance from a Magnitude Ratio]
\label{prop:dominance}
Let $g = g_V + g_\pi$ with $\|g_V\|, \|g_\pi\| > 0$, and suppose
\[
\|g_V\| \;=\; \rho\, \|g_\pi\| \quad \text{for some } \rho > 1.
\]
Letting $c := \cos(g_V, g_\pi) \in [-1,1]$ on the realization,
\begin{align}
\cos(g, g_V) &\;=\; \frac{\rho + c}{\sqrt{\rho^2 + 2\rho c + 1}}, \label{eq:cos-gv}\\
\cos(g, g_\pi) &\;=\; \frac{\rho c + 1}{\sqrt{\rho^2 + 2\rho c + 1}}. \label{eq:cos-gpi}
\end{align}
In particular, as $\rho \to \infty$ with $c$ fixed, $\cos(g, g_V) \to 1$ and $\cos(g, g_\pi) \to c$. Under~\ref{ass:misalign}, $|c| \le c_0$ on every realization, so $|\cos(g, g_\pi)| \le c_0$ in the limit and the encoder update is dominated by the value gradient.
\end{proposition}

\begin{proof}
By the law of cosines,
\[
\|g\|^2 = \|g_V\|^2 + \|g_\pi\|^2 + 2\langle g_V, g_\pi\rangle
= \|g_\pi\|^2 \big(\rho^2 + 1 + 2\rho c\big),
\]
using $\|g_V\| = \rho\|g_\pi\|$ and $\langle g_V, g_\pi\rangle = \|g_V\|\|g_\pi\| c = \rho\|g_\pi\|^2 c$. For Eq.~\eqref{eq:cos-gv}, expand the inner product:
\[
\langle g, g_V\rangle = \|g_V\|^2 + \langle g_V, g_\pi\rangle = \|g_\pi\|^2(\rho^2 + \rho c).
\]
Dividing by $\|g\|\,\|g_V\| = \|g_\pi\|^2 \,\rho \sqrt{\rho^2 + 2\rho c + 1}$ gives
\[
\cos(g, g_V) = \frac{\rho^2 + \rho c}{\rho \sqrt{\rho^2 + 2\rho c + 1}} = \frac{\rho + c}{\sqrt{\rho^2 + 2\rho c + 1}}.
\]
For Eq.~\eqref{eq:cos-gpi}, similarly,
\[
\langle g, g_\pi\rangle = \langle g_V, g_\pi\rangle + \|g_\pi\|^2 = \|g_\pi\|^2(\rho c + 1),
\]
and dividing by $\|g\|\,\|g_\pi\| = \|g_\pi\|^2 \sqrt{\rho^2 + 2\rho c + 1}$ yields the stated expression. The asymptotic claims follow by dividing numerator and denominator of \eqref{eq:cos-gv} and \eqref{eq:cos-gpi} by $\rho$ and letting $\rho \to \infty$.
\end{proof}

\begin{remark}[Sufficient condition for an expected dominance regime]
\label{rem:rho-condition}
Combining Lemma~\ref{lemma:gradient} with an upper bound $\mathbb{E}[\|g_\pi\|] \le B_\pi$ on the encoder policy-gradient norm, the ratio of expected encoder-gradient norms satisfies
\[
\bar\rho \;:=\; \frac{\mathbb{E}[\|g_V\|]}{\mathbb{E}[\|g_\pi\|]} \;\ge\; \frac{\lambda_V \alpha \sigma^2}{B_\pi (1-\gamma^2)}.
\]
Thus $\bar\rho \gg 1$ is reached whenever $\sigma^2 \gg B_\pi (1-\gamma^2)/(\lambda_V \alpha)$, i.e., whenever intrinsic-reward variance is large relative to the policy-gradient budget at the encoder. The bound $B_\pi$ exists for example whenever PPO's importance ratios are bounded by $1+\epsilon$ and the encoder activations have bounded norm, both of which hold in our setting. This makes explicit the qualitative claim that dominance arises when intrinsic-reward variance is large \emph{and} policy gradients are comparatively small; in environments where $B_\pi$ is itself large (e.g., early in training, far from optimal policies), the dominance regime is correspondingly delayed or weakened.

We emphasize that $\bar\rho \gg 1$ is a statement about the ratio of expected norms, whereas the cosine identities of Proposition~\ref{prop:dominance} require the realized per-batch ratio $\rho := \|g_V\|/\|g_\pi\|$ to be large. Translating between the two requires a concentration argument that we do not attempt here. Instead, we measure the realized ratio directly (Appendix~\ref{app-sec:grad-measurements}). In each of the seven Atari analysis environments, the median per-update ratio $\rho$ is at least $37$ ($84$ across environments), and the median alignment $\cos(g, g_V)$ is at least $0.997$. The realized-ratio dominance regime therefore holds in our experiments.
\end{remark}

\subsection{Consequence for Policy Learning}

\begin{theorem}[Suppression of Policy-Gradient Alignment at the Encoder]
\label{thm:suppression}
Assume~\ref{ass:bounded} through \ref{ass:misalign}, and let $B_\pi > 0$ be such that $\mathbb{E}[\|g_\pi\|] \le B_\pi$. Then:
\begin{enumerate}
    \item (Value loss.) $\mathbb{E}[\mathcal{L}_V] \;\ge\; \dfrac{\sigma^2}{1-\gamma^2}$.
    \item (Encoder value-gradient norm.) $\mathbb{E}[\|g_V\|] \;\ge\; \dfrac{\lambda_V \alpha\, \sigma^2}{1-\gamma^2}$.
    \item (Expected dominance ratio.) The ratio of expected norms $\bar\rho := \mathbb{E}[\|g_V\|]/\mathbb{E}[\|g_\pi\|]$ satisfies $\bar\rho \ge \dfrac{\lambda_V \alpha\, \sigma^2}{B_\pi (1-\gamma^2)}$.
    \item (Encoder gradient direction, conditional on a realized large ratio.) On any realization where $\rho := \|g_V\|/\|g_\pi\| > 1$, the encoder update direction satisfies the cosine identities of Eqs.~\eqref{eq:cos-gv} and \eqref{eq:cos-gpi}; in particular, as $\rho \to \infty$, $\cos(g, g_V) \to 1$ and $|\cos(g, g_\pi)| \le c_0$ by~\ref{ass:misalign}.
\end{enumerate}
A sufficient condition for the expected-ratio regime $\bar\rho \gg 1$ is
\[
\sigma^2 \;\gg\; \frac{B_\pi (1-\gamma^2)}{\lambda_V \alpha}.
\]
The realized-ratio regime needed for point 4 is a strictly stronger condition; we do not derive it from points 1 to 3, but in our experiments it holds empirically (see Remark~\ref{rem:rho-condition} and Appendix~\ref{app-sec:grad-measurements}).
\end{theorem}

\begin{proof}
Point 1 is Proposition~\ref{prop:value_loss} (using assumptions~\ref{ass:bounded},~\ref{ass:discount},~\ref{ass:lower-var},~\ref{ass:nonneg-cov}). Point 2 is Lemma~\ref{lemma:gradient} (which uses~\ref{ass:value-lower} and absorbs the value coefficient $\lambda_V$ into $g_V$ as in~\ref{ass:misalign}). Point 3 follows by dividing the bound in point 2 by the upper bound $B_\pi$ on $\mathbb{E}[\|g_\pi\|]$. For point 4, Proposition~\ref{prop:dominance} (an algebraic identity) gives the cosine expressions for any realized $c := \cos(g_V, g_\pi)$ and $\rho > 1$; under~\ref{ass:misalign}, $|c| \le c_0$, and the asymptotic claim follows by dividing numerator and denominator of Eqs.~\eqref{eq:cos-gv} and \eqref{eq:cos-gpi} by $\rho$ and letting $\rho \to \infty$. The sufficient condition for $\bar\rho \gg 1$ is obtained by rearranging $\bar\rho > C$ for any $C \gg 1$ in point 3.
\end{proof}

\begin{remark}[Connection to Policy Stagnation]
\label{remark:stagnation}
Theorem~\ref{thm:suppression} establishes that, in the dominance regime, the encoder update is essentially aligned with $g_V$ and at most weakly aligned with $g_\pi$. This provides intuition for why policy learning stagnates: the shared encoder, the primary feature extractor for both heads, is updated in directions that are largely uninformative for policy improvement.

We note, however, that this is not a formal proof of policy stagnation. In principle, the policy could still improve through updates to its separate head parameters, even if the encoder is not updated in a policy-beneficial direction. The extent to which this occurs in practice is an open empirical question, discussed further in Section~\ref{sec:theory-discussion}. The empirical results in Section~\ref{sec:hd-envs} provide strong evidence that stagnation does occur across most of the 49 Atari environments and the 5 evaluated ProcGen environments, consistent with the intuition developed here.
\end{remark}

\subsection{Multi-Iteration Dynamics and Discussion}
\label{sec:theory-discussion}

The analysis above is conducted at a single outer-loop iteration $k$. In the multi-iteration setting, the failure mode described in Theorem~\ref{thm:suppression} is expected to persist and compound as long as $\eta_k$ continues to change, since each meta-gradient update introduces fresh non-stationarity. This is consistent with our empirical observation that freezing the intrinsic reward function substantially reduces value loss (Figure~\ref{fig:losses-in}), suggesting that ongoing updates to $\eta_k$ are a primary driver of the failure.

We also note three caveats. First, the analysis is most informative when assumption~\ref{ass:lower-var} is in force; once $\eta_k$ stabilizes (small per-step reward variance), the lower bound on $\mathbb{E}[\mathcal{L}_V]$ shrinks accordingly, and dominance need no longer hold. Second, the dominance regime $\bar\rho \gg 1$ requires not only large $\sigma^2$ but a comparatively small policy-gradient bound $B_\pi$. In environments where $B_\pi$ is itself large, for instance, early in training when the policy is far from optimal, the failure mode may be delayed or absent. This may partly explain why intrinsic-only LIRPG succeeds in a subset of Atari environments despite the general failure trend. Third, even when encoder updates are dominated by $g_V$, the policy head may partially compensate through its own parameter updates. Understanding the relative contributions of encoder and head updates to overall policy performance remains an important direction for future work.

\section{Direct Encoder Gradient Measurements}
\label{app-sec:grad-measurements}

The failure-mode analysis in Section~\ref{sec:failure} and the theory in Appendix~\ref{sec:theory} concern the policy and value contributions to the shared-encoder gradient. Section~\ref{sec:failure} reports these direct gradient measurements aggregated over the seven Atari analysis environments, alongside the loss-magnitude diagnostics (Figures~\ref{fig:losses-in}, \ref{fig:loss-paired-all}) that serve as a proxy for them. Here, we give the per-environment breakdown behind that aggregate, which verifies the theory's load-bearing assumptions at the realization level in each environment.

During training we record, at the shared encoder, the policy gradient norm $\|g_\pi\| = \|\nabla_{\theta_e}\mathcal{L}_\pi\|$, the value gradient norm $\|g_V\| = \|\lambda_V\nabla_{\theta_e}\mathcal{L}_V\|$ (scaled by $\lambda_V$ as it enters the update), their ratio $\rho = \|g_V\|/\|g_\pi\|$, the value-loss-to-encoder fraction $\alpha_V = \|\nabla_{\theta_e}\mathcal{L}_V\|/\mathcal{L}_V$ of assumption~\ref{ass:value-lower} (formed from the unscaled value gradient), the cosine $\cos(g_V, g_\pi)$ of assumption~\ref{ass:misalign}, and the alignment of the realized update $g = g_\pi + g_V$ with each contribution. Table~\ref{tab:grad-per-env} reports these per environment for the intrinsic-only setting, over the trajectory and 3 seeds.

The recorded metrics satisfy the assumptions of our theory across all seven Atari environments. The value-loss-to-encoder fraction is non-vanishing ($\alpha_V$ ranges from $5.8$ to $74.5$), satisfying assumption~\ref{ass:value-lower}. The policy and value gradients are near-orthogonal ($\cos(g_V, g_\pi) \le 0.056$), satisfying assumption~\ref{ass:misalign}. The dominance ratio is well above one ($\rho \gg 1$), as Proposition~\ref{prop:dominance} requires, and the realized update is almost entirely the value gradient ($\cos(g, g_V) \ge 0.997$, $\cos(g, g_\pi) \le 0.113$). This directly verifies the realized-ratio dominance regime that point 4 of Theorem~\ref{thm:suppression} depends on, rather than only the expected-ratio regime that points 1--3 establish. For comparison, the final row of Table~\ref{tab:grad-per-env} gives the aggregate for the extrinsic-only setting (\texttt{PPO($r^\mathrm{ex}$)}), where the realized update is balanced between the two contributions ($\rho \approx 0.36$, $\cos(g, g_\pi) = 0.828$) rather than dominated by the value gradient.

\begin{table}[h]
\centering
\small
\caption{Per-environment encoder gradient measurements in the intrinsic-only setting (\texttt{PPO-LIRPG($r^\mathrm{in}$)}), on the 7 Atari analysis environments. $\|g_V\|$, $\|g_\pi\|$ and $\cos(g_V, g_\pi)$ are means over iterations and seeds. $\rho$, $\alpha_V$, $\cos(g, g_\pi)$ and $\cos(g, g_V)$ are the median over each run's iterations, then the median over seeds. The aggregate rows take the median over environments for $\rho$ and $\alpha_V$ and the mean for the rest. $\alpha_V = \|\nabla_{\theta_e}\mathcal{L}_V\|/\mathcal{L}_V$ is formed from the unscaled value gradient. $\|g_V\|$ is reported after $\lambda_V$ scaling. The final two rows give the aggregate for the intrinsic-only and extrinsic-only settings; the extrinsic-only aggregate reports only the quantities measured in that setting (others marked --). Across the 7 environments, the interquartile range of $\rho$ is $[52, 373]$ (intrinsic-only) and $[0.09, 1.68]$ (extrinsic-only).}
\label{tab:grad-per-env}
\begin{tabular}{l c c c c c c c}
\toprule
env & $\|g_V\|$ (scaled) & $\|g_\pi\|$ & $\alpha_V$ & $\rho$ & $\cos(g_V, g_\pi)$ & $\cos(g, g_\pi)$ & $\cos(g, g_V)$ \\
\midrule
BeamRider     & 52  & 0.88 & 5.8  & 52  & 0.018 & 0.057 & 0.999 \\
Breakout      & 40  & 1.03 & 7.5  & 37  & 0.043 & 0.113 & 0.998 \\
Enduro        & 56  & 0.47 & 19.8 & 84  & 0.019 & 0.079 & 0.997 \\
Pong          & 177 & 0.81 & 74.5 & 373 & 0.021 & 0.054 & 1.000 \\
Q*bert        & 92  & 0.74 & 10.4 & 151 & 0.048 & 0.064 & 1.000 \\
Seaquest      & 39  & 0.63 & 14.4 & 78  & 0.026 & 0.107 & 0.997 \\
SpaceInvaders & 35  & 0.41 & 15.4 & 823 & 0.056 & 0.074 & 1.000 \\
\midrule
Aggregate (\texttt{$r^\mathrm{in}$}) & 70 & 0.71 & 14.4 & 84   & 0.033 & 0.078 & 0.999 \\
Aggregate (\texttt{$r^\mathrm{ex}$}) & -- & --   & --   & 0.36 & --    & 0.828 & 0.411 \\
\bottomrule
\end{tabular}
\end{table}

\section{Additional Experiments}
\subsection{Regularization Ablation: Decoupling vs. Decoupling + Regularization}
\label{app-subsec:reg-ablation}

To understand the contribution of each regularization term in our DCPG-based solution, we compare the following configurations in the intrinsic-only setting on the 7-game Atari analysis subset:
\begin{itemize}
    \item \texttt{PPO($r^\mathrm{ex}$)}: standard PPO with extrinsic rewards (reference baseline; no LIRPG, no decoupling).
    \item \texttt{LIRPG($r^\mathrm{in}$)}: standard PPO-LIRPG, intrinsic-only, no decoupling (our failure-mode baseline).
    \item \texttt{LIRPG($r^\mathrm{in}$) + decoupling only}: DCPG schedule with $\beta_v = 0$ and $\beta_\pi = 0$ (no regularization in either phase).
    \item \texttt{LIRPG($r^\mathrm{in}$) + decoupling + policy reg.}: $\beta_v = 0$, $\beta_\pi = 1$ (matches main experiments).
    \item \texttt{LIRPG($r^\mathrm{in}$) + decoupling + value reg.}: $\beta_v = 1$, $\beta_\pi = 0$.
    \item \texttt{LIRPG($r^\mathrm{in}$) + decoupling + both}: $\beta_v = 1$, $\beta_\pi = 1$ (matches the original DCPG configuration).
\end{itemize}

\begin{figure}[h]
    \centering
    \includegraphics[width=0.8\linewidth]{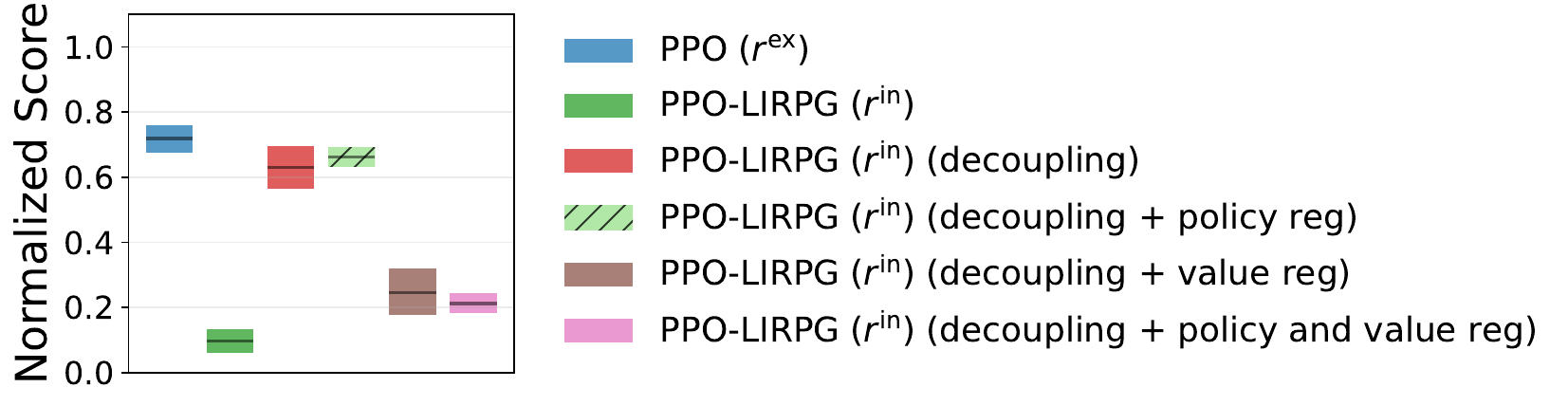}
    \caption{Regularization ablation in the intrinsic-only setting on the 7 Atari analysis-subset games. We compare \texttt{PPO($r^\mathrm{ex}$)} (reference), standard \texttt{LIRPG($r^\mathrm{in}$)} (failure baseline), and four DCPG variants varying $\beta_v$ and $\beta_\pi$: decoupling only, decoupling + policy regularization, decoupling + value regularization, and decoupling + both. Decoupling alone already provides a large gain over standard \texttt{LIRPG($r^\mathrm{in}$)}. Adding value-phase policy regularization ($\beta_\pi=1, \beta_v=0$) provides small performance improvements, whereas adding policy-phase value regularization ($\beta_v=1$), alone or with policy regularization, substantially degrades performance relative to decoupling alone.}
    \label{fig:reg-ablation}
\end{figure}

This ablation isolates the effect of decoupling itself from the effect of either regularization term, and from their combination. Figure~\ref{fig:reg-ablation} reports the aggregated normalized score across the 7 Atari analysis-subset games.

We observe three trends. First, decoupling alone (no regularization, $\beta_\pi = 0$, $\beta_v = 0$) already recovers a large fraction of the gain over standard \texttt{LIRPG($r^\mathrm{in}$)}, confirming that decoupled phasic updates, rather than the regularization terms, are the primary mechanism by which our solution resolves the failure mode identified in Section~\ref{sec:failure}. Second, adding value-phase policy regularization on top of decoupling ($\beta_\pi = 1$, $\beta_v = 0$) yields mild improvements. Third, in contrast, adding policy-phase value regularization ($\beta_v = 1$), either on its own or in combination with policy regularization, degrades performance significantly relative to decoupling alone. We therefore adopt decoupling with value-phase policy regularization ($\beta_\pi = 1$, $\beta_v = 0$) as our default in the main experiments.

\subsection{Phase-wise Preservation of Policy and Value}
\label{app-subsec:phase-preservation}

Under DCPG the encoder update in the policy phase is the policy gradient alone, so the realized update is trivially aligned with the policy gradient during that phase. A natural question is whether this alignment is retained as the phases alternate.

We evaluate this by measuring how much each quantity changes within each phase. To measure the policy change we record the KL divergence between the policy before and after the phase. To measure the value change we record the mean squared error between the value predictions before and after the phase. Table~\ref{tab:phase-preservation} reports both, averaged over the 7 Atari analysis environments and 3 seeds.

\begin{table}[h]
\centering
\small
\caption{Policy and value changes per iteration across each DCPG phase, on the 7 Atari analysis environments (medians over iterations, means over 3 seeds). Each phase moves mainly its respective quantity, while the other remains largely unchanged. The value phase runs once every $t_{\text{freq}} = 32$ iterations, so its changes are divided by $t_{\text{freq}}$ to give a per-iteration value.}
\label{tab:phase-preservation}
\begin{tabular}{l c c}
\hline
\textbf{Phase} & \textbf{Policy change (KL)} & \textbf{Value change (MSE)} \\
\hline
Policy phase & $0.00669$ & $0.337$ \\
Value phase & $0.000775$ & $0.756$ \\
\hline
\end{tabular}
\end{table}

Each phase primarily moves its own quantity. The KL divergence in the policy phase is about 9 times larger than in the value phase ($0.00669$ versus $0.000775$), and the value MSE in the value phase is about 2 times larger than in the policy phase ($0.756$ versus $0.337$). So what one phase learns is largely preserved through the updates of the other.

\subsection{Separate Encoders with a Pretrained Policy Encoder}
\label{app-subsec:separate-encoder}

Section~\ref{sec:failure} shows that dropping encoder sharing degrades performance (Figure~\ref{fig:sharing-hd}), so sharing cannot simply be removed. But separating the encoders changes two things at once. It removes the value gradient from the policy's encoder, but it also leaves that encoder without the representation support the value loss otherwise provides, which is hard to learn from a dense intrinsic reward alone in high-dimensional domains. To separate these two effects, we run a control in the intrinsic-only setting where the policy uses a separate encoder that is first pretrained on the extrinsic reward. This encoder starts with useful features but receives no value gradient during LIRPG training.

Table~\ref{tab:separate-encoder} reports the results on the 7 Atari analysis environments. The separate-encoder policy-pretrained variant recovers performance ($0.638 \pm 0.226$), while the shared-encoder setup fails ($0.099 \pm 0.053$). This isolates representation sharing from observation dimensionality: the failure follows from value-gradient dominance at the shared encoder, not from high-dimensional observations. Decoupling with DCPG on the shared encoder recovers the lost performance ($0.663 \pm 0.040$), showing that decoupling keeps the benefit of sharing while avoiding the value-gradient dominance.

\begin{table}[h]
\centering
\small
\caption{Separate-encoder control in the intrinsic-only setting, on the 7 Atari analysis environments. Normalized score, mean $\pm$ s.d.\ over 3 seeds. Giving the policy a separate encoder pretrained on the extrinsic reward recovers performance, as does decoupling on the shared encoder, whereas the plain shared-encoder setup fails.}
\label{tab:separate-encoder}
\begin{tabular}{l c}
\toprule
Setting & Normalized score \\
\midrule
Shared encoder                              & $0.099 \pm 0.053$ \\
Separate encoder (policy-pretrained)        & $0.638 \pm 0.226$ \\
Shared encoder + DCPG                        & $0.663 \pm 0.040$ \\
\bottomrule
\end{tabular}
\end{table}

\subsection{Sensitivity to the DCPG Value-Phase Frequency and Value-Loss Coefficient}
\label{app-subsec:sensitivity}

\citet{wang2023ppg} report that DCPG is sensitive to design choices such as the value-phase frequency. We therefore examine how much the intrinsic-only gains depend on the default value-phase frequency $t_{\text{freq}} = 32$ and the value-loss coefficient $\lambda_V$.

\paragraph{Value-phase frequency $t_{\text{freq}}$.}
We sweep $t_{\text{freq}}$ over $\{1, 8, 16, 32, 64\}$ in the intrinsic-only setting on 5 Atari games (BeamRider, Breakout, Pong, Seaquest, SpaceInvaders). Following~\citet{wang2023ppg} for fairness, we hold the total value-update budget fixed by setting $k_v = 8 \times t_{\text{freq}}$. Table~\ref{tab:tfreq-sweep} shows that every value of $t_{\text{freq}}$ improves substantially over standard PPO-LIRPG, so the gains do not hinge on $t_{\text{freq}} = 32$ specifically. In particular, the result at $t_{\text{freq}} = 1$ (a value-phase update after every policy phase) retains all of the gain, which rules out the alternative explanation that the benefit comes merely from performing value updates less frequently (delay smoothing) rather than from decoupling itself.

\begin{table}[h]
\centering
\small
\caption{Intrinsic-only performance against the DCPG value-phase frequency $t_{\text{freq}}$. Normalized score, mean $\pm$ s.d.\ over 3 seeds, on the 5 Atari games. The total value-update budget is held fixed via $k_v = 8 \times t_{\text{freq}}$.}
\label{tab:tfreq-sweep}
\begin{tabular}{l c c}
\toprule
Method & $t_{\text{freq}}$ & Normalized score \\
\midrule
\texttt{PPO-LIRPG($r^\mathrm{in}$)}          & --           & $0.133 \pm 0.071$ \\
\texttt{PPO-LIRPG($r^\mathrm{in}$) (DCPG)}   & 1            & $0.739 \pm 0.018$ \\
\texttt{"}                                   & 8            & $0.727 \pm 0.072$ \\
\texttt{"}                                   & 16           & $0.733 \pm 0.068$ \\
\texttt{"}                                   & 32 (default) & $0.657 \pm 0.037$ \\
\texttt{"}                                   & 64           & $0.557 \pm 0.009$ \\
\bottomrule
\end{tabular}
\end{table}

\paragraph{Value-loss coefficient $\lambda_V$.}
Section~\ref{sec:alternatives} evaluates value-loss scaling with a tuned coefficient. Here we report the full sweep, varying $\lambda_V$ over $\{0.01, 0.05, 0.1, 0.25, 0.5\}$ in the intrinsic-only setting on the same 5 Atari games (Table~\ref{tab:lambdav-sweep}). Performance peaks at $\lambda_V = 0.05$, so lowering the value-loss coefficient relieves the value-gradient dominance up to a point, after which value learning becomes too weak. This confirms that reducing value-gradient \emph{magnitude} alone helps but is limited, consistent with the gap to decoupling reported in Section~\ref{sec:alternatives}.

\begin{table}[h]
\centering
\small
\caption{Sensitivity to the value-loss coefficient $\lambda_V$, intrinsic-only. Normalized score, mean $\pm$ s.d.\ over 3 seeds, on the 5 Atari games.}
\label{tab:lambdav-sweep}
\begin{tabular}{l c c}
\toprule
Method & $\lambda_V$ & Normalized score \\
\midrule
\texttt{PPO-LIRPG($r^\mathrm{in}$)} & 0.01         & $0.160 \pm 0.006$ \\
\texttt{"}                          & 0.05         & $0.257 \pm 0.065$ \\
\texttt{"}                          & 0.1          & $0.189 \pm 0.055$ \\
\texttt{"}                          & 0.25         & $0.180 \pm 0.033$ \\
\texttt{"}                          & 0.5 (default) & $0.158 \pm 0.065$ \\
\bottomrule
\end{tabular}
\end{table}

\subsection{Intrinsic Reward Output Activation on the Inverted Pendulum Tasks}
\label{app-subsec:pendulum}

This subsection expands the discussion in Section~\ref{sec:hd-envs} of the two MuJoCo tasks where intrinsic-only LIRPG degrades, InvertedPendulum and InvertedDoublePendulum. The intrinsic reward function uses a $\tanh$ output activation, which is sign-symmetric and can therefore produce negative rewards. In the intrinsic-only setting the policy maximizes the discounted sum of $r^\mathrm{in}$, and the value bootstrap is zero at termination. When the agent begins to receive consistent negative rewards, terminating the episode becomes attractive, because ending the episode prevents further negative accumulation. InvertedPendulum and InvertedDoublePendulum are the only tasks in our suite whose objective is carried almost entirely by the early-termination condition rather than by reward magnitude, so this failure is structurally possible; HalfCheetah, Swimmer, and Reacher have no early termination at all, and while Hopper and Walker2d do terminate, their dense forward-velocity reward keeps the learned intrinsic reward aligned with useful behavior.

To test this hypothesis, we replace the $\tanh$ output with a $\texttt{ReLU}$, which constrains the intrinsic reward to be non-negative and removes the incentive to terminate early. This largely mitigates the degradation on both pendulum tasks. We do not adopt it as the default, however, since the same non-negativity constraint removes the ability to penalize states and can hurt performance on other environments.

\subsection{Paired Loss Diagnostics Across Atari Environments}
\label{app-subsec:paired-loss-diagnostics}

\begin{figure}[h]
    \centering
    \begin{subfigure}[t]{0.24\linewidth}
        \centering
        \includegraphics[width=\linewidth]{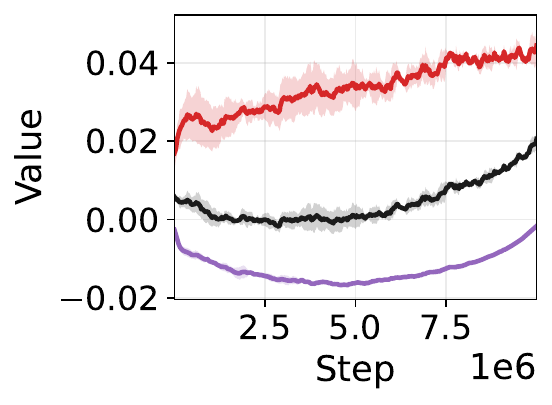}
        \caption{\texttt{Bea}, \texttt{PPO($r^\mathrm{ex}$)}}
    \end{subfigure}
    \begin{subfigure}[t]{0.24\linewidth}
        \centering
        \includegraphics[width=\linewidth]{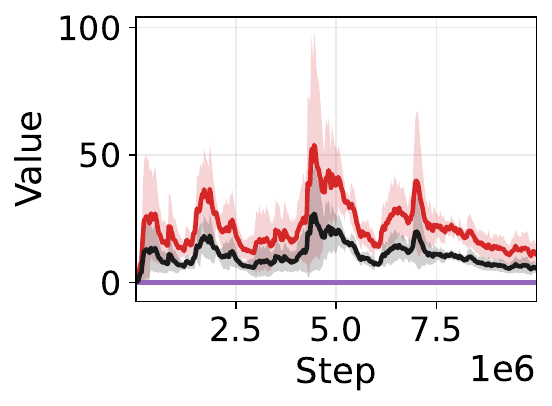}
        \caption{\texttt{Bea}, \texttt{PPO-LIRPG($r^\mathrm{in}$)}}
    \end{subfigure}
    \hfill
    \begin{subfigure}[t]{0.24\linewidth}
        \centering
        \includegraphics[width=\linewidth]{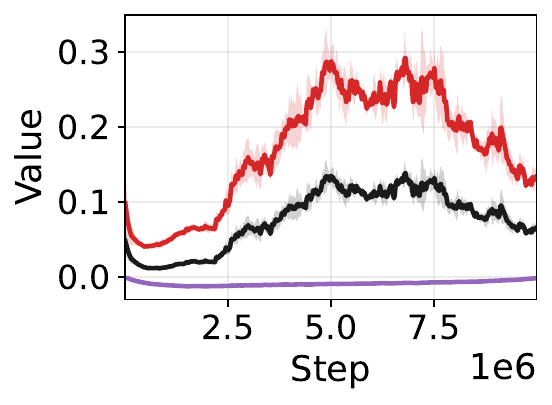}
        \caption{\texttt{Bre}, \texttt{PPO($r^\mathrm{ex}$)}}
    \end{subfigure}
    \begin{subfigure}[t]{0.24\linewidth}
        \centering
        \includegraphics[width=\linewidth]{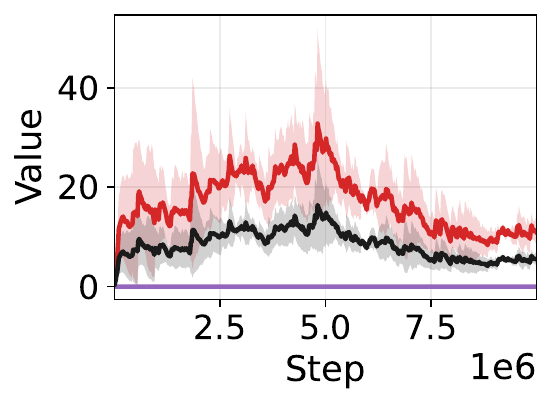}
        \caption{\texttt{Bre}, \texttt{PPO-LIRPG($r^\mathrm{in}$)}}
    \end{subfigure}

    \begin{subfigure}[t]{0.24\linewidth}
        \centering
        \includegraphics[width=\linewidth]{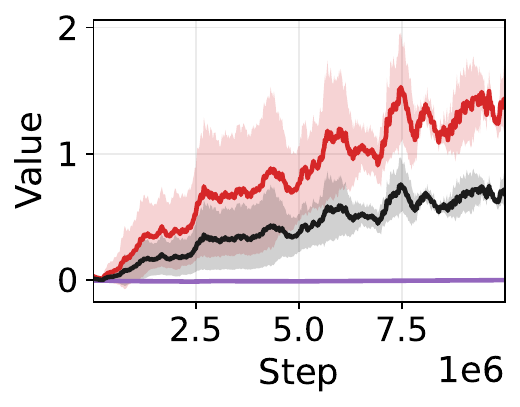}
        \caption{\texttt{End}, \texttt{PPO($r^\mathrm{ex}$)}}
    \end{subfigure}
    \begin{subfigure}[t]{0.24\linewidth}
        \centering
        \includegraphics[width=\linewidth]{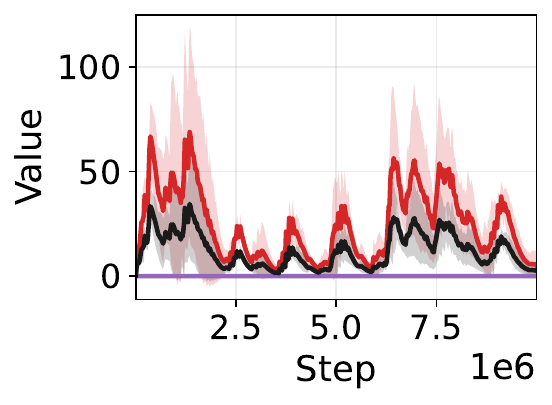}
        \caption{\texttt{End}, \texttt{PPO-LIRPG($r^\mathrm{in}$)}}
    \end{subfigure}
    \hfill
    \begin{subfigure}[t]{0.24\linewidth}
        \centering
        \includegraphics[width=\linewidth]{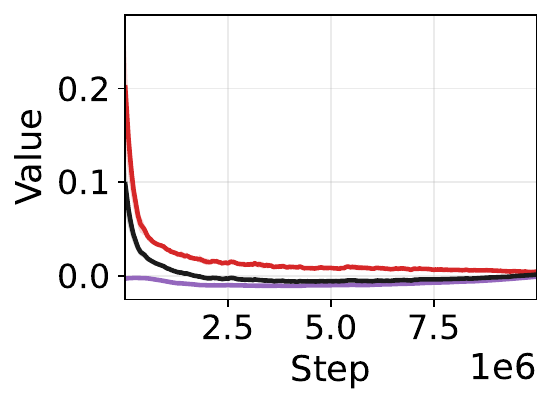}
        \caption{\texttt{Pon}, \texttt{PPO($r^\mathrm{ex}$)}}
    \end{subfigure}
    \begin{subfigure}[t]{0.24\linewidth}
        \centering
        \includegraphics[width=\linewidth]{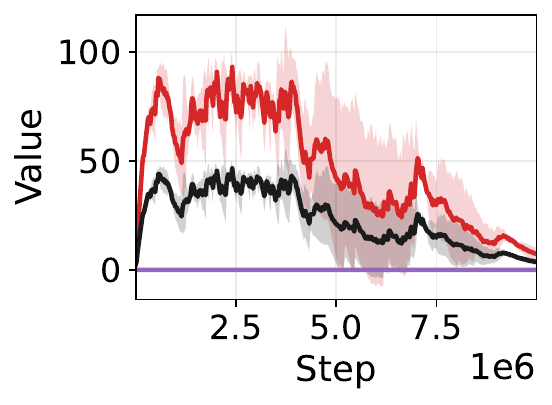}
        \caption{\texttt{Pon}, \texttt{PPO-LIRPG($r^\mathrm{in}$)}}
    \end{subfigure}

    \begin{subfigure}[t]{0.24\linewidth}
        \centering
        \includegraphics[width=\linewidth]{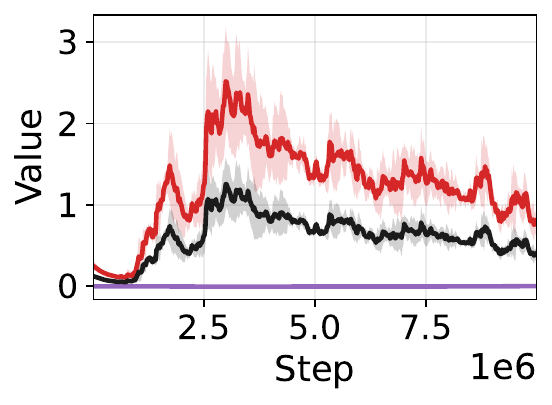}
        \caption{\texttt{Qbe}, \texttt{PPO($r^\mathrm{ex}$)}}
    \end{subfigure}
    \begin{subfigure}[t]{0.24\linewidth}
        \centering
        \includegraphics[width=\linewidth]{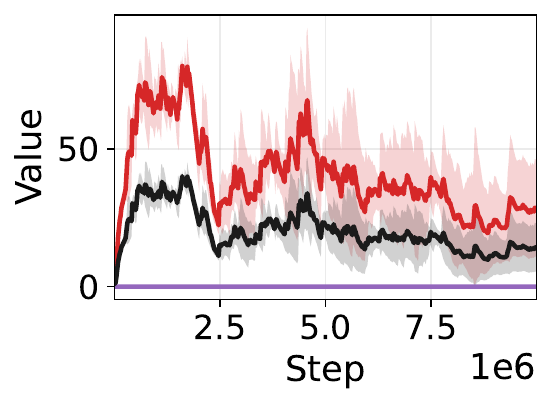}
        \caption{\texttt{Qbe}, \texttt{PPO-LIRPG($r^\mathrm{in}$)}}
    \end{subfigure}
    \hfill
    \begin{subfigure}[t]{0.24\linewidth}
        \centering
        \includegraphics[width=\linewidth]{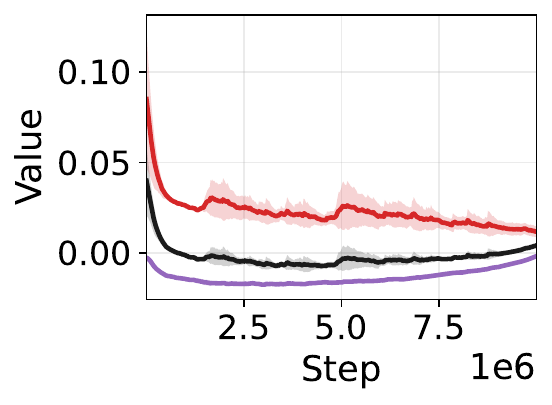}
        \caption{\texttt{Sea}, \texttt{PPO($r^\mathrm{ex}$)}}
    \end{subfigure}
    \begin{subfigure}[t]{0.24\linewidth}
        \centering
        \includegraphics[width=\linewidth]{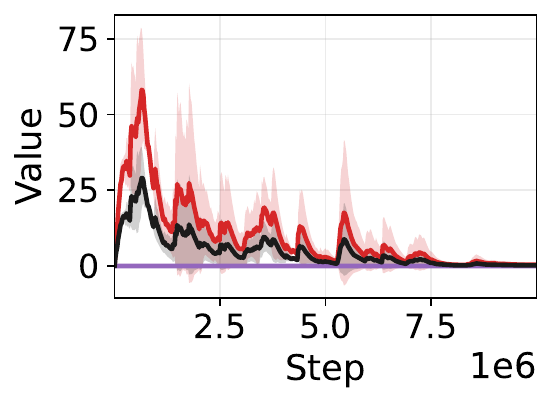}
        \caption{\texttt{Sea}, \texttt{PPO-LIRPG($r^\mathrm{in}$)}}
    \end{subfigure}

    \begin{subfigure}[t]{0.24\linewidth}
        \centering
        \includegraphics[width=\linewidth]{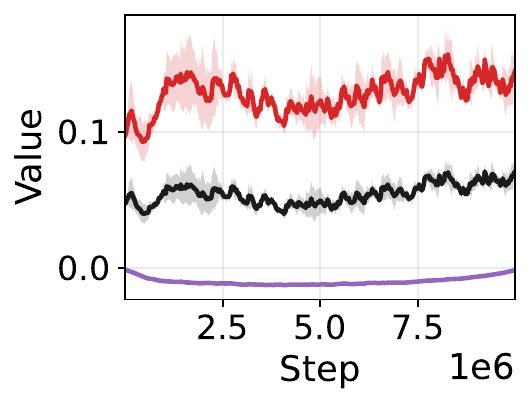}
        \caption{\texttt{Spa}, \texttt{PPO($r^\mathrm{ex}$)}}
    \end{subfigure}
    \begin{subfigure}[t]{0.24\linewidth}
        \centering
        \includegraphics[width=\linewidth]{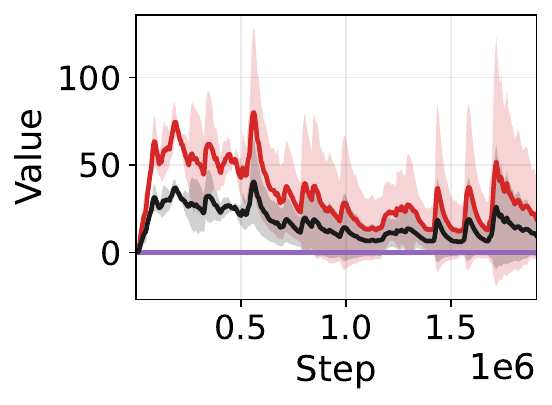}
        \caption{\texttt{Spa}, \texttt{PPO-LIRPG($r^\mathrm{in}$)}}
    \end{subfigure}
    \begin{minipage}[t]{0.35\linewidth}
        \centering
        \includegraphics[width=0.6\linewidth]{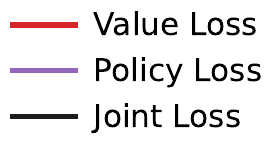}
    \end{minipage}

    \caption{Paired loss diagnostics across all seven Atari environments, arranged as two (\texttt{PPO($r^\mathrm{ex}$)}, \texttt{PPO-LIRPG($r^\mathrm{in}$)}) pairs per row. Within each pair, the left plot shows the extrinsic-only setting (\texttt{PPO($r^\mathrm{ex}$)}) and the right plot shows the intrinsic-only setting (\texttt{PPO-LIRPG($r^\mathrm{in}$)}). Across all environments, the \texttt{PPO-LIRPG($r^\mathrm{in}$)} setting exhibits a substantially larger y-axis scale and a much wider separation between value and policy losses than the \texttt{PPO($r^\mathrm{ex}$)} setting, illustrating the value-loss domination induced by dense, non-stationary intrinsic rewards.}
    \label{fig:loss-paired-all}
\end{figure}

To verify that the optimization behavior analyzed in Section~\ref{sec:failure} is consistent across environments, we provide paired loss diagnostics for all seven Atari tasks: BeamRider, Breakout, Enduro, Pong, Q*bert, Seaquest, and SpaceInvaders (Figure~\ref{fig:loss-paired-all}). Each environment is shown with two plots: the extrinsic-only setting (left) and the intrinsic-only setting (right).

Across all environments, we observe the same qualitative pattern: while policy and value losses remain on comparable scales under extrinsic-only training, the intrinsic-only setting exhibits a substantially larger gap between value loss and policy loss. Note the y-axis scales of the plots: intrinsic-only loss plots use much larger y-axis ranges than their extrinsic-only counterparts, illustrating the magnitude increase in value loss induced by dense, non-stationary intrinsic rewards.

\subsection{Per-Environment Learning Curves Across All 49 Atari and 5 ProcGen Environments}
\label{app-sec:per-env-all}

\begin{figure}[!htbp]
    \centering
    \includegraphics[width=\columnwidth]{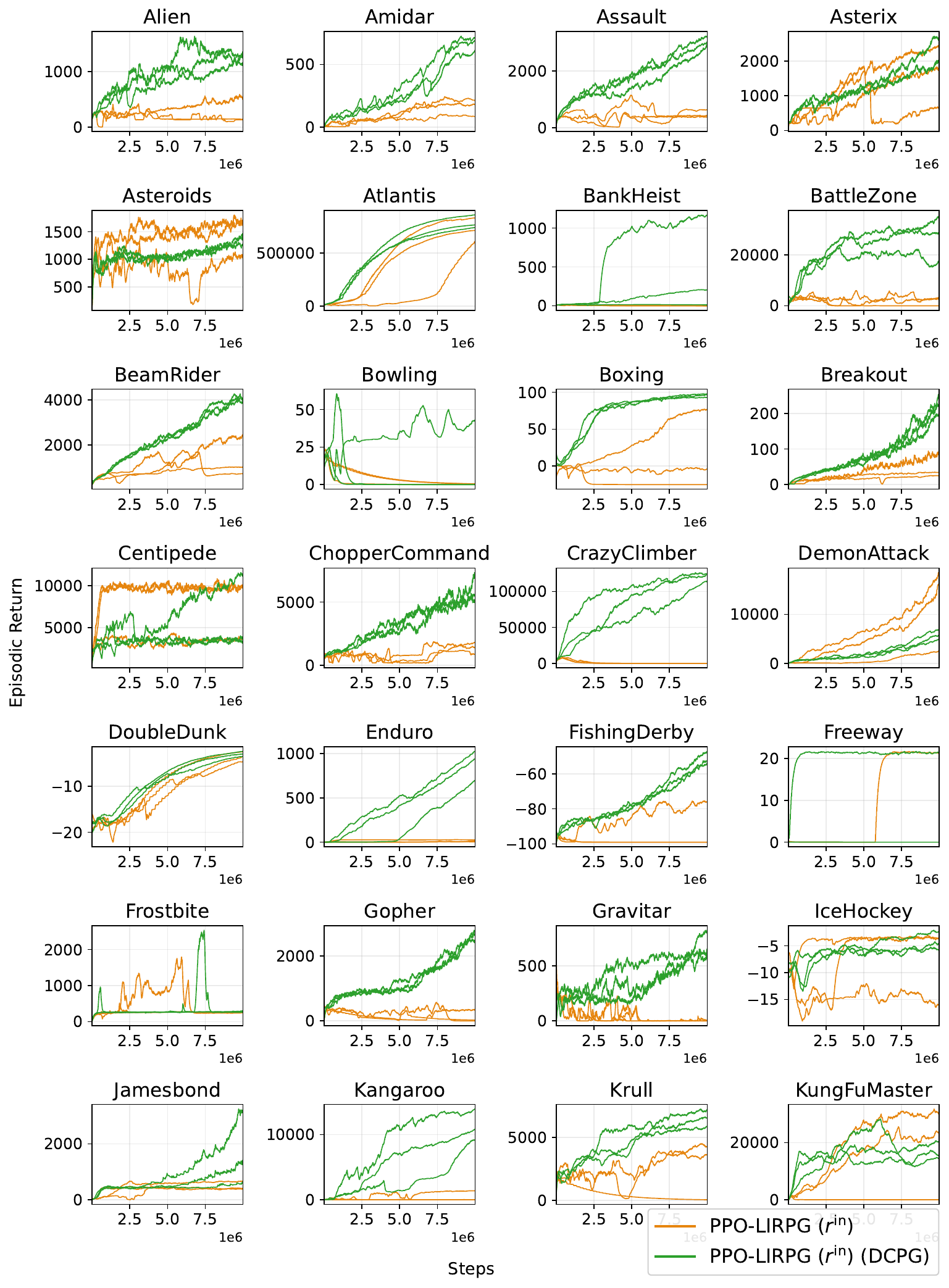}
    \caption{Per-environment learning curves across the first half of the 49 Atari games (continued in Figure~\ref{fig:per-env-atari49-2}). DCPG improves intrinsic-only LIRPG in the majority of environments.}
    \label{fig:per-env-atari49-1}
\end{figure}

\begin{figure}[!htbp]
    \centering
    \includegraphics[width=\columnwidth]{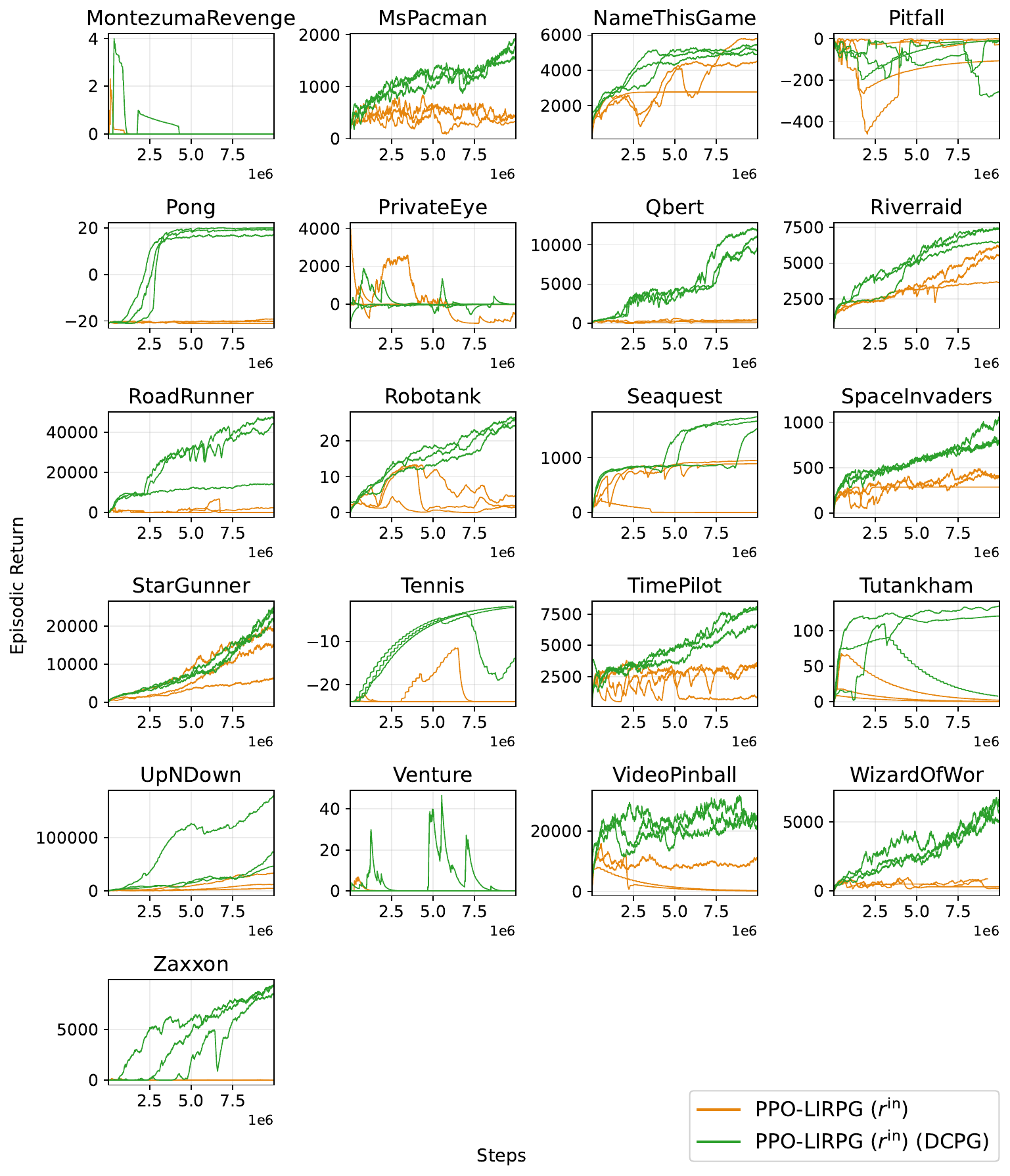}
    \caption{Per-environment learning curves across the second half of the 49 Atari games (continued from Figure~\ref{fig:per-env-atari49-1}). The 6 environments where the intrinsic-only setting already performs competitively without DCPG (discussed in \ref{app-sec:per-env-all}) are visible as cases without further DCPG gains.}
    \label{fig:per-env-atari49-2}
\end{figure}

\begin{figure}[h]
    \centering
    \includegraphics[width=\columnwidth]{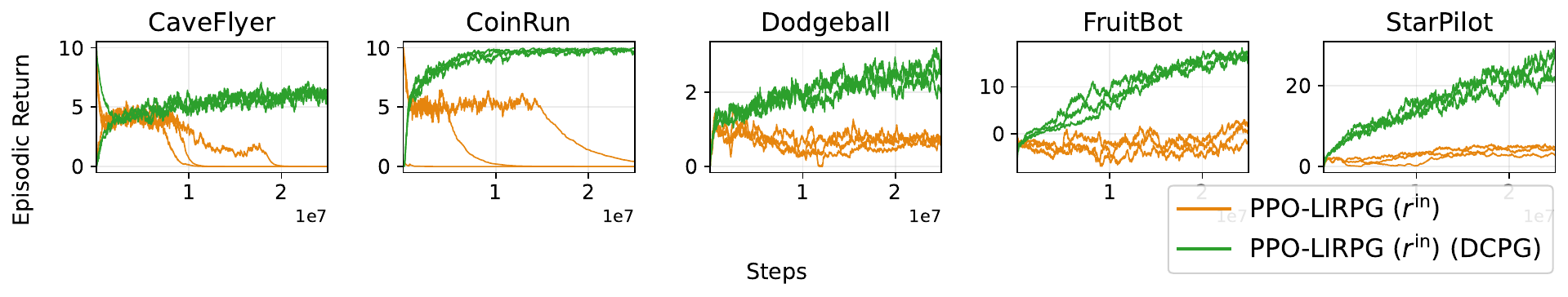}
    \caption{Per-environment learning curves across 5 ProcGen environments. Trends are consistent with those observed in Atari.}
    \label{fig:per-env-procgen5}
\end{figure}

This subsection reports per-environment learning curves for all 49 Atari games and 5 ProcGen environments referenced in Section~\ref{sec:solution}. Figures~\ref{fig:per-env-atari49-1} and~\ref{fig:per-env-atari49-2} together show learning curves over training across all 49 Atari games for PPO-LIRPG($r^\mathrm{in}$) with and without DCPG. Figure~\ref{fig:per-env-procgen5} shows the same comparison across the 5 ProcGen environments. All results use 3 seeds per configuration, and each line is one seed.

Across both the 49-game Atari suite (Figures~\ref{fig:per-env-atari49-1},~\ref{fig:per-env-atari49-2}) and the 5 ProcGen environments (Figure~\ref{fig:per-env-procgen5}), DCPG yields substantial average improvements over standard PPO-LIRPG in the intrinsic-only setting, consistent with the aggregate rliable scores reported in Figure~\ref{fig:rliable-aggregate}(a, b). On Atari, DCPG improves intrinsic-only LIRPG in the majority of environments, lifting average performance well above the standard PPO-LIRPG baseline and producing statistically reliable gains over the full 49-game suite. The same pattern holds on ProcGen: DCPG improves intrinsic-only LIRPG across the five evaluated environments, demonstrating that the gains from decoupling generalize beyond the seven-game Atari subset used for our diagnostic analyses (Section~\ref{sec:hd-envs}). Together, these per-environment results indicate that mitigating value-gradient dominance is a broadly effective remedy for the failure mode identified in this work, and not specific to a particular environment or suite.

We observe that in 6/49 Atari games, intrinsic-only PPO-LIRPG already performs comparably on average to extrinsic-only \texttt{PPO($r^\mathrm{ex}$)} (although somewhat inconsistently across seeds), and DCPG does not yield further improvement on these games. Our theory offers a candidate explanation for these exceptions: Remark~\ref{rem:rho-condition} and point 3 of Theorem~\ref{thm:suppression} predict that the dominance ratio scales with $\sigma^2/B_\pi$, so where the encoder policy-gradient budget $B_\pi$ is intact the failure mode is delayed or absent and decoupling is unnecessary. To test this we measure the per-seed encoder policy-gradient norm $\|g_\pi\|$ (which estimates the quantity $B_\pi$ bounds, since $\mathbb{E}[\|g_\pi\|] \le B_\pi$) and the ratio $\rho$ on these games (Table~\ref{tab:exception-games}).

Three of the six games (Asteroids, Pitfall, IceHockey) are hard games on which no setting, including \texttt{PPO($r^\mathrm{ex}$)}, performs significantly above random, so ``DCPG provides no benefit'' is trivially true: absence of the failure mode is necessary but not sufficient for success. The remaining three (DemonAttack, KungFuMaster, Centipede) are high-variance across seeds, and the per-seed measurements track the outcome. Where the policy learns, $\|g_\pi\|$ stays intact and $\rho$ stays low; where it stalls, $\|g_\pi\|$ collapses toward zero and $\rho$ explodes. On the low-$\rho$ seeds intrinsic-only LIRPG already succeeds, so there is no failure mode for DCPG to remove. This is consistent with the dominance-ratio argument: the exceptions correspond to seeds and environments where the policy-gradient budget at the encoder is not overwhelmed. Identifying what makes $\|g_\pi\|$ robust in these environments is an open problem, and we expect the residual cross-seed inconsistency may be partly a matter of further hyperparameter tuning of DCPG.

\begin{table}[h]
\centering
\small
\caption{Per-seed encoder gradients and return for intrinsic-only \texttt{PPO-LIRPG($r^\mathrm{in}$)} on the 6 exception games (3 seeds each); $\rho = \|g_V\|/\|g_\pi\|$. Return is the mean over the last 100 episodes before that point, and $\|g_\pi\|$, $\rho$ and $\cos(g, g_\pi)$ are medians over iterations. Where the policy learns (higher return), $\|g_\pi\|$ is intact and $\rho$ is low; where it stalls, $\|g_\pi\|$ collapses and $\rho$ explodes.}
\label{tab:exception-games}
\begin{tabular}{l r r r r}
\toprule
Game & return & $\|g_\pi\|$ & $\rho$ & $\cos(g, g_\pi)$ \\
\midrule
\multirow{3}{*}{DemonAttack}  & 4281  & 0.89 & 8.5   & 0.254 \\
                              & 572   & 0.08 & 4.0e3 & 0.005 \\
                              & 311   & 0.71 & 32    & 0.130 \\
\midrule
\multirow{3}{*}{KungFuMaster} & 18184 & 0.66 & 91    & 0.098 \\
                              & 6070  & 0.95 & 87    & 0.074 \\
                              & 0     & 0.09 & 365   & 0.049 \\
\midrule
\multirow{3}{*}{Centipede}    & 9872  & 0.49 & 352   & 0.094 \\
                              & 4154  & 9e-4 & 2.7e5 & 0.006 \\
                              & 1433  & 3e-4 & 1.8e5 & 0.031 \\
\midrule
\multirow{3}{*}{Asteroids}    & 1717  & 0.54 & 19    & 0.279 \\
                              & 1596  & 0.70 & 5.8   & 0.351 \\
                              & 1460  & 0.55 & 36    & 0.200 \\
\midrule
\multirow{3}{*}{Pitfall}      & 0     & 4e-6 & 1.2e7 & 0.014 \\
                              & 0     & 3e-8 & 7.0e7 & 0.000 \\
                              & -340  & 2e-7 & 1.7e8 & 0.048 \\
\midrule
\multirow{3}{*}{IceHockey}    & -12   & 0.55 & 125   & 0.307 \\
                              & -14   & 2e-5 & 2.9e6 & 0.031 \\
                              & -22   & 2e-5 & 2.0e6 & 0.002 \\
\bottomrule
\end{tabular}
\end{table}

\subsection{Per-Environment Learning Curves in the Practice-Match Setting}
\label{app-subsec:per-env-practice}

\begin{figure}[h]
    \centering
    \includegraphics[width=\columnwidth]{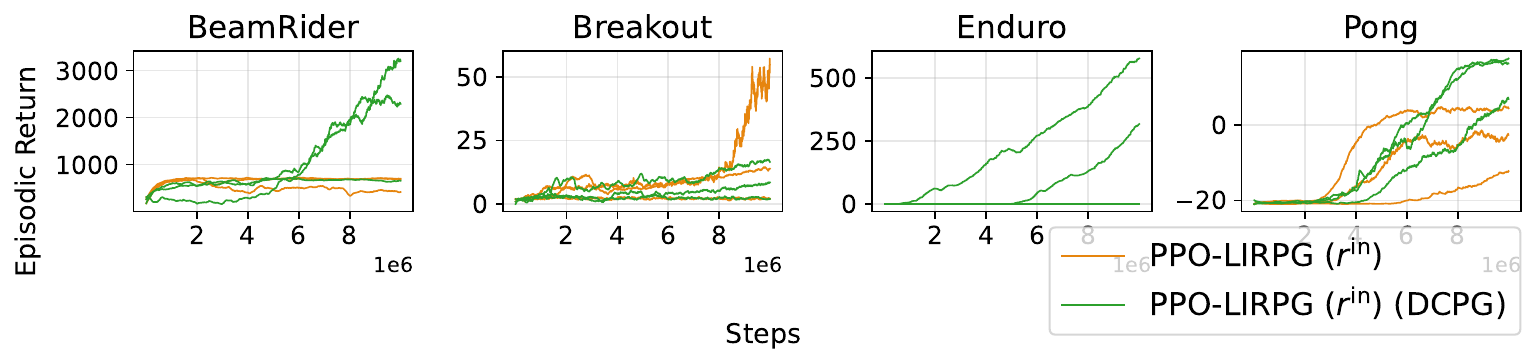}
    \caption{Per-environment learning curves in the practice-match setting for PPO-LIRPG\,($r^\mathrm{in}$) with and without DCPG on BeamRider, Breakout, Enduro, and Pong. DCPG consistently improves match-phase performance across all four environments. The practice-match runs, with and without DCPG, may need further tuning to reach their best performance.}
    \label{fig:per-env-practice}
\end{figure}

Figure~\ref{fig:per-env-practice} reports per-environment learning curves over training for the practice-match runs underlying Figure~\ref{fig:practice}, comparing PPO-LIRPG\,($r^\mathrm{in}$) with and without DCPG on BeamRider, Breakout, Enduro, and Pong. Across all four environments, adding DCPG yields substantial improvements in match-phase return, consistent with the aggregate result reported in Figure~\ref{fig:practice}. Per-environment loss diagnostics for the same runs (without DCPG) are reported in Appendix~\ref{app-subsec:practice-paired-loss} (Figure~\ref{fig:practice-loss-paired}), showing that the value loss is large and highly non-stationary in the practice-match setting, mirroring the pattern observed in the standard intrinsic-only setting (Figure~\ref{fig:losses-in}).

\subsection{Loss Diagnostics in the Practice-Match Setting}
\label{app-subsec:practice-paired-loss}

\begin{figure}[h]
    \centering
    \begin{subfigure}[t]{0.24\linewidth}
        \centering
        \includegraphics[width=\linewidth]{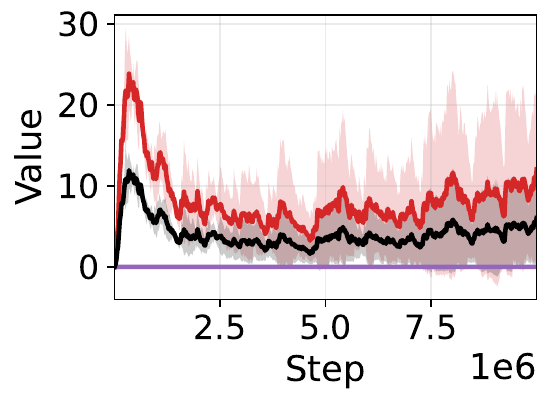}
        \caption{BeamRider}
    \end{subfigure}
    \hfill
    \begin{subfigure}[t]{0.24\linewidth}
        \centering
        \includegraphics[width=\linewidth]{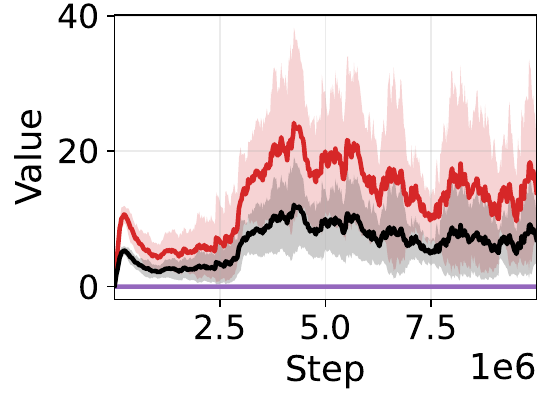}
        \caption{Breakout}
    \end{subfigure}
    \hfill
    \begin{subfigure}[t]{0.24\linewidth}
        \centering
        \includegraphics[width=\linewidth]{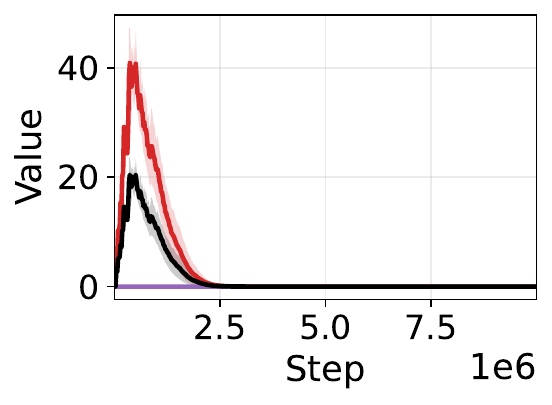}
        \caption{Enduro}
    \end{subfigure}
    \hfill
    \begin{subfigure}[t]{0.24\linewidth}
        \centering
        \includegraphics[width=\linewidth]{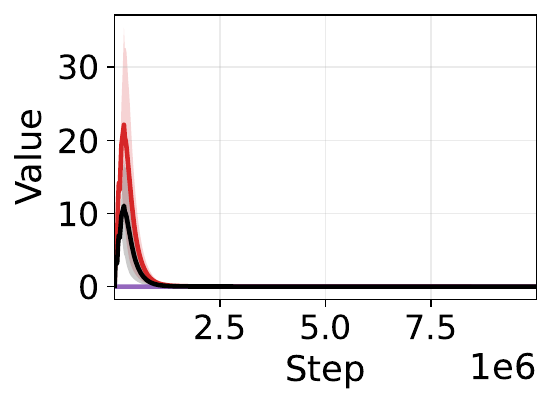}
        \caption{Pong}
    \end{subfigure}

    \begin{minipage}[t]{\linewidth}
        \centering
        \includegraphics[width=0.8\linewidth]{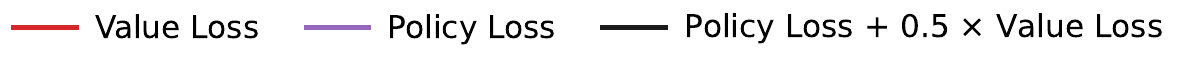}
    \end{minipage}

    \caption{Value loss, policy loss, and joint loss (Policy Loss + 0.5 $\times$ Value Loss) over training in the practice-match setting of \citet{rajendran2020should} (without DCPG) across BeamRider, Breakout, Enduro, and Pong. Across all four environments, value losses are large, and the joint loss tracks the value loss closely, with a much wider gap between value and policy losses, mirroring the pattern observed in the standard intrinsic-only setting (Figure~\ref{fig:loss-paired-all}), although to a lesser extent.}
    \label{fig:practice-loss-paired}
\end{figure}

We report loss diagnostics over training for the runs underlying Figure~\ref{fig:practice} in Figure~\ref{fig:practice-loss-paired} for the practice-match algorithm of \citet{rajendran2020should} on the four practice-match environments BeamRider, Breakout, Enduro, and Pong. Each plot shows the value loss, policy loss, and joint loss over training. Consistent with the diagnostics in Section~\ref{sec:failure}, the practice-match algorithm produces large value losses on all four environments, particularly in the beginning, and the joint loss tracks the value loss closely, with a much wider gap between value and policy losses. This mirrors the pattern observed in the standard intrinsic-only setting (Figure~\ref{fig:loss-paired-all}), although to a lesser extent due to the match phases, and supports the claim that the gains from decoupling in the practice-match setting come from mitigating value-gradient dominance.

\subsection{Visualization of Learned Intrinsic Rewards in Pong}
\label{app-subsec:rin-viz}

\begin{figure}[h]
    \centering
    \begin{subfigure}{0.23\linewidth}
        \centering
        \includegraphics[width=\linewidth]{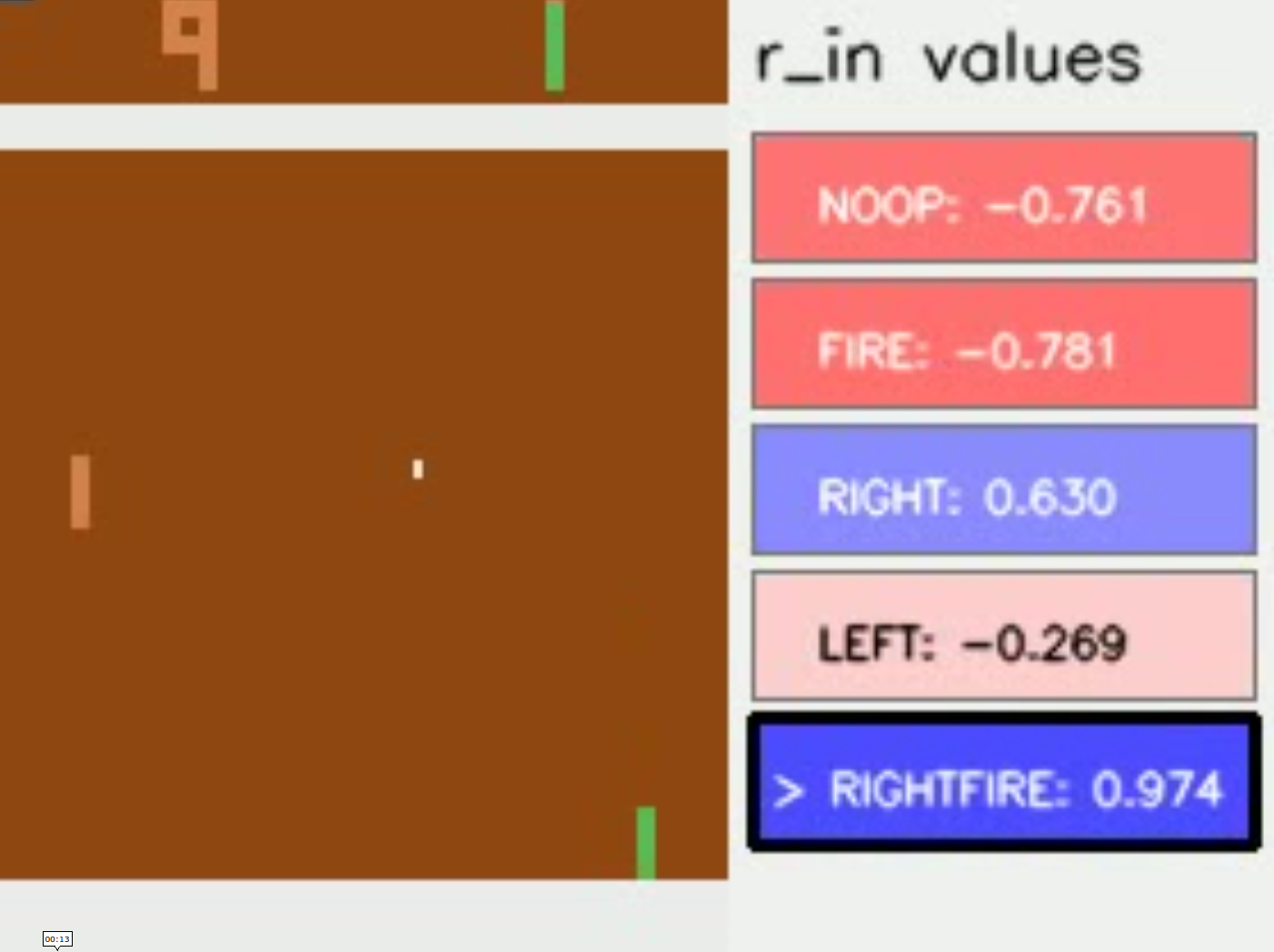}
        \caption{PPO-LIRPG ($r^\mathrm{in}$) - similar for all states}
    \end{subfigure}
    \hfill
    \begin{subfigure}{0.23\linewidth}
        \centering
        \includegraphics[width=\linewidth]{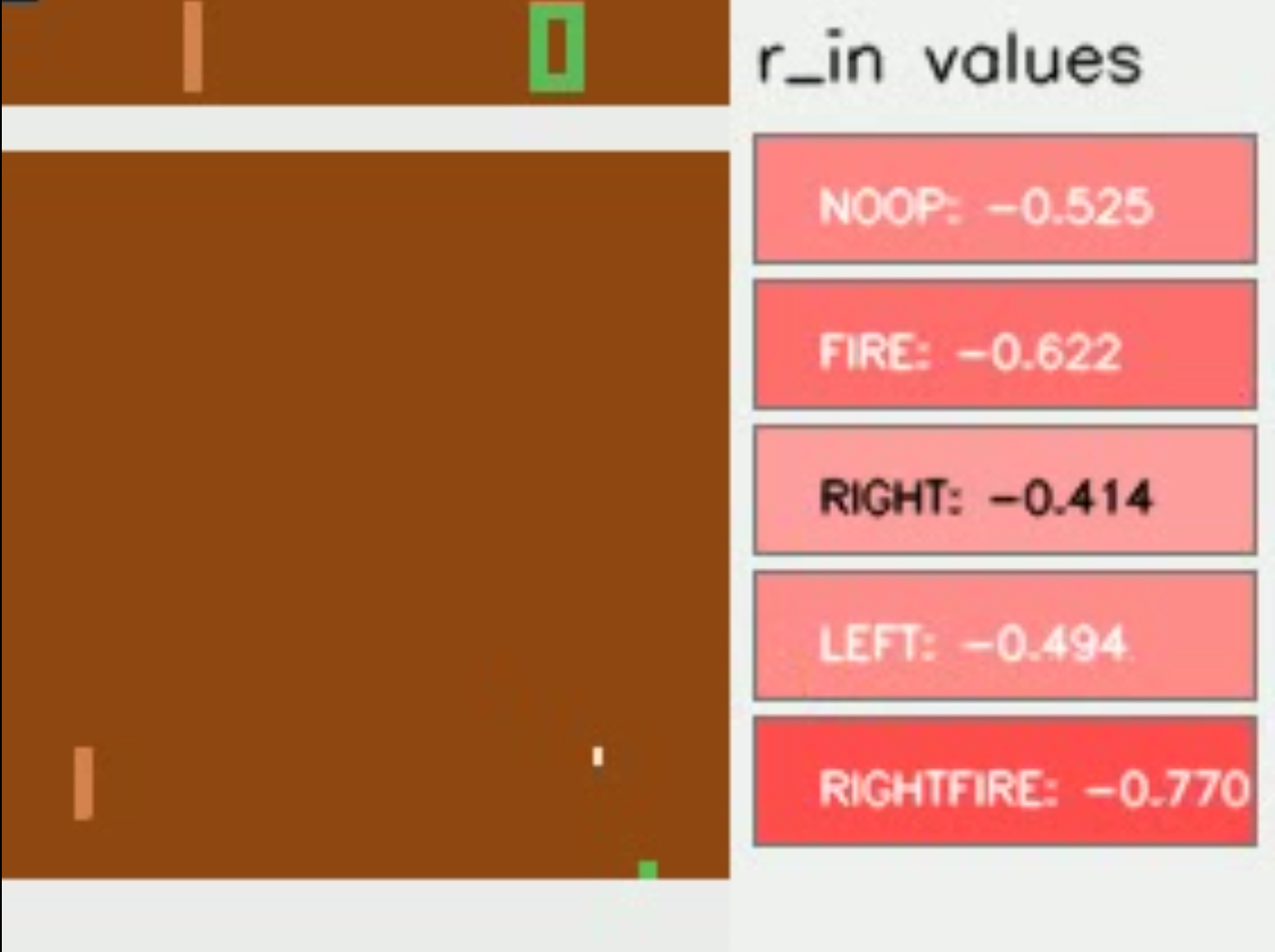}
        \caption{PPO-LIRPG ($r^\mathrm{in}$) (DCPG) - state 1}
    \end{subfigure}
    \hfill
    \begin{subfigure}{0.23\linewidth}
        \centering
        \includegraphics[width=\linewidth]{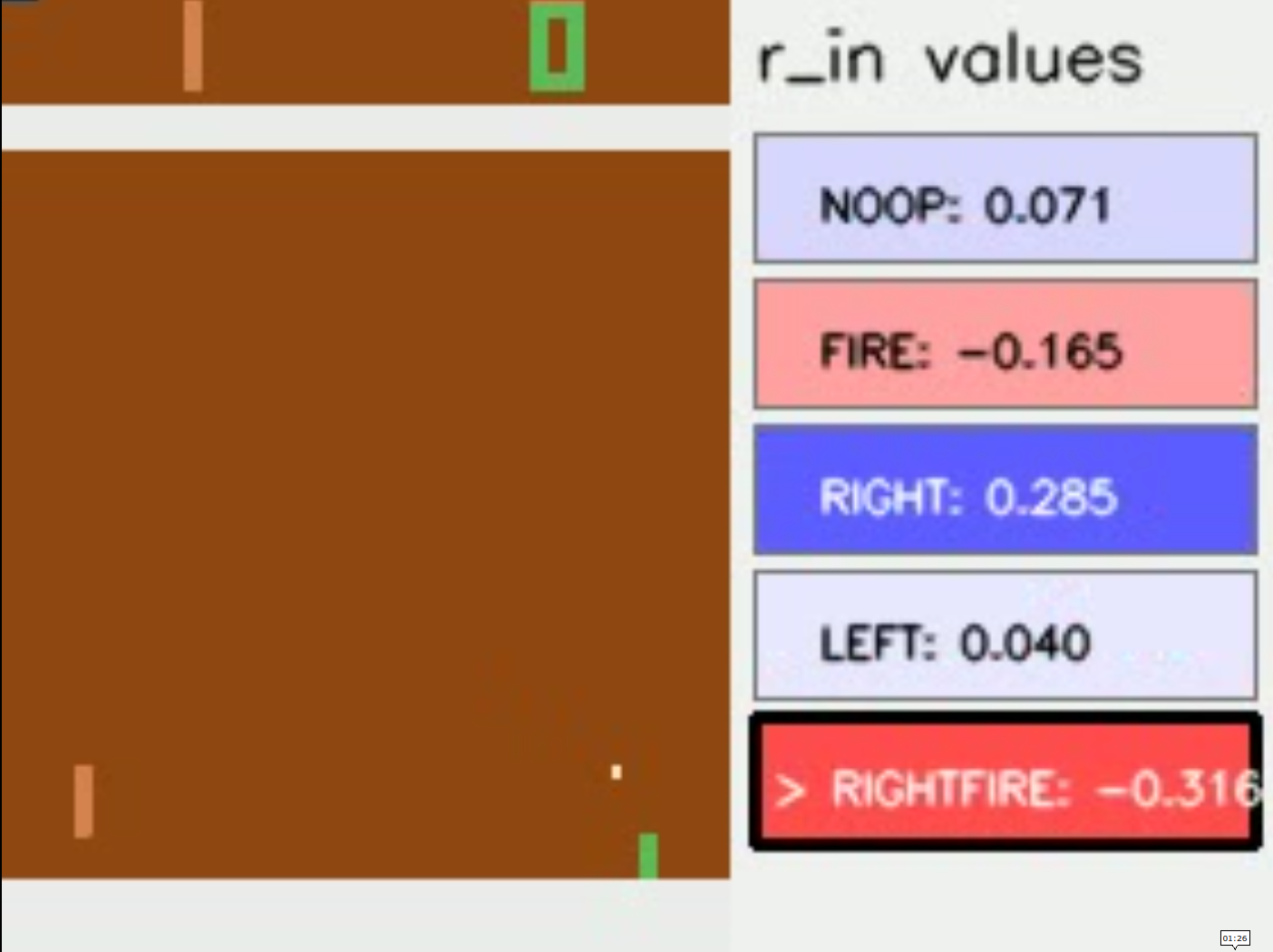}
        \caption{PPO-LIRPG ($r^\mathrm{in}$) (DCPG) - state 2}
    \end{subfigure}
    \hfill
    \begin{subfigure}{0.23\linewidth}
        \centering
        \includegraphics[width=\linewidth]{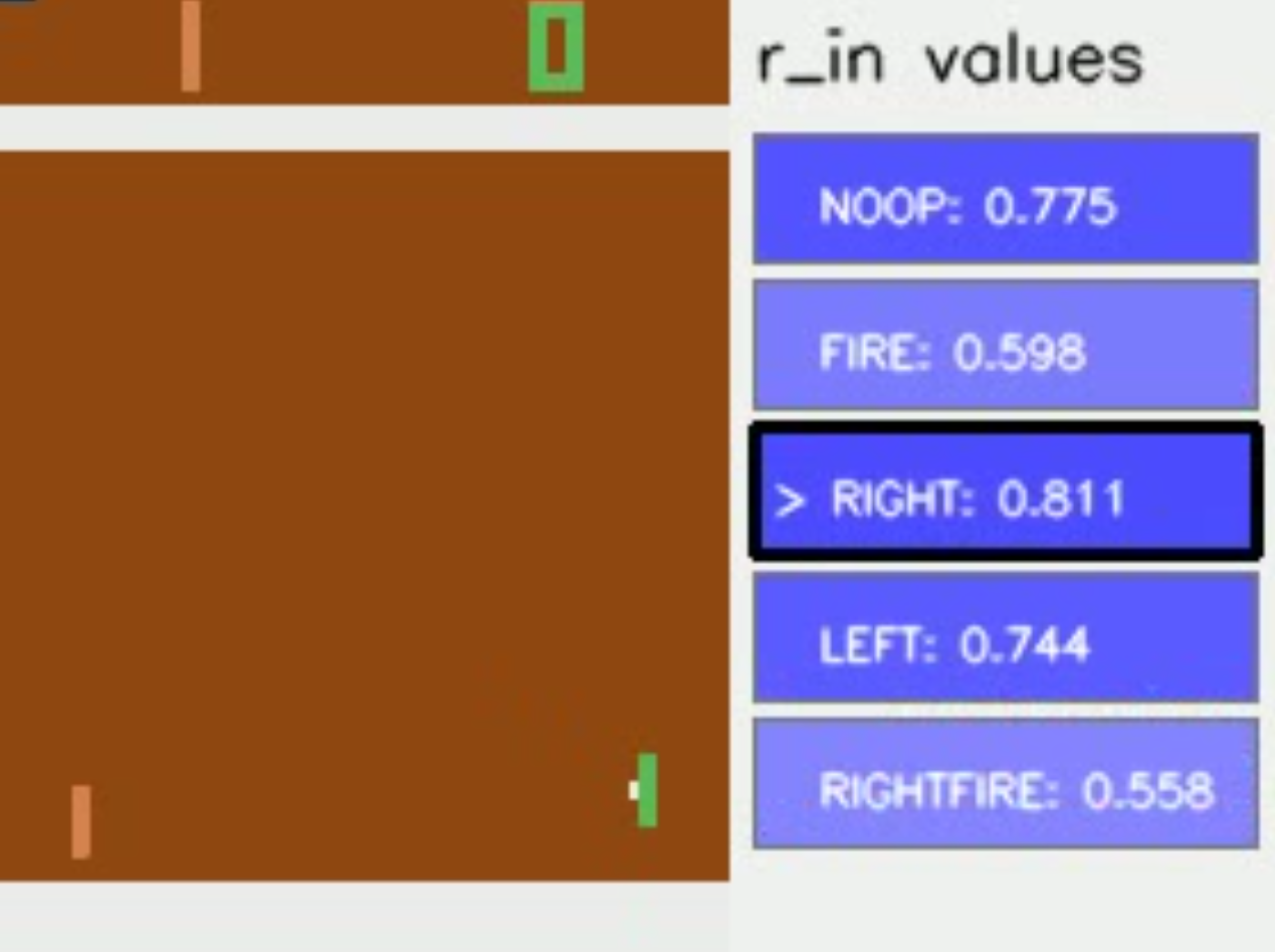}
        \caption{PPO-LIRPG ($r^\mathrm{in}$) (DCPG) - state 3}
    \end{subfigure}
    \caption{Visualization of learned intrinsic rewards in Pong. Under intrinsic-only LIRPG, the reward collapses to an almost constant action of ``RIGHTFIRE'' which is a no-op, providing no useful learning signal. With DCPG, the intrinsic reward becomes state-action dependent with rewards being given to hit the ball. This shows that decoupling prevents degenerate constant solutions and enables useful rewards.}
    \label{fig:rin}
\end{figure}

To complement the quantitative results, we visualize the learned intrinsic reward function in Pong for both intrinsic-only LIRPG and its DCPG variant. Figure~\ref{fig:rin} demonstrates the action that maximizes the learned intrinsic reward at representative states. Under intrinsic-only LIRPG, the reward collapses to a near-constant preference for the action ``RIGHTFIRE'', which behaves as a no-op in Pong and provides no useful learning signal; consistent with the near-random performance reported in Section~\ref{sec:hd-envs}. With DCPG, the intrinsic reward becomes state-action dependent, with rewards directing the paddle to hit the ball. This provides some qualitative evidence that decoupling policy and value optimization prevents degenerate constant solutions and enables the meta-learner to produce useful intrinsic rewards. The performance itself is the quantitative counterpart to this visualization. In the intrinsic-only setting the inner loop never sees the extrinsic reward, yet under DCPG the policy reaches a level competitive with the extrinsic-only baseline (Figure~\ref{fig:atari-ppg-combined}). A poorly shaped intrinsic reward could not drive a policy to score well on an objective its training never observes, so the high extrinsic return is direct evidence that the learned rewards are task-aligned, not merely that decoupling makes the policy less sensitive to a poor signal.

\subsection{Task-Independent Intrinsic Reward Diagnostics}
\label{app-subsec:rnd-diagnostics}

\begin{figure}[h]
    \centering
    \begin{subfigure}[t]{0.49\linewidth}
        \centering
        \includegraphics[width=\linewidth]{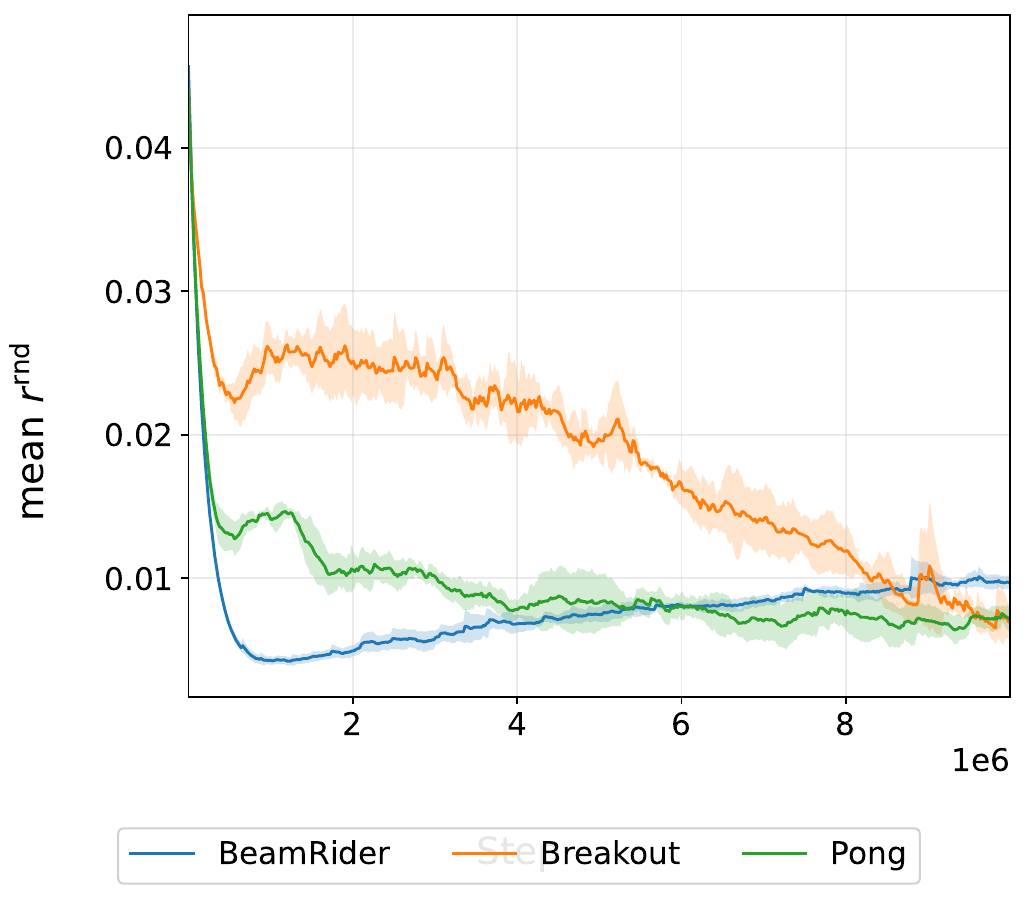}
        \caption{Mean RND intrinsic reward over training for PPO ($r^\mathrm{ex} + r^\mathrm{RND}$.}
    \end{subfigure}
    \hfill
    \begin{subfigure}[t]{0.49\linewidth}
        \centering
        \includegraphics[width=\linewidth]{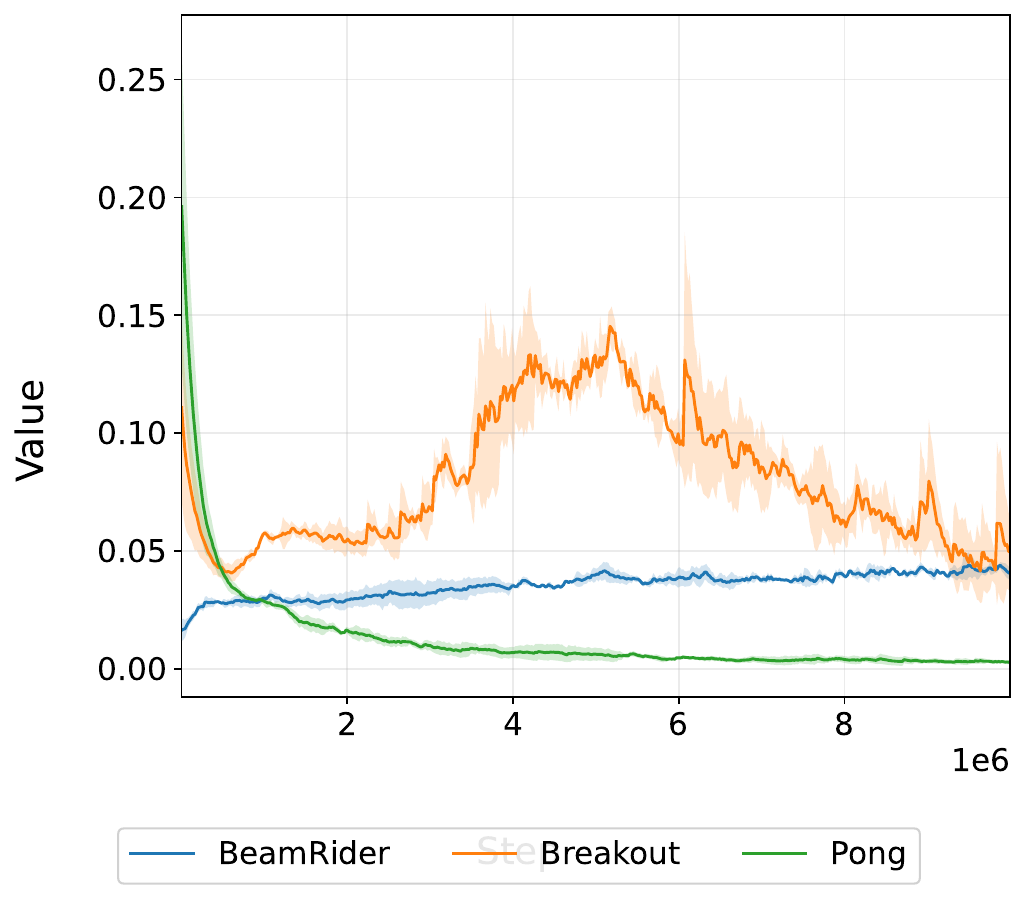}
        \caption{Value loss over training under RND.}
    \end{subfigure}
    \caption{RND diagnostics on Atari environments: the mean intrinsic reward is small and decays, and the resulting value loss remains bounded throughout training, in contrast to LIRPG's intrinsic-only setting (Figure~\ref{fig:losses-in}).}
    \label{fig:rnd-diagnostics}
\end{figure}

This subsection supports the scope claim made in Section~\ref{sec:failure} that the failure mode identified for meta-learned intrinsic rewards does not generally arise for task-independent intrinsic rewards. The crucial difference is that task-independent rewards such as Random Network Distillation (RND)~\citep{burda2018exploration} and curiosity-driven prediction-error rewards~\citep{pathak2017curiosity} are typically small in magnitude, are not initially misguided by a meta-objective, and naturally decay further in magnitude as training progresses (since the predictor learns to match its target). As a result, the resulting value targets remain small and the value loss does not grow to dominate the policy loss. To confirm this empirically, we report the mean intrinsic reward magnitude and value loss over training when using RND as the intrinsic reward signal in PPO with an Atari encoder. Figure~\ref{fig:rnd-diagnostics} shows that the mean RND reward is small in magnitude and decays as training progresses, and the corresponding value loss remains bounded throughout training, in contrast to the orders-of-magnitude larger value losses observed under LIRPG (Figure~\ref{fig:losses-in}). This is consistent with our explanation that the failure mode is driven specifically by the magnitude and persistent non-stationarity of the meta-learned intrinsic reward, rather than by density and non-stationarity in general.

\section{Assets and Licenses}
\label{app-sec:licenses}

Our experiments depend on the following external libraries and environments:

\begin{itemize}
    \item \textbf{MuJoCo}~\citep{todorov2012mujoco}: Used as a physics simulation backend for low-dimensional control experiments. Version 3.2.7, used with Gymnasium 1.1.1. Licensed under Apache 2.0.
    \item \textbf{Arcade Learning Environment (ALE)}~\citep{bellemare2013arcade}: Used for high-dimensional Atari experiments. Version ale-py 0.8.1, used with Gymnasium 0.29.0. Licensed under GNU General Public License v2.0.
    \item \textbf{ProcGen}~\citep{cobbe2020leveraging}: Used for procedurally generated environment experiments. Version 0.10.7, used with Gymnasium 1.1.1. Licensed under MIT License.
    \item \textbf{CleanRL}~\citep{huang2022cleanrl}: Our implementation builds directly on CleanRL v1.0.0. Licensed under MIT License.
    \item \textbf{rliable}~\citep{agarwal2021deep}: Used for aggregate scores and stratified-bootstrap confidence intervals. Commit \texttt{3ccd9f4} of the GitHub repository. Licensed under Apache 2.0.
    \item \textbf{Gymnasium}: Environment interface for all three domains. Version 0.29.0 for Atari and 1.1.1 for MuJoCo and ProcGen. Licensed under MIT License.
\end{itemize}

Our code is released under the MIT License at \url{https://github.com/JanaResearchLab/lirpg-instability}.

\end{document}